\documentclass[10pt,twocolumn,letterpaper]{article}

\usepackage[pagenumbers]{cvpr}
\newif\ifreviewmode

\newcommand{\projectlink}{\url{https://pablomessina.github.io/magfind-cxr-project-page}}

\definecolor{pendingcolor}{HTML}{E07000}

\usepackage{tabularx}
\usepackage{booktabs}
\usepackage{multirow}
\usepackage{array}
\usepackage{colortbl}
\usepackage{xspace}
\usepackage{pifont}
\usepackage{xurl}  %
\usepackage{listings}
\usepackage{tikz}
\usetikzlibrary{arrows.meta,fit,backgrounds,calc}
\usepackage{fontawesome5}  %

\lstdefinestyle{promptstyle}{
    basicstyle=\ttfamily\scriptsize,
    breaklines=true,
    breakatwhitespace=true,
    columns=fullflexible,
    frame=single,
    rulecolor=\color{gray!50},
    backgroundcolor=\color{gray!5},
    aboveskip=0.6em,
    belowskip=0.6em,
    literate={“}{{"}}1 {”}{{"}}1 {→}{{$\rightarrow$}}1,
}

\newcommand{\cmark}{\ding{51}}
\newcommand{\xmark}{\ding{55}}
\definecolor{badred}{RGB}{220, 50, 50}
\definecolor{goodgreen}{RGB}{50, 150, 50}

\newcommand{\mysection}[1]{\vspace{2pt}\noindent\textbf{#1}}

\newcommand{\pmv}[2]{#1$_{\pm #2}$}

\newcommand{\ours}{MAGFIND-CXR\xspace}

\newcommand{\fcrg}{FCRG\xspace}
\newcommand{\agrg}{AGRG\xspace}
\newcommand{\grg}{GRG\xspace}
\newcommand{\pg}{PG\xspace}

\definecolor{cvprblue}{rgb}{0.21,0.49,0.74}
\usepackage[pagebackref,breaklinks,colorlinks,allcolors=cvprblue]{hyperref}

\newcommand{\agentContrastFinding}{aortic tortuosity/elongation\xspace}
\newcommand{\agentEligible}{40\xspace}
\newcommand{\agentFailureAvg}{47.4\xspace}
\newcommand{\agentFailurePTen}{47.5\xspace}
\newcommand{\agentFailurePercentile}{9\xspace}
\newcommand{\agentMedianAvg}{56.8\xspace}
\newcommand{\agentPercentile}{53\xspace}
\newcommand{\agentStudyAvg}{57.9\xspace}

\newcommand{\agrgDescAbnItems}{725\xspace}

\newcommand{\agrgDescClaimsNormalOurs}{9.6\%\xspace}

\newcommand{\agrgDescClaimsUnmentionedCURE}{12.2\%\xspace}
\newcommand{\agrgDescClaimsUnmentionedOurs}{19.3\%\xspace}

\newcommand{\agrgDescCureKnownItems}{1,188\xspace}
\newcommand{\agrgDescCureUnseenItems}{918\xspace}
\newcommand{\agrgDescCureUnseenNames}{13\xspace}
\newcommand{\agrgDescCxrfeAbnCURE}{0.462\xspace}
\newcommand{\agrgDescCxrfeAbnOurs}{0.548\xspace}

\newcommand{\agrgDescCxrfeNormCURE}{0.743\xspace}
\newcommand{\agrgDescCxrfeNormOurs}{0.802\xspace}

\newcommand{\agrgDescItems}{2,106\xspace}
\newcommand{\agrgDescIuItems}{429\xspace}
\newcommand{\agrgDescKnownCxrfeAbnCURE}{0.441\xspace}
\newcommand{\agrgDescKnownCxrfeAbnOurs}{0.545\xspace}
\newcommand{\agrgDescKnownCxrfeNormCURE}{0.743\xspace}
\newcommand{\agrgDescKnownCxrfeNormOurs}{0.774\xspace}
\newcommand{\agrgDescLocations}{34\xspace}
\newcommand{\agrgDescMimicItems}{1,030\xspace}
\newcommand{\agrgDescNormItems}{779\xspace}
\newcommand{\agrgDescRexItems}{647\xspace}

\newcommand{\agrgDescUnmItems}{602\xspace}

\newcommand{\agrgFlagCheckAbn}{725\xspace}
\newcommand{\agrgFlagCheckAgree}{96\%\xspace}
\newcommand{\agrgFlagCheckN}{1,504\xspace}
\newcommand{\agrgFlagCheckNorm}{779\xspace}
\newcommand{\agrgFlagCheckPrecision}{0.97\xspace}
\newcommand{\agrgFlagCheckRecall}{0.94\xspace}
\newcommand{\agrgFlagJudge}{Gemini~3.5 Flash-Lite\xspace}

\newcommand{\agrgLocFrontalCURE}{0.131\xspace}

\newcommand{\agrgLocFrontalMFourCXR}{0.138\xspace}

\newcommand{\agrgLocFrontalOurs}{0.601\xspace}
\newcommand{\agrgLocFrontalOursAdapt}{0.601\xspace}
\newcommand{\agrgLocFrontalOursMG}{0.570\xspace}
\newcommand{\agrgLocImagenomeCURE}{0.584\xspace}

\newcommand{\agrgLocImagenomeOurs}{0.618\xspace}

\newcommand{\agrgLocLateralCURE}{0.045\xspace}

\newcommand{\agrgLocLateralMFourCXR}{0.059\xspace}

\newcommand{\agrgLocLateralOurs}{0.552\xspace}
\newcommand{\agrgLocLateralOursAdapt}{0.551\xspace}
\newcommand{\agrgLocLateralOursMG}{0.512\xspace}
\newcommand{\agrgLocNFrontal}{1,200\xspace}
\newcommand{\agrgLocNImagenome}{350\xspace}
\newcommand{\agrgLocNLateral}{1,200\xspace}
\newcommand{\agrgCigArmShare}{0.7\%\xspace}
\newcommand{\agrgCureDescribe}{38\xspace}
\newcommand{\agrgCureLocDesc}{29\xspace}
\newcommand{\agrgCureLocate}{36\xspace}
\newcommand{\agrgDescribeOnlyMimic}{10\xspace}
\newcommand{\agrgDescribeShared}{9\xspace}
\newcommand{\agrgLungZones}{8\xspace}

\newcommand{\agrgNewLocate}{40\xspace}
\newcommand{\agrgNoSgTest}{7\%\xspace}
\newcommand{\agrgNoSgTrain}{4\%\xspace}

\newcommand{\agrgOursDescribe}{34\xspace}
\newcommand{\agrgOursDescribeMimic}{27\xspace}
\newcommand{\agrgOursDescribeOther}{16\xspace}
\newcommand{\agrgOursLocDesc}{26\xspace}
\newcommand{\agrgOursLocDescMimic}{22\xspace}
\newcommand{\agrgOursLocDescOther}{7\xspace}
\newcommand{\agrgOursLocate}{76\xspace}

\newcommand{\agrgOursLocateOther}{41\xspace}
\newcommand{\agrgEarlierPromptShare}{70\%\xspace}
\newcommand{\agrgRedoAbnormalAgree}{98.3\%\xspace}
\newcommand{\agrgRedoDropped}{286\xspace}
\newcommand{\agrgRedoGained}{227\xspace}
\newcommand{\agrgRedoPairs}{9,303\xspace}
\newcommand{\agrgRedoStatusAgree}{94.5\%\xspace}
\newcommand{\fcrgAbsentTarget}{500\xspace}
\newcommand{\fcrgAbsentTargetIu}{150\xspace}

\newcommand{\fcrgEvalNeg}{100\xspace}
\newcommand{\fcrgEvalPos}{100\xspace}
\newcommand{\fcrgExtraNeg}{300\xspace}
\newcommand{\fcrgFindings}{78\xspace}
\newcommand{\fcrgIuNeg}{150\xspace}
\newcommand{\fcrgIuPos}{300\xspace}

\newcommand{\fcrgRowsTrain}{324,640\xspace}
\newcommand{\fcrgTemplateFindings}{28\xspace}

\newcommand{\fcrgTrainNeg}{500\xspace}
\newcommand{\fcrgTrainPos}{1,000\xspace}
\newcommand{\fcrgUnmentionedShareTrain}{26\%\xspace}

\newcommand{\contAgentDiffNoPrior}{$+$0.0\xspace}
\newcommand{\contAgentDiffNoPriorCI}{[$-$1.0, $+$1.0]\xspace}

\newcommand{\contAgentDiffPrior}{$-$0.5\xspace}
\newcommand{\contAgentDiffPriorCI}{[$-$1.5, $+$0.5]\xspace}
\newcommand{\contAgentDiffPriorCrimson}{$-$0.017\xspace}
\newcommand{\contAgentDiffPriorCrimsonCI}{[$-$0.079, $+$0.044]\xspace}
\newcommand{\contAgentDiffVsMaira}{$+$1.0\xspace}
\newcommand{\contAgentDiffVsMairaCI}{[$-$1.2, $+$3.3]\xspace}

\newcommand{\contAgentPriorGain}{0.5\xspace}
\newcommand{\contAgentPriorLoss}{1.5\xspace}
\newcommand{\ctDiffClaimsNormCont}{$+$2.1\xspace}

\newcommand{\ctDiffClaimsNormLora}{$-$1.7\xspace}

\newcommand{\ctDiffClaimsNormPolarity}{$+$1.7\xspace}

\newcommand{\ctDiffClaimsNormVision}{$-$2.6\xspace}

\newcommand{\ctDiffClaimsUnmCont}{$+$3.5\xspace}

\newcommand{\ctDiffClaimsUnmPolarity}{$+$5.1\xspace}
\newcommand{\ctDiffClaimsUnmPolarityCI}{[$+$2.7, $+$7.6]\xspace}

\newcommand{\ctDiffCxrfeAbnCont}{$+$0.019\xspace}

\newcommand{\ctDiffCxrfeAbnPolarity}{$+$0.034\xspace}
\newcommand{\ctDiffCxrfeAbnPolarityCI}{[$+$0.020, $+$0.049]\xspace}

\newcommand{\ctDiffFcrgBaCont}{$+$0.012\xspace}

\newcommand{\ctDiffFcrgBaLora}{$+$0.009\xspace}

\newcommand{\ctDiffLocFrontalCont}{$+$0.009\xspace}

\newcommand{\ctDiffLocLateralCont}{$+$0.033\xspace}

\newcommand{\ctDiffLocLateralLora}{$+$0.020\xspace}

\newcommand{\ctDiffLocLateralVision}{$-$0.009\xspace}

\newcommand{\ctDiffPgCont}{$+$0.021\xspace}

\newcommand{\ctDiffPgLora}{$+$0.008\xspace}

\newcommand{\ctDiffPgVision}{$+$0.012\xspace}

\newcommand{\ctPolAgrgCont}{0.63\xspace}
\newcommand{\ctPolAgrgMax}{0.65\xspace}
\newcommand{\ctPolAgrgMin}{0.60\xspace}
\newcommand{\ctPolFcrgCont}{0.51\xspace}
\newcommand{\ctPolFcrgMax}{0.60\xspace}
\newcommand{\ctPolFcrgMin}{0.47\xspace}

\newcommand{\ctValDropMax}{0.028\xspace}
\newcommand{\ctValDropMin}{0.020\xspace}
\newcommand{\ctValGainCont}{$+$0.009\xspace}
\newcommand{\ctValGainLora}{$+$0.002\xspace}
\newcommand{\ctValGainPolarity}{$-$0.003\xspace}
\newcommand{\ctValGainVision}{$-$0.001\xspace}
\newcommand{\ctValStartGap}{0.004\xspace}
\newcommand{\ctValStepCont}{4,000\xspace}
\newcommand{\ctValStepLora}{3,500\xspace}
\newcommand{\ctValStepPolarity}{4,000\xspace}
\newcommand{\ctValStepVision}{3,000\xspace}
\newcommand{\ctValStepsCont}{6,000\xspace}
\newcommand{\ctValStepsLora}{4,000\xspace}

\newcommand{\ctValSwing}{0.01\xspace}

\newcommand{\curBalance}{0.1\xspace}
\newcommand{\curEvery}{500\xspace}
\newcommand{\curFloor}{0.01\xspace}
\newcommand{\curGrgNormal}{20\xspace}
\newcommand{\curGroups}{4\xspace}
\newcommand{\curIouWeight}{0.5\xspace}

\newcommand{\curPerCellAgrg}{3\xspace}

\newcommand{\curPerCellPg}{4\xspace}
\newcommand{\curPgEven}{MIMIC-ILS (28), CheXlocalize (20), ChestX-Det (15) and BrachioLab (14)\xspace}

\newcommand{\curPgMin}{40\xspace}
\newcommand{\curProbeAgrg}{950\xspace}
\newcommand{\curProbeFcrg}{936\xspace}
\newcommand{\curProbeGrg}{232\xspace}
\newcommand{\curProbeItems}{3,363\xspace}
\newcommand{\curProbePg}{1,245\xspace}

\newcommand{\treeAgrgDataset}{4\xspace}
\newcommand{\treeAgrgDescribe}{34\xspace}
\newcommand{\treeAgrgLeaves}{317\xspace}
\newcommand{\treeAgrgLocate}{76\xspace}
\newcommand{\treeAgrgLocateDescribe}{26\xspace}
\newcommand{\treeAgrgLocation}{84\xspace}
\newcommand{\treeAgrgSubtask}{3\xspace}
\newcommand{\treeFcrgDataset}{4\xspace}
\newcommand{\treeFcrgFinding}{78\xspace}
\newcommand{\treeFcrgLeaves}{312\xspace}
\newcommand{\treeGrgBin}{49\xspace}
\newcommand{\treeGrgDataset}{2\xspace}
\newcommand{\treeGrgLeaves}{54\xspace}

\newcommand{\treeLeaves}{805\xspace}

\newcommand{\treePgClass}{74\xspace}
\newcommand{\treePgDataset}{14\xspace}
\newcommand{\treePgLeaves}{122\xspace}
\newcommand{\ontologyCategories}{18\xspace}
\newcommand{\ontologyGroupClasses}{47\xspace}
\newcommand{\ontologyGroups}{6\xspace}
\newcommand{\ontologyIsolated}{32\xspace}
\newcommand{\ontologyLinks}{41\xspace}
\newcommand{\ontologyMultiParent}{3\xspace}

\newcommand{\cxrClasses}{79\xspace}
\newcommand{\cxrCxrltLabels}{45\xspace}
\newcommand{\cxrHuntAccepted}{1,975\xspace}
\newcommand{\cxrHuntClasses}{78\xspace}
\newcommand{\cxrRegexClassesScored}{78\xspace}
\newcommand{\cxrRegexExampleExcerptLines}{39\xspace}
\newcommand{\cxrRegexExampleLines}{313\xspace}

\newcommand{\cxrRegexMacroPrecision}{0.96\xspace}
\newcommand{\cxrRegexMacroRecall}{0.78\xspace}

\newcommand{\cxrRegexSample}{4,849\xspace}
\newcommand{\cxrReportsChexpert}{187,711\xspace}
\newcommand{\cxrReportsIu}{3,955\xspace}
\newcommand{\cxrReportsMimic}{227,835\xspace}
\newcommand{\cxrReportsRex}{160,000\xspace}
\newcommand{\cxrReportsTotal}{579,501\xspace}
\newcommand{\cxrRowsChexpert}{223,462\xspace}
\newcommand{\cxrVindrLabels}{28\xspace}
\newcommand{\cxrWaves}{50\xspace}
\newcommand{\cxrWavesSyntheticFrom}{34\xspace}
\newcommand{\agrgDescTest}{1,986\xspace}
\newcommand{\agrgDescTrain}{38,675\xspace}
\newcommand{\agrgDescVal}{1,886\xspace}
\newcommand{\agrgExamsTrain}{550,211\xspace}
\newcommand{\grgBins}{49\xspace}
\newcommand{\grgBinsPadchest}{26\xspace}
\newcommand{\grgBinsShared}{5\xspace}
\newcommand{\grgBinsVindr}{28\xspace}
\newcommand{\grgNormalShare}{64\%\xspace}
\newcommand{\statBatch}{25\xspace}

\newcommand{\statPerGroup}{75,000\xspace}

\newcommand{\statProbeItems}{3,363\xspace}
\newcommand{\statTrainExamples}{300,000\xspace}
\newcommand{\statTrainPool}{30.4M\xspace}

\newcommand{\statTrainSteps}{12,000\xspace}
\newcommand{\fcrgDevAgree}{93.8\%\xspace}
\newcommand{\fcrgDevPairs}{145\xspace}
\newcommand{\fcrgDevStudies}{32\xspace}
\newcommand{\fcrgDevTags}{14\xspace}

\newcommand{\fcrgFormatIssues}{2\xspace}
\newcommand{\fcrgFormatPairs}{36\xspace}

\newcommand{\fcrgPolarityNeg}{84.5\%\xspace}
\newcommand{\fcrgPolarityNegMisses}{24\xspace}
\newcommand{\fcrgPolarityNegUnmentioned}{21\xspace}
\newcommand{\fcrgPolarityOpposite}{1\xspace}
\newcommand{\fcrgPolarityPairs}{311\xspace}
\newcommand{\fcrgPolarityPos}{98.7\%\xspace}
\newcommand{\fcrgPolarityShortFinding}{azygos lobe\xspace}
\newcommand{\fcrgPromptModel}{Gemini 3.5 Flash-Lite\xspace}

\newcommand{\fcrgAurocEnsemble}{0.914\xspace}

\newcommand{\fcrgBaBestBaseline}{0.685\xspace}
\newcommand{\fcrgBaDiffSplitVsOurs}{$+$0.011\xspace}
\newcommand{\fcrgBaDiffSplitVsOursCI}{[$+$0.005, $+$0.017]\xspace}
\newcommand{\fcrgBaEnsemble}{0.835\xspace}
\newcommand{\fcrgBaEnsembleFOne}{0.707\xspace}
\newcommand{\fcrgBaOurs}{0.797\xspace}

\newcommand{\fcrgBestBaselineName}{CheXagent\xspace}
\newcommand{\fcrgEnsThrMedianBa}{0.43\xspace}
\newcommand{\fcrgEnsThrMedianFOne}{0.98\xspace}
\newcommand{\fcrgEnsTuneStudies}{12,104\xspace}
\newcommand{\fcrgEvalClasses}{76\xspace}

\newcommand{\fcrgFullFindingsAll}{76\xspace}
\newcommand{\fcrgFullFindingsChexpert}{34\xspace}
\newcommand{\fcrgFullFindingsIu}{33\xspace}

\newcommand{\fcrgFullRows}{29,596\xspace}
\newcommand{\fcrgFullStudies}{5,737\xspace}
\newcommand{\fcrgFullStudiesChexpert}{200\xspace}
\newcommand{\fcrgFullStudiesIu}{463\xspace}

\newcommand{\fcrgKeptFindings}{76\xspace}
\newcommand{\fcrgMissShareMax}{92\%\xspace}
\newcommand{\fcrgMissShareMin}{88\%\xspace}
\newcommand{\fcrgSensBaselineMax}{0.401\xspace}
\newcommand{\fcrgSensBaselineMin}{0.218\xspace}
\newcommand{\fcrgSensEnsembleFOne}{0.437\xspace}
\newcommand{\fcrgSensOurs}{0.817\xspace}
\newcommand{\fcrgSilentMissMax}{64\%\xspace}
\newcommand{\fcrgSilentMissMin}{56\%\xspace}
\newcommand{\fcrgSpecBaselineMax}{0.975\xspace}
\newcommand{\fcrgSpecBaselineMin}{0.957\xspace}
\newcommand{\fcrgSpecOurs}{0.778\xspace}
\newcommand{\fcrgSubsetK}{20\xspace}
\newcommand{\fcrgSubsetPairs}{16,241\xspace}
\newcommand{\fcrgSubsetStudies}{1,473\xspace}

\newcommand{\fcrgTailBestBaseline}{0.604\xspace}

\newcommand{\fcrgTailOurs}{0.812\xspace}
\newcommand{\fcrgTierDevice}{12\xspace}
\newcommand{\fcrgTierHead}{21\xspace}
\newcommand{\fcrgTierMedium}{22\xspace}
\newcommand{\fcrgTierTail}{21\xspace}
\newcommand{\fcrgAbsentFull}{15,768\xspace}
\newcommand{\fcrgAbsentSubset}{10,123\xspace}
\newcommand{\fcrgDroppedPairs}{643\xspace}
\newcommand{\fcrgDroppedPos}{3 and 6\xspace}
\newcommand{\fcrgMinKeptPos}{9\xspace}
\newcommand{\fcrgTemplateAbsentFull}{4,413\xspace}
\newcommand{\fcrgTemplateAbsentSubset}{1,365\xspace}
\newcommand{\grgMacroHybridCure}{0.497\xspace}
\newcommand{\grgMacroHybridMaira}{0.567\xspace}
\newcommand{\grgMacroHybridOurs}{0.655\xspace}

\newcommand{\grgPadAbnCxrfeCure}{0.478\xspace}

\newcommand{\grgPadAbnCxrfeOurs}{0.437\xspace}

\newcommand{\grgPadAbnCxrfeOursSplit}{0.454\xspace}

\newcommand{\grgPadAbnormal}{624\xspace}
\newcommand{\grgPadAbnormalUnboxed}{20\xspace}
\newcommand{\grgPadBoxedCure}{0.276\xspace}

\newcommand{\grgPadBoxedOurs}{0.221\xspace}

\newcommand{\grgPadBoxedOursSplit}{0.252\xspace}

\newcommand{\grgPadHybridMaira}{0.606\xspace}
\newcommand{\grgPadHybridOurs}{0.575\xspace}

\newcommand{\grgPadNormal}{291\xspace}
\newcommand{\grgPadUnboxedCure}{0.698\xspace}

\newcommand{\grgPadUnboxedOurs}{0.862\xspace}

\newcommand{\grgPadUnboxedOursSplit}{0.810\xspace}

\newcommand{\grgVindrAbnCxrfeOurs}{0.642\xspace}

\newcommand{\grgVindrAbnCxrfeOursSplit}{0.741\xspace}

\newcommand{\grgVindrAbnormal}{100\xspace}

\newcommand{\grgVindrBoxedCure}{0.287\xspace}

\newcommand{\grgVindrBoxedOurs}{0.333\xspace}

\newcommand{\grgVindrBoxedOursSplit}{0.357\xspace}

\newcommand{\grgVindrHybridMaira}{0.528\xspace}
\newcommand{\grgVindrHybridOurs}{0.736\xspace}

\newcommand{\grgVindrNormal}{216\xspace}
\newcommand{\grgVindrUnboxedCure}{0.486\xspace}

\newcommand{\grgVindrUnboxedOurs}{0.981\xspace}

\newcommand{\grgVindrUnboxedOursSplit}{0.940\xspace}
\newcommand{\hwCtHoursMax}{27\xspace}
\newcommand{\hwCtHoursMin}{17\xspace}
\newcommand{\hwCtStepLora}{17.4\xspace}
\newcommand{\hwCtStepVisionMax}{13.7\xspace}
\newcommand{\hwCtStepVisionMin}{12.5\xspace}
\newcommand{\hwCtValMax}{27\xspace}
\newcommand{\hwCtValMin}{22\xspace}
\newcommand{\hwGpuFast}{RTX 6000 Ada\xspace}
\newcommand{\hwGpuMemory}{48\xspace}
\newcommand{\hwGpuSlow}{RTX A6000\xspace}
\newcommand{\hwHoursCure}{36\xspace}
\newcommand{\hwHoursMg}{39\xspace}
\newcommand{\hwPeakGpu}{25\xspace}
\newcommand{\hwProbeBatch}{32\xspace}
\newcommand{\hwRamMax}{64\xspace}
\newcommand{\hwRamMin}{35\xspace}

\newcommand{\hwStepFast}{17.9\xspace}
\newcommand{\hwStepMg}{19.6\xspace}
\newcommand{\hwStepSlow}{24.2\xspace}
\newcommand{\hwValFastMax}{29\xspace}
\newcommand{\hwValFastMin}{28\xspace}
\newcommand{\hwValSlow}{40\xspace}
\newcommand{\implAccum}{5\xspace}
\newcommand{\implAlpha}{32\xspace}
\newcommand{\implBatch}{25\xspace}
\newcommand{\implCureBase}{MedGemma 4B-IT\xspace}
\newcommand{\implDropout}{0.05\xspace}
\newcommand{\implGradClip}{0.3\xspace}
\newcommand{\implLr}{$2{\times}10^{-4}$\xspace}
\newcommand{\implLrMin}{$10^{-6}$\xspace}
\newcommand{\implLrStageTwo}{$1{\times}10^{-4}$\xspace}
\newcommand{\implMgBase}{MedGemma 1.5 4B-IT\xspace}
\newcommand{\implMicroBatch}{5\xspace}
\newcommand{\implRank}{16\xspace}
\newcommand{\implSplitMax}{80\%\xspace}
\newcommand{\implSplitMin}{20\%\xspace}
\newcommand{\implSteps}{6,000\xspace}
\newcommand{\implStepsTotal}{12,000\xspace}
\newcommand{\implWarmup}{500\xspace}
\newcommand{\pgBeatsBaselinesOurs}{12\xspace}

\newcommand{\pgMacroCure}{0.341\xspace}
\newcommand{\pgMacroMFourCXR}{0.321\xspace}
\newcommand{\pgMacroOurs}{0.456\xspace}

\newcommand{\pgMsCxrAllN}{127\xspace}
\newcommand{\pgMsCxrCleanN}{28\xspace}
\newcommand{\pgMsCxrCureAll}{0.798\xspace}
\newcommand{\pgMsCxrCureClean}{0.579\xspace}
\newcommand{\pgMsCxrLeakN}{99\xspace}

\newcommand{\pgNumDatasets}{14\xspace}

\newcommand{\qualAgrgDataset}{MIMIC-CXR\xspace}
\newcommand{\qualAgrgLocation}{right costophrenic angle\xspace}
\newcommand{\qualAgrgPool}{1,311\xspace}
\newcommand{\qualCmpCandidates}{98\xspace}
\newcommand{\qualFcrgDataset}{IU X-ray\xspace}
\newcommand{\qualFcrgFindings}{scoliosis and kyphosis\xspace}
\newcommand{\qualGrgDataset}{PadChest-GR\xspace}
\newcommand{\qualPercentile}{75th\xspace}
\newcommand{\qualPgDataset}{MIMIC-ILS\xspace}
\newcommand{\qualSpineCurveNamed}{0\xspace}
\newcommand{\qualSpineCurveRef}{9\xspace}
\newcommand{\qualSpineCurveTestNamed}{1\xspace}
\newcommand{\qualSpineCurveTestRef}{4\xspace}
\newcommand{\qualSpineFcrgKyphosis}{87\%\xspace}
\newcommand{\qualSpineFcrgKyphosisPairs}{46\xspace}
\newcommand{\qualSpineFcrgScoliosis}{90\%\xspace}
\newcommand{\qualSpineFcrgScoliosisPairs}{133\xspace}
\newcommand{\reviewAgrgLocations}{34\xspace}
\newcommand{\reviewAgrgN}{53\xspace}
\newcommand{\reviewAgrgPerStudy}{8\xspace}
\newcommand{\reviewAgrgStudies}{13\xspace}
\newcommand{\reviewAgrgTest}{11\xspace}
\newcommand{\reviewAgrgTrain}{27\xspace}
\newcommand{\reviewAgrgVal}{15\xspace}
\newcommand{\reviewFcrgAbsentCorrect}{62\xspace}
\newcommand{\reviewFcrgAbsentN}{79\xspace}
\newcommand{\reviewFcrgComments}{7\xspace}

\newcommand{\reviewFcrgCorrectPct}{79.0\%\xspace}
\newcommand{\reviewFcrgDefiniteCorrect}{104\xspace}
\newcommand{\reviewFcrgDefiniteN}{124\xspace}

\newcommand{\reviewFcrgIncorrectPct}{10.8\%\xspace}
\newcommand{\reviewFcrgLikelyAbsentCorrect}{11\xspace}
\newcommand{\reviewFcrgLikelyAbsentIncorrect}{6\xspace}
\newcommand{\reviewFcrgLikelyAbsentN}{20\xspace}
\newcommand{\reviewFcrgLikelyCorrect}{20\xspace}
\newcommand{\reviewFcrgLikelyN}{33\xspace}
\newcommand{\reviewFcrgN}{157\xspace}

\newcommand{\reviewFcrgPartlyPct}{9.6\%\xspace}
\newcommand{\reviewFcrgPerStudy}{6\xspace}
\newcommand{\reviewFcrgPresentCorrect}{62\xspace}
\newcommand{\reviewFcrgPresentN}{78\xspace}
\newcommand{\reviewFcrgStudies}{32\xspace}
\newcommand{\reviewFcrgTemplate}{4\xspace}
\newcommand{\reviewFcrgTest}{33\xspace}
\newcommand{\reviewFcrgTrain}{100\xspace}

\newcommand{\reviewFcrgVal}{24\xspace}

\newcommand{\rlmAvgEnsFacetVTwo}{57.8\xspace}
\newcommand{\rlmAvgEnsFacetVTwoPrior}{59.9\xspace}
\newcommand{\rlmAvgFacet}{46.6\xspace}

\newcommand{\rlmAvgQwen}{47.6\xspace}
\newcommand{\rlmAvgUnirg}{58.1\xspace}
\newcommand{\rlmDiffFacetVsEnsCrimson}{$-$0.021\xspace}

\newcommand{\rlmDiffFacetVsEnsGreen}{$+$3.8\xspace}
\newcommand{\rlmDiffFacetVsEnsGreenCI}{[$+$1.2, $+$6.3]\xspace}
\newcommand{\rlmDiffFacetVsEnsSrr}{$+$0.8\xspace}

\newcommand{\rlmDiffNoPriorVsQwenAvg}{$+$10.3\xspace}
\newcommand{\rlmDiffNoPriorVsQwenAvgCI}{[$+$7.5, $+$13.0]\xspace}
\newcommand{\rlmDiffNoPriorVsUnirgAvg}{$-$0.3\xspace}
\newcommand{\rlmDiffNoPriorVsUnirgAvgCI}{[$-$2.3, $+$1.6]\xspace}
\newcommand{\rlmDiffPriorVsMairaAvg}{$+$0.7\xspace}
\newcommand{\rlmDiffPriorVsMairaAvgCI}{[$-$1.7, $+$2.8]\xspace}

\newcommand{\rlmDiffVTwoVsOneNoPrior}{$+$1.5\xspace}
\newcommand{\rlmDiffVTwoVsOneNoPriorCI}{[$+$0.2, $+$2.8]\xspace}
\newcommand{\rlmDiffVTwoVsOnePrior}{$+$1.4\xspace}
\newcommand{\rlmDiffVTwoVsOnePriorCI}{[$+$0.1, $+$2.6]\xspace}

\newcommand{\rlmEnsPrecision}{0.67\xspace}
\newcommand{\rlmEnsRecall}{0.73\xspace}
\newcommand{\rlmFacetCalledPerStudy}{37\xspace}
\newcommand{\rlmFacetPrecision}{0.20\xspace}
\newcommand{\rlmFacetRecall}{0.84\xspace}
\newcommand{\rlmGoldPerStudy}{8.9\xspace}
\newcommand{\rlmPriorsAvailableMax}{50\xspace}
\newcommand{\rlmPriorsAvailableMedian}{5\xspace}
\newcommand{\rlmPriorsOpenedMean}{1.5\xspace}
\newcommand{\rlmSubsetClasses}{78\xspace}
\newcommand{\rlmSubsetCovered}{70\xspace}
\newcommand{\rlmSubsetEligible}{687\xspace}
\newcommand{\rlmSubsetFindingsMax}{15\xspace}
\newcommand{\rlmSubsetFindingsMedian}{9\xspace}
\newcommand{\rlmSubsetFindingsMin}{4\xspace}
\newcommand{\rlmSubsetFrontalLateral}{1,199\xspace}
\newcommand{\rlmSubsetPrior}{1,069\xspace}
\newcommand{\rlmSubsetPriorsMax}{50\xspace}
\newcommand{\rlmSubsetPriorsMin}{1\xspace}
\newcommand{\rlmSubsetSections}{719\xspace}
\newcommand{\rlmSubsetTest}{3,269\xspace}
\newcommand{\agrgAgentCandidates}{34\xspace}
\newcommand{\agrgAgentEligible}{20\xspace}
\newcommand{\agrgAgentLocations}{right lung, left lung, right costophrenic angle, left costophrenic angle, pleural space, diaphragm, cardiac silhouette, trachea, spine, neck\xspace}
\newcommand{\agrgAgentMaxClaims}{30\%\xspace}
\newcommand{\agrgAgentMinPairs}{30\xspace}
\newcommand{\agrgAgentNLocations}{10\xspace}
\newcommand{\agrgAgentPairs}{17,655\xspace}
\newcommand{\agrgAgentPassClaims}{20\xspace}
\newcommand{\rlmVThreeDiffAgrg}{$+$0.3\xspace}
\newcommand{\rlmVThreeDiffAgrgCI}{[$-$0.7, $+$1.5]\xspace}
\newcommand{\rlmVThreeDiffAgrgCrimson}{$-$0.012\xspace}
\newcommand{\rlmVThreeDiffAgrgCrimsonCI}{[$-$0.070, $+$0.054]\xspace}
\newcommand{\rlmVThreeDiffBothNoPrior}{$+$1.2\xspace}
\newcommand{\rlmVThreeDiffBothNoPriorCI}{[$+$0.3, $+$2.3]\xspace}
\newcommand{\rlmVThreeDiffBothNoPriorCrimson}{$+$0.065\xspace}

\newcommand{\rlmVThreeDiffBothNoPriorCxrfe}{$+$1.3\xspace}

\newcommand{\rlmVThreeDiffBothPrior}{$+$0.8\xspace}
\newcommand{\rlmVThreeDiffBothPriorCI}{[$-$0.4, $+$2.1]\xspace}
\newcommand{\rlmVThreeDiffList}{$+$0.5\xspace}
\newcommand{\rlmVThreeDiffListCI}{[$-$0.6, $+$1.6]\xspace}
\newcommand{\rlmVThreeDiffVsMaira}{$+$1.5\xspace}
\newcommand{\rlmVThreeDiffVsMairaCI}{[$-$0.6, $+$3.8]\xspace}
\newcommand{\valScoreMain}{0.619\xspace}
\newcommand{\valScoreMgInit}{0.596\xspace}
\newcommand{\valScoreSplit}{0.609\xspace}

\newcommand{\viewAgreeFrontal}{98.8\%\xspace}
\newcommand{\viewAgreeFrontalRex}{94.6\%\xspace}
\newcommand{\viewAgreeLateral}{99.4\%\xspace}
\newcommand{\viewAgreeLateralRex}{94.7\%\xspace}
\newcommand{\viewDropShare}{1.0\%\xspace}
\newcommand{\viewImages}{881,045\xspace}
\newcommand{\viewKeepClavicle}{20\%\xspace}
\newcommand{\viewKeepHeart}{20\%\xspace}
\newcommand{\viewKeepLung}{15\%\xspace}
\newcommand{\viewLabeled}{614,666\xspace}
\newcommand{\viewRexLabeledShare}{11\%\xspace}
\newcommand{\viewSwapShare}{0.5\%\xspace}
\newcommand{\viewSwapShareRex}{2.1\%\xspace}
\newcommand{\vindrGlobalClasses}{5\xspace}
\newcommand{\vindrGrgLoSentences}{3,321\xspace}
\newcommand{\vindrGrgLoUnboxedShare}{78\%\xspace}
\newcommand{\vindrGrgReports}{18,000\xspace}
\newcommand{\vindrLoBoxesExtended}{7,775\xspace}
\newcommand{\vindrLoBoxesNative}{1,957\xspace}
\newcommand{\vindrLoImagesExtended}{3,321\xspace}
\newcommand{\vindrLoImagesNative}{1,414\xspace}
\newcommand{\vindrLoSubclasses}{7\xspace}
\newcommand{\vindrLocalClasses}{22\xspace}
\newcommand{\vindrMergeIou}{0.3\xspace}
\newcommand{\vindrMislabelDropped}{25\xspace}

\title{\ours: A Multi-Task VLM for Multi-View Grounding of Findings and Anatomy in Chest X-rays}

\author{
    Pablo Messina\textsuperscript{1,2,3},
    Andrés Villa\textsuperscript{4},
    Karen Sanchez\textsuperscript{4},
    Juan León Alcázar\textsuperscript{4},
    Carlos Hinojosa\textsuperscript{4}, \\
    Cecilia Besa\textsuperscript{1,3},
    Denis Parra\textsuperscript{1,2,3},
    Alvaro Soto\textsuperscript{1,2},
    Bernard Ghanem\textsuperscript{4} \\
    \textsuperscript{1}Pontificia Universidad Católica de Chile,
    \textsuperscript{2}CENIA,
    \textsuperscript{3}iHEALTH,
    \textsuperscript{4}KAUST \\
    {\tt\small \{pamessina,cbesa\}@uc.cl, \{dparra,asoto\}@ing.puc.cl,} \\
    {\tt\small \{andres.villa,karen.sanchez,juancarlo.alcazar,carlos.hinojosa,bernard.ghanem\}@kaust.edu.sa}
}

\begin{document}
\twocolumn[{%
\renewcommand\twocolumn[1][]{#1}%
\maketitle
\vspace{-1.5em}
\begin{center}
\begin{minipage}[c]{0.26\textwidth}\centering
\includegraphics[width=0.49\linewidth,height=3.8cm,keepaspectratio]{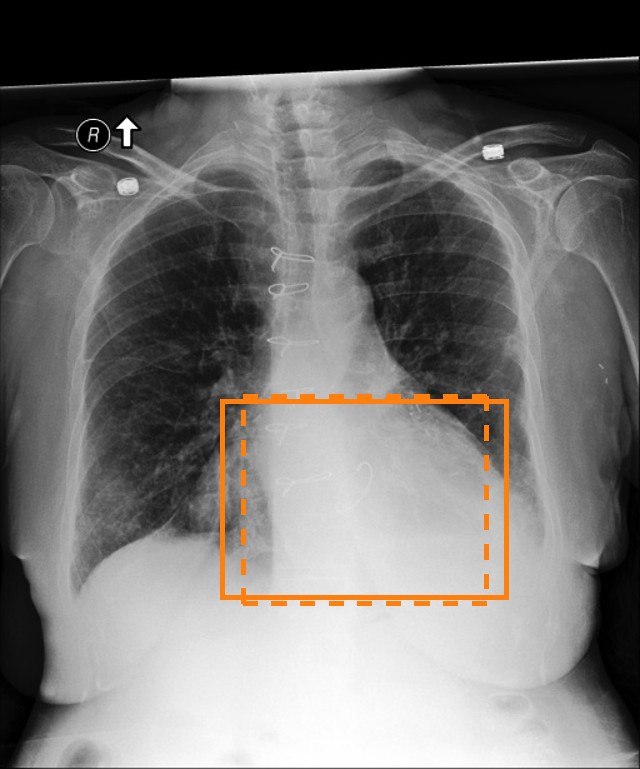}\hfill
\includegraphics[width=0.49\linewidth,height=3.8cm,keepaspectratio]{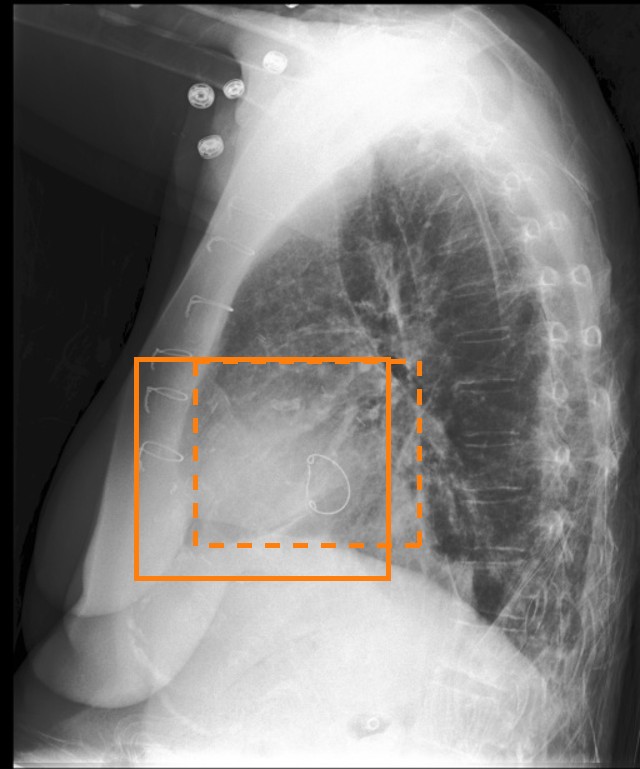}\\[1pt]
{\scriptsize One MIMIC-CXR test study: frontal (A), lateral (B)}
\end{minipage}\hfill
\begin{minipage}[c]{0.25\textwidth}
{\scriptsize\raggedright\textbf{Finding-conditioned (\fcrg)}\par\textbf{Q:} \texttt{Is aortic calcification present?}\par\textbf{A:} \texttt{There is calcification along the contour of the thoracic aorta, therefore aortic calcification is definitely present.}\par}
\smallskip
{\scriptsize\raggedright\textbf{Anatomy-grounded (\agrg)}\par\textbf{Q:} \texttt{Locate and describe the cardiac silhouette.}\par\textbf{A:} \texttt{Location of the cardiac silhouette: A:frontal \textcolor[HTML]{FF7F0E}{\textbf{[0.57,0.65,0.45,0.26]}} B:lateral \textcolor[HTML]{FF7F0E}{\textbf{[0.41,0.61,0.40,0.29]}}. Description: The heart is enlarged.}\par}

\end{minipage}\hfill
\vrule\hfill
\begin{minipage}[c]{0.44\textwidth}\centering
\newcommand{\teaserEnsemble}{11 findings, among them prosthetic cardiac valve, enlarged cardiac silhouette, support device present}
\newcommand{\teaserFindings}{Midline sternotomy wires are present with a prosthetic cardiac valve projected over the cardiac silhouette. The cardiac silhouette is enlarged. \dots}
\newcommand{\teaserImpression}{1. Median sternotomy wires and prosthetic cardiac valve in place. \dots}
\newcommand{\teaserAskA}{prosthetic cardiac valve}
\newcommand{\teaserVerdictA}{definitely present}
\newcommand{\teaserSaysA}{A mechanical or bioprosthetic valve apparatus is projected over the cardiac silhouette.}
\newcommand{\teaserAskB}{enlarged cardiac silhouette}
\newcommand{\teaserVerdictB}{definitely present}
\newcommand{\teaserSaysB}{The cardiac silhouette is enlarged.}
\newcommand{\teaserAskC}{support device present}
\newcommand{\teaserVerdictC}{definitely present}
\newcommand{\teaserSaysC}{There are sternotomy wires and a prosthetic heart valve.}

\begin{tikzpicture}[
    font=\tiny,
    box/.style={draw=black!55, rounded corners=2pt, align=left, inner sep=2.5pt, text width=#1},
    box/.default=3.3cm,
    arr/.style={-{Latex[length=1.5mm]}, semithick, black!70},
    lab/.style={font=\tiny\itshape, black!70, inner sep=1pt},
  ]
  \node[box, fill=black!4] (ens) at (0,0)
    {\textbf{Classifier ensemble}: proposes \teaserEnsemble};
  \node[box, fill=orange!9, anchor=north] (mag) at ([yshift=-3.5mm]ens.south)
    {\textbf{\ours} (\fcrg): \emph{Is \textless finding\textgreater\ present?}\\[1pt]
     $\triangleright$ \teaserAskA: \textit{\teaserVerdictA}. ``\teaserSaysA''\\
     $\triangleright$ \teaserAskB: \textit{\teaserVerdictB}. ``\teaserSaysB''\\
     $\triangleright$ \teaserAskC: \textit{\teaserVerdictC}. ``\teaserSaysC''};
  \node[box=3.05cm, anchor=north west] (in) at ([xshift=7.3mm]ens.north east)
    {report sections (indication, history, technique, comparison);
     \textit{optional:} prior reports, \texttt{prior\_report\_at(i)}};
  \node[box=3.05cm, fill=blue!5, anchor=north] (agent) at ([yshift=-3.5mm]in.south)
    {\textcolor[HTML]{3776AB}{\normalsize\faPython}\ \textbf{LLM agent in a Python REPL}
     (text only, no image)\\[1pt]
     \texttt{>>> out = ens\_fcrg()}\\
     \texttt{>>> print(out)}\\
     \texttt{>>> answer["content"] = \{...\}}};
  \node[box=3.05cm, fill=green!6, anchor=north] (rep) at ([yshift=-3.5mm]agent.south)
    {\textbf{Report.} \textit{Findings:} \teaserFindings\\[1pt]
     \textit{Impression:} \teaserImpression};
  \node[lab, anchor=south] (img) at ([yshift=1.5mm]ens.north) {frontal and lateral images};
  \draw[arr] (img) -- (ens);
  \draw[arr] (img.west) -| ([xshift=-2mm]ens.west) |- (mag.west);
  \draw[arr] (ens) -- node[lab, right] {each finding} (mag);
  \draw[arr] (agent.west -| mag.east) -- (agent.west);
  \draw[arr] (in) -- (agent);
  \draw[arr] (agent) -- (rep);
\end{tikzpicture}

\end{minipage}


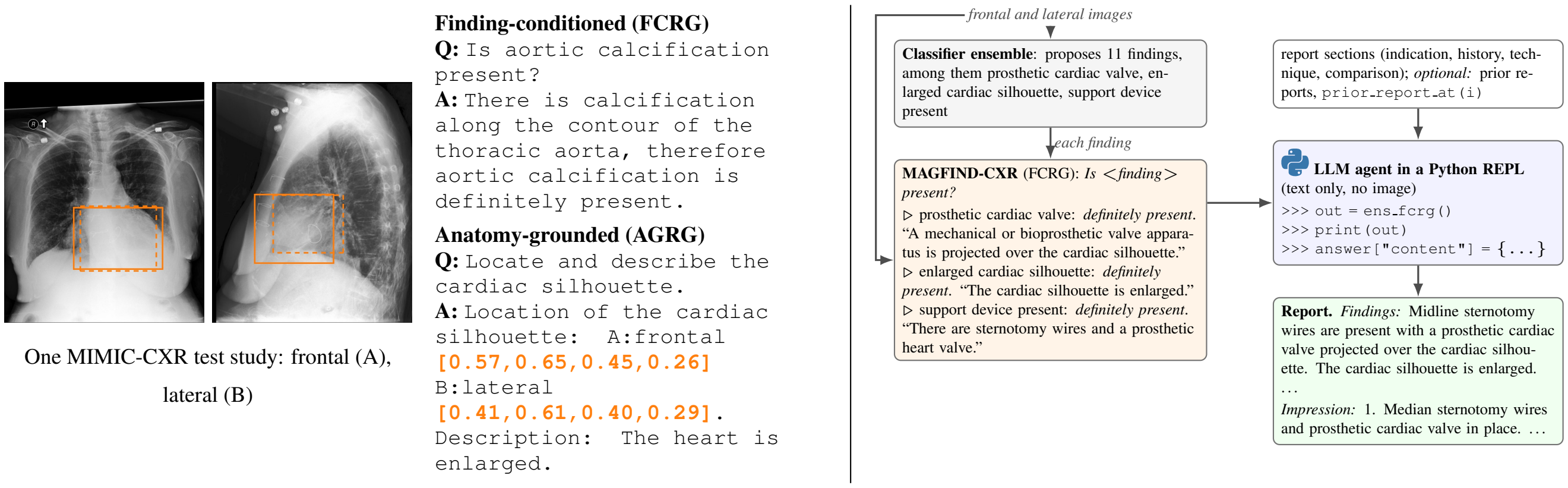
\captionof{figure}{\textbf{One test study, two views, one model.} Left:
\ours answers a question about a named finding with the image evidence and a
verdict (\fcrg), and locates and describes an anatomical region on both the
frontal and the lateral view (\agrg; solid boxes: \ours, dashed: reference).
Right: a text-only LLM agent writes the report for the same study; a
classifier ensemble decides which findings are reported, and \ours's answers
about them describe each one.}
\label{fig:teaser}
\end{center}
\vspace{1em}
}]
\begin{abstract}
A chest X-ray report can be fluent and still unverifiable: current vision-language models state findings without pointing to the image evidence behind them, and the grounding data that could teach them is scarce, mostly frontal, and mostly abnormal. We present \ours, a chest X-ray model trained jointly on four grounded tasks: phrase grounding, grounded report generation, anatomy-grounded report generation, which we extend to lateral views and four datasets, and a new task, finding-conditioned report generation, in which the model describes the image evidence for one named finding before stating whether it is present, including when it is not. We build their data from \cxrReportsTotal reports of four public datasets, with LLM-extracted finding and anatomy descriptions, anatomy boxes on both views, and report labels for \cxrClasses classes, extend phrase grounding to \pgNumDatasets datasets, and train with a hierarchical, error-driven curriculum. \ours localizes anatomy on lateral views almost as well as on frontal ones, where compared models largely fail (IoU \agrgLocLateralOurs vs.\ at most \agrgLocLateralMFourCXR), answers finding questions more accurately than report-generation models (balanced accuracy \fcrgBaOurs vs.\ \fcrgBaBestBaseline), and achieves the highest macro phrase-grounding IoU across \pgNumDatasets datasets. Used as a tool, it lets a text-only LLM agent, with a classifier ensemble deciding which findings to report, write better reports than the same LLM reading the images (average score \rlmAvgEnsFacetVTwo vs.\ \rlmAvgQwen). We will release code, data, labels, and checkpoints\ifreviewmode.\else\ at \projectlink.\fi
\end{abstract}

\section{Introduction}
\label{sec:intro}

Current vision-language models (VLMs) for chest radiographs write reports in plausible medical language~\cite{chexagent,chexone,bannur2024maira,sellergren2025medgemma}, but a radiologist who signs such a report must still check each of its statements against the image. A model can name a finding the image does not show, miss one it does, or describe an organ without having looked at it, and absences are the hardest to check: a report silent on pneumothorax may have ruled it out or missed it. Grounding, \ie tying each statement to the image evidence that supports it, makes these errors visible~\cite{bannur2024maira,messina2026cure}. It should also reach the lateral view, which radiologists read with the frontal one because it shows regions the frontal hides, such as the retrocardiac space.

Grounded report generators~\cite{bannur2024maira}, VLMs that add phrase grounding to report generation~\cite{chexagent,chexone,park2025m4cxr,deperrois2025radvlm,deria2026medmo}, and models that describe anatomical
regions~\cite{tanida2023interactive,muller2024chex} move in this direction (Sec.~\ref{sec:related_work}). CURE~\cite{messina2026cure} trained such tasks together and added anatomy-grounded report generation (\agrg) from Chest
ImaGenome~\cite{chestImagenome}, so that the model also locates and describes normal regions, not only the abnormalities that grounding boxes mark.

These models still learn from a narrow base. Region-level supervision comes from a few datasets, mostly frontal views, and mostly
abnormalities~\cite{mscxr,vindrcxr,padchest-gr}. Anatomy-level descriptions exist at scale, to our knowledge, only for MIMIC-CXR frontal images through Chest ImaGenome, so CURE's \agrg sees neither lateral views nor other hospitals. And no task asks a model the question a clinician asks of a study, such as ``is there pleural effusion?'', and expects the image evidence
behind the answer: chest X-ray VQA asks about findings but expects short answers~\cite{hu2023mimicdiffvqa}, and report generators address a finding only when their report happens to mention it.

We present \ours (\textbf{M}ulti-view \textbf{A}natomy and \textbf{G}rounded
\textbf{FIND}ings), a chest X-ray VLM trained jointly on four grounded tasks
that each supply evidence the others lack: (i) finding-conditioned report
generation (\fcrg), a new task that answers a clinician's question about one
named finding with its image evidence, present or absent; (ii)
anatomy-grounded report generation (\agrg), which locates and describes normal
anatomy too, now on frontal and lateral views (both in Fig.~\ref{fig:teaser});
(iii) phrase grounding (\pg) and (iv) grounded report generation (\grg), which
box the findings a phrase or a report names. We build \fcrg and \agrg from
the \cxrReportsTotal reports of four datasets with both views,
MIMIC-CXR~\cite{mimiccxr,johnson2019mimic}, CheXpert Plus~\cite{chexpertplus},
ReXGradient~\cite{rexgradient} and IU X-ray~\cite{iuxray}, with LLM-extracted
descriptions, \cxrClasses report labels and FleXray~\cite{butoi2026flexray}
anatomy boxes. These pools are large and imbalanced, so a curriculum driven by
the model's errors on a fixed validation probe decides what each task trains on.

Our contributions are:
\begin{itemize}
  \item \textbf{Finding-conditioned report generation (\fcrg), a new task.}
  Given the views of a study and a named finding, the model describes the image
  evidence and concludes whether the finding is present, so a negative answer
  is as checkable as a positive one. We release train, validation and test data
  for \fcrgFindings findings and report labels for \cxrClasses classes on all
  \cxrReportsTotal reports.
  \item \textbf{Multi-view anatomy grounding for report generation.}
  Anatomy descriptions and boxes on both frontal and lateral views across four
  datasets, beyond the MIMIC-CXR frontal images that anatomy-grounded data
  covered so far.
  \item \textbf{\ours, a grounded VLM that agents can query.} One VLM for the
  four tasks: compared with nine VLMs across tasks, it locates anatomy on frontal and
  lateral views where they largely fail, answers finding questions more
  accurately than report-generation VLMs, and reaches the highest macro IoU on
  phrase grounding over \pgNumDatasets datasets. In an agentic setup, a
  text-only LLM agent queries it about the findings a classifier ensemble
  selects, and writes better reports than the same LLM reading the images.
\end{itemize}

\section{Related Work}
\label{sec:related_work}

\mysection{Medical vision-language models.}
General biomedical VLMs such as LLaVA-Med~\cite{llavamed},
MedGemma~\cite{sellergren2025medgemma,medgemma15}, MedVersa~\cite{medversa}, and
MedMO~\cite{deria2026medmo} cover many modalities, while chest X-ray models such as
CheXagent~\cite{chexagent}, CheXOne~\cite{chexone}, LLaVA-Rad~\cite{llavarad},
MAIRA-1/2~\cite{hyland2023mairabase,bannur2024maira},
RaDialog~\cite{pellegrini2025radialog},
M4CXR~\cite{park2025m4cxr}, and RadVLM~\cite{deperrois2025radvlm} write reports
and answer questions about radiographs. Most are trained mainly on
report text, and only some can point to the image region behind a statement.

\mysection{Grounded and region-level report generation.}
Region-level supervision tied to report text comes mostly from MIMIC-CXR:
MS-CXR~\cite{mscxr} boxes report phrases, and Chest ImaGenome~\cite{chestImagenome}
links report sentences to anatomical regions on frontal images. Later sets add
grounded reports on other populations, such as PadChest-GR~\cite{padchest-gr}.
RGRG~\cite{tanida2023interactive} detects Chest ImaGenome regions and writes one
sentence per region; ChEX~\cite{muller2024chex} localizes and describes regions
on request; LLaVA-TA~\cite{cheng2026rethinking} generates findings per topic and
anatomy. MAIRA-2~\cite{bannur2024maira} writes grounded reports and reads lateral
and prior images, and multi-task models such as CheXagent~\cite{chexagent},
CheXOne~\cite{chexone}, M4CXR~\cite{park2025m4cxr},
RadVLM~\cite{deperrois2025radvlm,gundersen2026radvlmgrpo}, and
MedMO~\cite{deria2026medmo} add phrase grounding to report generation.
Multi-view and longitudinal inputs have mostly been studied
for ungrounded generation~\cite{bannur2023learning,liu2025mlrg,zhang2025libra}.
\ours extends CURE's \agrg~\cite{messina2026cure}, drawn from Chest ImaGenome, to
four report datasets and to frontal and lateral views,
with boxes from FleXray~\cite{butoi2026flexray} on every view and, on
MIMIC-CXR frontals, from Chest ImaGenome for its own regions.

\mysection{Finding labels, finding-conditioned generation and VQA.}
Finding labels are extracted from reports by rule-based labelers such as the
CheXpert labeler~\cite{irvin2019chexpert} or by learned ones such as
CheXbert~\cite{chexbert} and SRR-BERT~\cite{srrbert}. Several report
generators condition on such labels: PromptMRG~\cite{jin2024promptmrg} turns
classifier predictions into diagnostic prompts, and
RaDialog~\cite{pellegrini2025radialog} feeds predicted labels to its language
model. Chest X-ray VQA datasets such as MIMIC-Diff-VQA~\cite{hu2023mimicdiffvqa}
ask about findings but expect short answers, and conversational models such
as RadVLM~\cite{deperrois2025radvlm} answer presence questions in dialogue.
Our labels (a two-stage labeler that combines regular expressions with an LLM,
for \cxrClasses classes on four datasets) are not a model input; they only select
which findings \fcrg asks about. Unlike VQA, \fcrg answers with the image
evidence and a graded verdict, also when the finding is absent.

\mysection{LLM agents for chest X-rays.}
LLM agents combine specialist tools to interpret chest X-rays:
MedRAX~\cite{fallahpour2025medrax} calls classification, segmentation,
grounding and report generation tools, and RadAgents~\cite{zhang2026radagents}
orchestrates tools in a radiologist-like workflow and checks their outputs
against each other. Our agent writes and runs Python code over several turns, as in
CodeAct~\cite{wang2024codeact}, and reads the answers of \ours as a tool.

\mysection{Multi-task and curriculum learning.}
Multi-task training must balance tasks that compete for capacity, through loss
weights~\cite{kendall2018multi}, gradient
manipulation~\cite{sener2018multi,yu2020gradient}, or the sampling of training
data. Curriculum learning~\cite{bengio2009curriculum,hacohen2019power} and
self-paced learning~\cite{kumar2010self,jiang2015self} order or reweight
examples by difficulty. CURE~\cite{messina2026cure} samples data sources and
classes in proportion to the model's error on held-out data. Our curriculum
extends this to a tree of classes and datasets within each task, scored on a
fixed validation probe.

\section{Method}
\label{sec:method}

\begin{figure*}[t]
  \centering
  \input{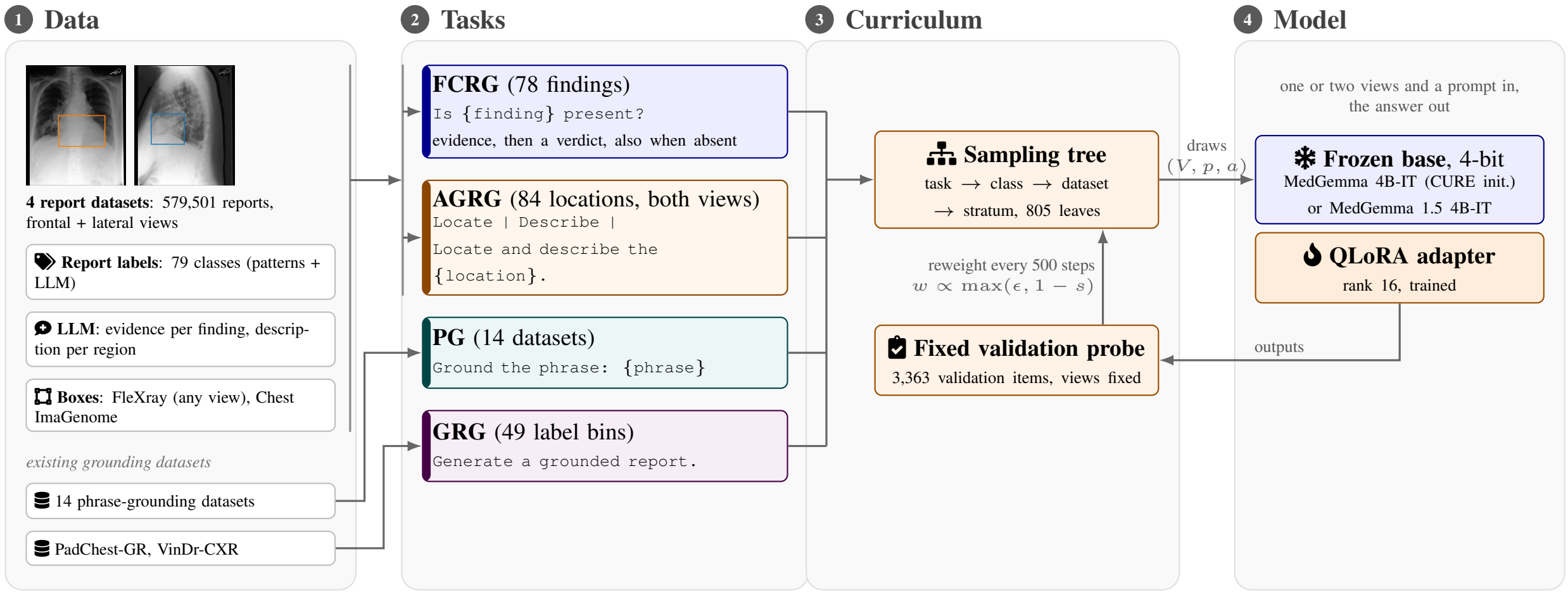}
  \caption{\textbf{Overview of \ours.} Report labels, LLM-written evidence and
  descriptions, and FleXray and Chest ImaGenome boxes from four report datasets
  build \fcrg and \agrg; \pg and \grg come from existing grounding datasets. A
  sampling tree draws training triples (views $V$, prompt $p$, answer $a$), and
  every \curEvery steps the model's errors on a fixed validation probe reweight
  it (Sec.~\ref{sec:curriculum}).}
  \label{fig:method}
\end{figure*}

\ours fine-tunes a medical VLM to show its evidence on four tasks, each
grounding a different kind of statement (Fig.~\ref{fig:method}):
Sec.~\ref{sec:tasks} defines them, Sec.~\ref{sec:data} builds \fcrg and \agrg
from four report datasets, and Sec.~\ref{sec:curriculum} chooses what the model
trains on.

\subsection{Tasks}
\label{sec:tasks}

A training example is a triple $(V, p, a)$: an ordered tuple $V$ of one or two
views of a study, a prompt $p$, and an answer $a$. Each task defines the
prompt-answer pairs a study yields (one per finding for \fcrg, one per
anatomical location for \agrg) and the views each pair is shown with: a frontal
(a lateral when the study has none) and, with probability 0.5, any other image
of the study, in random order; \agrg Locate draws only views with a box. \pg
and \grg use a single image. Boxes are normalized \texttt{[cx,cy,w,h]}; in \agrg
answers, each box is tagged with its image's position and view (\eg,
\texttt{A:frontal} and \texttt{B:lateral}, or \texttt{A:lateral} and
\texttt{B:frontal} when the lateral comes first), also when only one image is
given. Sec.~\ref{sec:suppl_data} gives the prompt and an
example answer for every task.

\mysection{Finding-conditioned report generation (\fcrg).}
The prompt asks the question a clinician brings to a study,
\texttt{Is \{finding\} present?}, for one of \fcrgFindings findings. The target describes, in words rather than boxes, the image evidence for that finding and ends with a verdict:
definitely or likely present, definitely or likely absent, or uncertain
(Fig.~\ref{fig:teaser}). An absent answer also states its evidence, \eg
\textit{There is no definite meniscus or dependent opacity in the pleural
spaces, therefore a pleural effusion is likely absent}, so a negative verdict
is as checkable as a positive one.

\mysection{Anatomy-grounded report generation (\agrg).}
Grounding boxes mostly mark abnormalities, so \agrg asks about anatomical
regions in three subtasks, \texttt{Locate the \{location\}.}, \texttt{Describe the
\{location\}.} and \texttt{Locate and describe the \{location\}.}, over
\treeAgrgLocate, \treeAgrgDescribe and \treeAgrgLocateDescribe
anatomical names (\treeAgrgLocation\ in all). CURE~\cite{messina2026cure} learned \agrg from Chest ImaGenome on
MIMIC-CXR frontals only; ours spans four datasets and both views, and boxes
from FleXray~\cite{butoi2026flexray}, which segments anatomy on any view, add
structures such as the sternum, individual ribs and vertebrae (raising
Locate from \agrgCureLocate to \agrgOursLocate names; Sec.~\ref{sec:suppl_agrg_cure}).

\mysection{Phrase grounding (\pg).}
\texttt{Ground the phrase: \{phrase\}} over \pgNumDatasets public datasets with
boxes, masks, or line traces (all turned into boxes); the phrase is report text
(MS-CXR phrases; PadChest-GR and LATTE-CXR~\cite{latte_cxr,ghelichkhan2025latte} sentences,
alongside their label names), a templated lesion and location
(MIMIC-ILS~\cite{mimic_ils,choi2026ils}), or the dataset's class name
(the rest; Sec.~\ref{sec:suppl_pg_phrases}). Sec.~\ref{sec:suppl_data} lists the datasets
and their counts.

\mysection{Grounded report generation (\grg).}
\texttt{Generate a grounded report.} on PadChest-GR~\cite{padchest-gr} and
VinDr-CXR~\cite{vindrcxr}, whose reports we template from labels and merged
reader boxes (Sec.~\ref{sec:suppl_vindr}). For sampling, each report is filed
under a label bin for every finding it reports, or under \textit{no finding}
(\grgBins bins).

\subsection{Data construction}
\label{sec:data}

\mysection{Anatomy descriptions and boxes.}
View metadata is unreliable (IU X-ray has none), so we tag every image as
frontal or lateral from its FleXray~\cite{butoi2026flexray} boxes with a
geometric rule; where metadata exists, the tags agree with it on
\viewAgreeFrontal of frontals and \viewAgreeLateral of laterals
(Sec.~\ref{sec:suppl_views}). On MIMIC-CXR frontals, Chest
ImaGenome~\cite{chestImagenome} boxes its own regions and FleXray every other
structure; all other images use FleXray boxes. For Describe,
\fcrgPromptModel~\cite{gemini35flashlite} reads a report and one location and
writes what the report says about it on the current study (comparisons and
history removed, hedges kept), or that it is not mentioned, and flags whether
the description mentions an abnormality. IU X-ray is annotated in full and the
other datasets on stratified samples, so that \agrgDescTrain training exams
carry descriptions (Sec.~\ref{sec:suppl_pipelines}).

\mysection{Finding annotations.}
Findings use two pipelines. The first labels all \cxrReportsTotal reports for
\cxrClasses classes: per-class regular expressions propose candidate
report-class pairs, and Gemini 2.5 Flash-Lite~\cite{comanici2025gemini25}
assigns each pair one of five presence levels (Sec.~\ref{sec:suppl_cxr79}). The
second writes the \fcrg targets: for each of \fcrgFindings findings and each
dataset, the labels select studies where the finding is present and studies
where it is not, preferring reports that explicitly negate it. \fcrgPromptModel
then returns, per report and finding, the report evidence, a five-level verdict,
and the training target: a description of the image evidence ending in the
verdict (\fcrgRowsTrain examples). Answers saying that the
report never addresses the finding are dropped, and for \fcrgTemplateFindings
findings that radiologists rarely negate, templated absences are added. The
\agrg descriptions above come from a third pipeline built in a similar way;
prompts and sampling details are in Sec.~\ref{sec:suppl_pipelines}.

\mysection{Annotation quality.}
We froze the \fcrg prompt after checks on hand-picked hard cases (verdict
agreement \fcrgDevAgree), an agent-reviewed set of positive and negative pairs, and the
output format
(Sec.~\ref{sec:suppl_annotation}). A radiologist then rated a coverage sample
of the released annotations: of \reviewFcrgN \fcrg
statements, \reviewFcrgCorrectPct are correct, \reviewFcrgPartlyPct partly
correct and \reviewFcrgIncorrectPct incorrect; all \reviewAgrgN \agrg
descriptions are correct (Sec.~\ref{sec:suppl_annotation} details both).

\subsection{Hierarchical error-aware curriculum}
\label{sec:curriculum}

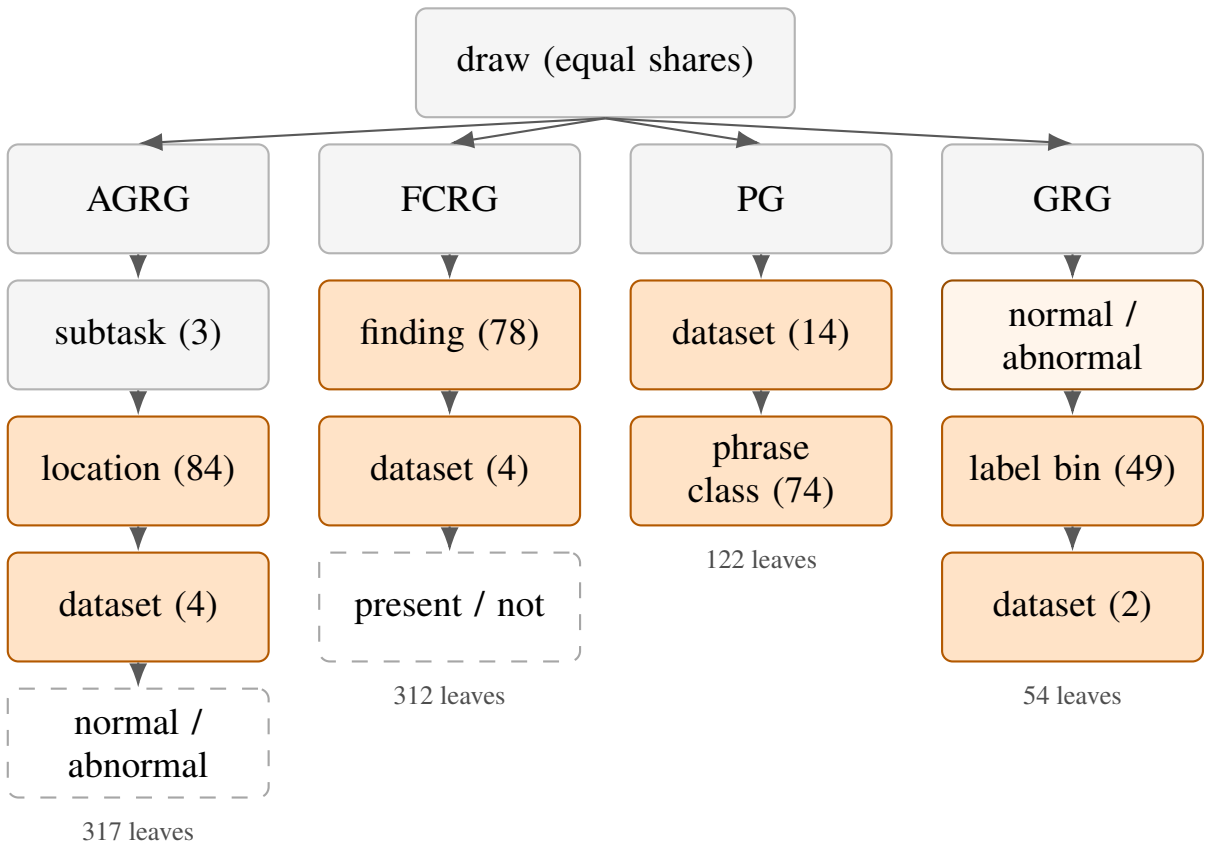
\begin{figure}[t]
\centering
\begin{tikzpicture}[
    font=\scriptsize,
    level/.style={draw, rounded corners=2pt, align=center, text width=1.62cm,
                  minimum height=0.72cm, inner sep=1.5pt},
    moving/.style={level, fill=orange!22, draw=orange!70!black},
    fixed/.style={level, fill=gray!8, draw=gray!60},
    stratum/.style={level, dashed, draw=gray!70, fill=white},
    optional/.style={level, fill=orange!8, draw=orange!60!black},
    edge/.style={-{Latex[length=1.6mm]}, gray!70!black},
    count/.style={font=\tiny, text=gray!60!black},
]
\def\dx{2.06}
\def\dy{0.9}
\node[fixed, text width=2.4cm] (root) at (1.5*\dx, 0) {draw (equal shares)};

\foreach \i/\name/\group in {0/agrg/\agrg, 1/fcrg/\fcrg, 2/pg/\pg, 3/grg/\grg} {
  \node[fixed] (\name) at (\i*\dx, -\dy) {\group};
  \draw[edge] (root.south) -- (\name.north);
}

\node[fixed]  (a1) at (0, -2*\dy) {subtask (\treeAgrgSubtask)};
\node[moving] (a2) at (0, -3*\dy) {location (\treeAgrgLocation)};
\node[moving] (a3) at (0, -4*\dy) {dataset (\treeAgrgDataset)};
\node[stratum] (a4) at (0, -5*\dy) {normal / abnormal};
\node[moving] (f1) at (\dx, -2*\dy) {finding (\treeFcrgFinding)};
\node[moving] (f2) at (\dx, -3*\dy) {dataset (\treeFcrgDataset)};
\node[stratum] (f3) at (\dx, -4*\dy) {present / not};
\node[moving] (p1) at (2*\dx, -2*\dy) {dataset (\treePgDataset)};
\node[moving] (p2) at (2*\dx, -3*\dy) {phrase class (\treePgClass)};
\node[optional] (g1) at (3*\dx, -2*\dy) {normal / abnormal};
\node[moving] (g2) at (3*\dx, -3*\dy) {label bin (\treeGrgBin)};
\node[moving] (g3) at (3*\dx, -4*\dy) {dataset (\treeGrgDataset)};

\foreach \a/\b in {agrg/a1, a1/a2, a2/a3, fcrg/f1, f1/f2, pg/p1, p1/p2, grg/g1, g1/g2, g2/g3}
  \draw[edge] (\a) -- (\b);
\foreach \a/\b in {a3/a4, f2/f3}
  \draw[edge, dashed] (\a) -- (\b);

\node[count] at (0, -5.65*\dy) {\treeAgrgLeaves{} leaves};
\node[count] at (\dx, -4.65*\dy) {\treeFcrgLeaves{} leaves};
\node[count] at (2*\dx, -3.65*\dy) {\treePgLeaves{} leaves};
\node[count] at (3*\dx, -4.65*\dy) {\treeGrgLeaves{} leaves};
\end{tikzpicture}
\caption{\textbf{Curriculum sampling tree.} A draw descends from the root to a
leaf. Orange levels are reweighted from the model's errors on the probe every
\curEvery steps (Eq.~\ref{eq:update}); gray levels keep fixed shares. The
normal/abnormal split of \grg (light orange) is fixed at one half, or reweighted
in the adaptive split variant. Dashed: strata within a leaf (Locate leaves are not split). \treeLeaves leaves in total.}
\label{fig:curriculum_tree}
\end{figure}

\mysection{Sampling tree.}
A run draws only \statTrainExamples\ of the \statTrainPool\ training pairs,
whose classes and datasets are highly imbalanced, so we spend the draws where
the model errs. Each draw descends a tree from the root to a leaf
(Fig.~\ref{fig:curriculum_tree}). The root picks one of the \curGroups task
groups with equal probability, and each group has its own levels: \agrg:
subtask $\rightarrow$ location $\rightarrow$ dataset; \fcrg: finding
$\rightarrow$ dataset; \pg: dataset $\rightarrow$ phrase class; \grg: normal or
abnormal $\rightarrow$ label bin $\rightarrow$ dataset. Each node holds
normalized weights over its children, uniform at the start. Where the label is
skewed, a leaf is split into strata (normal or abnormal \agrg descriptions,
present or not \fcrg rows) so that a small minority is still seen without being
over-repeated (Sec.~\ref{sec:suppl_curriculum}).

\mysection{Error-driven update.}
Before training we draw a fixed validation probe of \curProbeItems examples,
views included, with examples in every leaf except the two VinDr-CXR edema
leaves, one in \pg and one in \grg (VinDr-CXR's official test split has no
edema). Every \curEvery steps each output
is scored in $[0,1]$ (IoU for boxes, CXRFEScore~\cite{messina2024extracting}
for text, a verdict score for \fcrg); a leaf scores the mean over its probe
examples and an inner node the mean of its children. Each node $n$ on a class or
dataset level then resets the weights of its children $c$ from their scores $s_c$:
\begin{equation}
\label{eq:update}
w_{n,c} = \frac{\max(\epsilon,\, 1 - s_c)}{\sum_{c'} \max(\epsilon,\, 1 - s_{c'})},
\qquad \epsilon = \curFloor,
\end{equation}
so children the model does worse on are drawn more often; the checkpoint with
the highest mean group score is kept. The group and \agrg subtask levels stay
fixed, since the groups' scores are not on a common scale. The \grg
normal/abnormal split is fixed at one half or, in the adaptive split variant,
reweighted within \implSplitMin--\implSplitMax; as one of the \grgBins bins, normal
reports (\grgNormalShare of \grg training data) would otherwise get about
$1/\grgBins$ of the draws (Sec.~\ref{sec:suppl_curriculum}).

\section{Experiments}
\label{sec:experiments}

The experiments ask whether \ours grounds findings better than prior models
(Secs.~\ref{sec:pg_results}--\ref{sec:grg_results}), answers finding questions
with checkable evidence (Sec.~\ref{sec:fcrg_results}), locates anatomy on
laterals (Sec.~\ref{sec:agrg_results}), and helps an agent write reports
(Sec.~\ref{sec:rlm}).

\subsection{Setup}
\label{sec:setup}

\mysection{Datasets.} Counts, annotation and splits per task and dataset:
Sec.~\ref{sec:suppl_data}.

\mysection{Metrics.}
\pg and \agrg Locate are scored by the IoU between the union of predicted boxes
and the union of gold boxes. \grg is scored with two IoUs on disjoint report
sets, unboxed ($1$ when neither side
has a box, $0$ when the model boxes a report with none) and boxed (reports with
a gold box), and with CXRFEScore~\cite{messina2024extracting},
CXR-BERT~\cite{cxrbert} and SRR-BERT~\cite{srrbert} on normal and abnormal
reports; the hybrid averages the text mean and the IoU mean. For \fcrg,
predicted and reference verdicts (Sec.~\ref{sec:data}) are collapsed to present
or absent; reference-uncertain pairs are left out, and a predicted uncertain
verdict is wrong. Pairs cover only findings the report addresses, by name
or through a normal statement about the finding's region, so these scores measure how well a model verifies a candidate finding, not detection.
We report balanced accuracy, sensitivity, specificity and AUROC (ranking by the
five-level verdict, or by the predicted probability for the classifier
ensemble), averaged over the \fcrgEvalClasses findings with at least
five pairs per side, and per group: the \fcrgTierDevice devices, and head, medium
and tail thirds of the remaining findings by training prevalence. All models are compared on
a frozen subset of the test set with at least \fcrgSubsetK present and
\fcrgSubsetK absent pairs per finding where available (\fcrgSubsetPairs pairs,
\fcrgSubsetStudies studies); CheXpert Plus, which has no test split,
contributes validation studies, some of them in the probe used to select our
checkpoints. \agrg Describe is scored with CXRFEScore and SRR-BERT against the
reference description, and by how often a description states an abnormality
at a location the report does not mention. Spreads are standard deviations
over 1,000 bootstrap replicates of the studies (images for \pg), resampled
within each dataset; Sec.~\ref{sec:suppl_eval} gives every definition.
Sec.~\ref{sec:suppl_qual} shows one test answer per task.

\mysection{Baselines.}
\pg and \agrg Locate compare CheXagent~\cite{chexagent}, CheXOne~\cite{chexone},
M4CXR~\cite{park2025m4cxr}, MedMO-4B~\cite{deria2026medmo},
MAIRA-2~\cite{bannur2024maira} and CURE~\cite{messina2026cure}, each with its
own grounding prompt (Sec.~\ref{sec:suppl_eval}); \grg compares MAIRA-2 and
CURE. For \fcrg, MAIRA-2, CheXagent, CXRMate-RRG24~\cite{cxrmate-rrg24},
MedGemma 1.5~\cite{medgemma15} and UniRG-CXR~\cite{liu2026scaling} write a
report from the current study, which \fcrgPromptModel reads with the annotation
prompt; a finding the report does not mention counts as absent. As a detection
reference, a classifier ensemble combines three image encoders, each fine-tuned with a
linear head on our report labels (RAD-DINO-MAIRA-2~\cite{bannur2024maira},
MedSigLIP~\cite{sellergren2025medgemma}, and the UniFormer of
CXRMate-RRG24~\cite{cxrmate-rrg24}) and two
zero-shot models (WhyXrayCLIP~\cite{yang2024textbook}, CARZero~\cite{lai2024carzero}),
with per-class thresholds tuned on validation for balanced accuracy or for F1
(Sec.~\ref{sec:suppl_fcrg_eval}).

\mysection{Implementation.}
We fine-tune with QLoRA~\cite{dettmers2023qlora} in two stages of \implSteps
steps (Sec.~\ref{sec:suppl_impl}) and train three configurations: from
CURE~\cite{messina2026cure} (its base model \implCureBase~\cite{sellergren2025medgemma}
and its adapter) with the \grg normal/abnormal split fixed at one half; the same
with the split reweighted within \implSplitMin--\implSplitMax
(Sec.~\ref{sec:curriculum}); and a new adapter on \implMgBase~\cite{medgemma15}
(MG 1.5 in the tables) with the reweighted split. All three are scored on the
same validation probe; we report as \ours the one with the highest mean group
score on it (Sec.~\ref{sec:curriculum}), the first (\valScoreMain,
against \valScoreSplit\ and \valScoreMgInit). The other two are ablations
(Sec.~\ref{sec:ablations}), grey in the tables and not ranked.

\subsection{Phrase grounding}
\label{sec:pg_results}

\begin{table*}[t]
\centering
\caption{\textbf{Phrase grounding.} Mean union IoU on the test split of each
dataset; the subscript is the bootstrap standard deviation. Macro Avg.\ is the
unweighted mean of the dataset means. \textbf{Bold}: best per row;
\underline{underlined}: second best. Grey: ablations of \ours
(Sec.~\ref{sec:ablations}), not ranked.
$^\dagger$CURE, and possibly other baselines, trained on \pgMsCxrLeakN of these
\pgMsCxrAllN pairs (MS-CXR's official train split; our split follows
MIMIC-CXR's), and \ours and its adaptive-split ablation start from CURE's adapter. The
next row keeps the other \pgMsCxrCleanN pairs, and Macro Avg.\ uses it.
$^\ddagger$Some test images are in MS-CXR's train split, with other phrases and
boxes.}
\label{tab:pg}
\resizebox{\textwidth}{!}{\setlength{\tabcolsep}{4pt}
\footnotesize
\begin{tabular}{l r c c c c c c c c c}
\toprule
Dataset & $n$ & \shortstack{CheXagent\\\cite{chexagent}} & \shortstack{CheXOne\\\cite{chexone}} & \shortstack{M4CXR\\\cite{park2025m4cxr}} & \shortstack{MedMO-4B\\\cite{deria2026medmo}} & \shortstack{MAIRA-2\\\cite{bannur2024maira}} & \shortstack{CURE\\\cite{messina2026cure}} & \ours & \textcolor{gray}{\shortstack{\textit{w/ adapt.}\\\textit{split}}} & \textcolor{gray}{\shortstack{\textit{w/ MG 1.5,}\\\textit{adapt.}}} \\
\midrule
BrachioLab~\cite{brachiolab,wang2017chestx} & 280 & \pmv{0.125}{.011} & \pmv{0.250}{.010} & \pmv{\underline{0.528}}{.017} & \pmv{0.142}{.012} & \pmv{0.066}{.009} & \pmv{0.469}{.016} & \pmv{\textbf{0.751}}{.009} & \textcolor{gray}{\pmv{0.752}{.009}} & \textcolor{gray}{\pmv{0.738}{.009}} \\
ChestX-Det~\cite{chestx_det} & 706 & \pmv{0.207}{.009} & \pmv{0.192}{.008} & \pmv{\underline{0.323}}{.009} & \pmv{0.139}{.007} & \pmv{0.182}{.009} & \pmv{0.271}{.008} & \pmv{\textbf{0.364}}{.010} & \textcolor{gray}{\pmv{0.361}{.010}} & \textcolor{gray}{\pmv{0.355}{.010}} \\
CheXlocalize~\cite{chexlocalize} & 334 & \pmv{0.308}{.011} & \pmv{0.250}{.010} & \pmv{0.386}{.012} & \pmv{0.191}{.010} & \pmv{0.281}{.015} & \pmv{\underline{0.457}}{.014} & \pmv{\textbf{0.543}}{.014} & \textcolor{gray}{\pmv{0.548}{.014}} & \textcolor{gray}{\pmv{0.524}{.014}} \\
LATTE-CXR~\cite{latte_cxr,ghelichkhan2025latte}$^\ddagger$ & 1,775 & \pmv{0.367}{.007} & \pmv{0.321}{.007} & \pmv{0.340}{.007} & \pmv{0.170}{.006} & \pmv{\underline{0.373}}{.009} & \pmv{\textbf{0.448}}{.009} & \pmv{\textbf{0.448}}{.008} & \textcolor{gray}{\pmv{0.455}{.008}} & \textcolor{gray}{\pmv{0.457}{.007}} \\
MIMIC-ILS~\cite{mimic_ils,choi2026ils} & 2,892 & \pmv{0.421}{.005} & \pmv{0.358}{.005} & \pmv{0.430}{.005} & \pmv{0.222}{.005} & \pmv{0.460}{.005} & \pmv{\underline{0.491}}{.004} & \pmv{\textbf{0.601}}{.005} & \textcolor{gray}{\pmv{0.600}{.005}} & \textcolor{gray}{\pmv{0.599}{.005}} \\
MS-CXR~\cite{mscxr} (all)$^\dagger$ & 127 & \pmv{0.581}{.017} & \pmv{0.484}{.019} & \pmv{0.653}{.023} & \pmv{0.231}{.016} & \pmv{0.665}{.018} & \pmv{\textbf{0.798}}{.016} & \pmv{\underline{0.691}}{.015} & \textcolor{gray}{\pmv{0.697}{.017}} & \textcolor{gray}{\pmv{0.622}{.017}} \\
MS-CXR (not in its train split) & 28 & \pmv{0.541}{.040} & \pmv{0.472}{.043} & \pmv{\textbf{0.653}}{.052} & \pmv{0.161}{.028} & \pmv{0.580}{.047} & \pmv{0.579}{.039} & \pmv{\underline{0.591}}{.041} & \textcolor{gray}{\pmv{0.602}{.042}} & \textcolor{gray}{\pmv{0.581}{.044}} \\
NODE21~\cite{node21} & 100 & \pmv{\underline{0.117}}{.016} & \pmv{0.039}{.009} & \pmv{0.082}{.013} & \pmv{0.028}{.009} & \pmv{0.007}{.003} & \pmv{0.048}{.010} & \pmv{\textbf{0.165}}{.020} & \textcolor{gray}{\pmv{0.179}{.019}} & \textcolor{gray}{\pmv{0.205}{.022}} \\
Object-CXR~\cite{object_cxr} & 100 & \pmv{\underline{0.344}}{.023} & \pmv{0.138}{.018} & \pmv{0.021}{.004} & \pmv{0.030}{.012} & \pmv{0.004}{.002} & \pmv{0.042}{.009} & \pmv{\textbf{0.347}}{.025} & \textcolor{gray}{\pmv{0.339}{.025}} & \textcolor{gray}{\pmv{0.359}{.024}} \\
PadChest-GR~\cite{padchest-gr} & 2,518 & \pmv{0.296}{.006} & \pmv{0.219}{.005} & \pmv{0.285}{.006} & \pmv{0.120}{.005} & \pmv{0.265}{.008} & \pmv{\underline{0.440}}{.007} & \pmv{\textbf{0.449}}{.007} & \textcolor{gray}{\pmv{0.448}{.007}} & \textcolor{gray}{\pmv{0.463}{.007}} \\
RANZCR~\cite{ranzcr_clip} & 158 & \pmv{0.121}{.009} & \pmv{0.137}{.010} & \pmv{0.177}{.010} & \pmv{0.077}{.010} & \pmv{0.318}{.018} & \pmv{\underline{0.355}}{.016} & \pmv{\textbf{0.550}}{.015} & \textcolor{gray}{\pmv{0.559}{.014}} & \textcolor{gray}{\pmv{0.564}{.016}} \\
RSNA~\cite{rsna_pneumonia} & 100 & \pmv{0.305}{.020} & \pmv{0.296}{.019} & \pmv{0.295}{.020} & \pmv{0.183}{.017} & \pmv{0.202}{.021} & \pmv{\underline{0.357}}{.022} & \pmv{\textbf{0.423}}{.024} & \textcolor{gray}{\pmv{0.425}{.023}} & \textcolor{gray}{\pmv{0.415}{.022}} \\
SIIM~\cite{siim_acr} & 190 & \pmv{\underline{0.361}}{.017} & \pmv{0.273}{.016} & \pmv{\textbf{0.365}}{.017} & \pmv{0.077}{.009} & \pmv{0.187}{.015} & \pmv{0.248}{.015} & \pmv{0.332}{.018} & \textcolor{gray}{\pmv{0.330}{.018}} & \textcolor{gray}{\pmv{0.296}{.015}} \\
TBX11K~\cite{tbx11k} & 205 & \pmv{\underline{0.388}}{.022} & \pmv{0.285}{.020} & \pmv{0.361}{.023} & \pmv{0.204}{.016} & \pmv{0.137}{.016} & \pmv{0.354}{.020} & \pmv{\textbf{0.534}}{.020} & \textcolor{gray}{\pmv{0.540}{.021}} & \textcolor{gray}{\pmv{0.547}{.019}} \\
VinDr-CXR~\cite{vindrcxr} & 370 & \pmv{\underline{0.268}}{.014} & \pmv{0.184}{.011} & \pmv{0.251}{.013} & \pmv{0.085}{.008} & \pmv{0.130}{.010} & \pmv{0.211}{.012} & \pmv{\textbf{0.287}}{.014} & \textcolor{gray}{\pmv{0.294}{.013}} & \textcolor{gray}{\pmv{0.300}{.014}} \\
\midrule
\textit{Macro Avg.} &  & \pmv{0.298}{.005} & \pmv{0.244}{.004} & \pmv{0.321}{.005} & \pmv{0.131}{.003} & \pmv{0.228}{.005} & \pmv{\underline{0.341}}{.004} & \pmv{\textbf{0.456}}{.005} & \textcolor{gray}{\pmv{0.459}{.005}} & \textcolor{gray}{\pmv{0.457}{.005}} \\
\bottomrule
\end{tabular}
}
\end{table*}

Table~\ref{tab:pg} shows that \ours grounds phrases best overall: it
reaches the highest macro IoU (\pgMacroOurs, against \pgMacroCure for CURE and
\pgMacroMFourCXR for M4CXR, the strongest other baseline), and beats every baseline on
\pgBeatsBaselinesOurs of the \pgNumDatasets datasets (on LATTE-CXR only beyond
the third decimal). M4CXR and CheXagent lead on SIIM. On MS-CXR, CURE reaches
\pgMsCxrCureAll\ on all \pgMsCxrAllN pairs but \pgMsCxrCureClean\ on the
\pgMsCxrCleanN outside MS-CXR's train split, which it was trained on; on these
\pgMsCxrCleanN, too few to separate the top models, M4CXR leads.

\subsection{Grounded report generation}
\label{sec:grg_results}

\begin{table}[t]
\centering
\caption{\textbf{Grounded report generation} on PadChest-GR and VinDr-CXR.
Hybrid averages a text mean (CXRFEScore, CXR-BERT and SRR-BERT on normal and
abnormal reports) and an IoU mean (unboxed and boxed; see Metrics). Macro
Avg.\ spreads combine the two datasets' bootstrap deviations.
\textbf{Bold}: best per block; \underline{underlined}: second best. Grey:
ablations of \ours (Sec.~\ref{sec:ablations}), not ranked. Every metric per
dataset: Sec.~\ref{sec:suppl_results}.}
\label{tab:grg}
\resizebox{\linewidth}{!}{\setlength{\tabcolsep}{2pt}
\footnotesize
\begin{tabular}{l c c c c c}
\toprule
\multirow{2}{*}{Model} & \multirow{2}{*}{Hybrid} & \multicolumn{2}{c}{IoU} & \multicolumn{2}{c}{CXRFEScore} \\
\cmidrule(lr){3-4} \cmidrule(lr){5-6}
 &  & Unboxed & Boxed & Normal & Abnormal \\
\midrule
\multicolumn{6}{l}{\textit{PadChest-GR~\cite{padchest-gr} ($n=915$; normal $291$, abnormal $624$)}} \\
MAIRA-2 & \pmv{\textbf{0.606}}{.008} & \pmv{\textbf{0.865}}{.020} & \pmv{\underline{0.266}}{.012} & \pmv{\textbf{0.862}}{.014} & \pmv{\textbf{0.505}}{.012} \\
CURE & \pmv{0.545}{.010} & \pmv{0.698}{.027} & \pmv{\textbf{0.276}}{.011} & \pmv{0.767}{.018} & \pmv{\underline{0.478}}{.011} \\
\arrayrulecolor{black!35}\cmidrule(lr){1-6}\arrayrulecolor{black}
\ours & \pmv{\underline{0.575}}{.008} & \pmv{\underline{0.862}}{.019} & \pmv{0.221}{.010} & \pmv{\underline{0.810}}{.018} & \pmv{0.437}{.012} \\
\textcolor{gray}{\quad\textit{w/ adaptive split}} & \textcolor{gray}{\pmv{0.572}{.008}} & \textcolor{gray}{\pmv{0.810}{.022}} & \textcolor{gray}{\pmv{0.252}{.011}} & \textcolor{gray}{\pmv{0.808}{.017}} & \textcolor{gray}{\pmv{0.454}{.011}} \\
\textcolor{gray}{\quad\textit{w/ MG 1.5, adapt.}} & \textcolor{gray}{\pmv{0.583}{.008}} & \textcolor{gray}{\pmv{0.849}{.020}} & \textcolor{gray}{\pmv{0.236}{.011}} & \textcolor{gray}{\pmv{0.837}{.016}} & \textcolor{gray}{\pmv{0.465}{.011}} \\
\midrule
\multicolumn{6}{l}{\textit{VinDr-CXR~\cite{vindrcxr} ($n=316$; normal $216$, abnormal $100$)}} \\
MAIRA-2 & \pmv{\underline{0.528}}{.010} & \pmv{\underline{0.829}}{.026} & \pmv{0.280}{.020} & \pmv{\underline{0.776}}{.006} & \pmv{0.291}{.017} \\
CURE & \pmv{0.450}{.013} & \pmv{0.486}{.034} & \pmv{\underline{0.287}}{.018} & \pmv{0.631}{.023} & \pmv{\underline{0.324}}{.018} \\
\arrayrulecolor{black!35}\cmidrule(lr){1-6}\arrayrulecolor{black}
\ours & \pmv{\textbf{0.736}}{.012} & \pmv{\textbf{0.981}}{.009} & \pmv{\textbf{0.333}}{.024} & \pmv{\textbf{0.976}}{.012} & \pmv{\textbf{0.642}}{.039} \\
\textcolor{gray}{\quad\textit{w/ adaptive split}} & \textcolor{gray}{\pmv{0.739}{.012}} & \textcolor{gray}{\pmv{0.940}{.016}} & \textcolor{gray}{\pmv{0.357}{.022}} & \textcolor{gray}{\pmv{0.923}{.021}} & \textcolor{gray}{\pmv{0.741}{.028}} \\
\textcolor{gray}{\quad\textit{w/ MG 1.5, adapt.}} & \textcolor{gray}{\pmv{0.736}{.012}} & \textcolor{gray}{\pmv{0.907}{.020}} & \textcolor{gray}{\pmv{0.381}{.023}} & \textcolor{gray}{\pmv{0.883}{.025}} & \textcolor{gray}{\pmv{0.768}{.024}} \\
\midrule
\multicolumn{6}{l}{\textit{Macro Avg.\ (PadChest-GR and VinDr-CXR)}} \\
MAIRA-2 & \pmv{\underline{0.567}}{.006} & \pmv{\underline{0.847}}{.016} & \pmv{0.273}{.012} & \pmv{\underline{0.819}}{.007} & \pmv{0.398}{.011} \\
CURE & \pmv{0.497}{.008} & \pmv{0.592}{.022} & \pmv{\textbf{0.281}}{.011} & \pmv{0.699}{.014} & \pmv{\underline{0.401}}{.011} \\
\arrayrulecolor{black!35}\cmidrule(lr){1-6}\arrayrulecolor{black}
\ours & \pmv{\textbf{0.655}}{.007} & \pmv{\textbf{0.922}}{.011} & \pmv{\underline{0.277}}{.013} & \pmv{\textbf{0.893}}{.011} & \pmv{\textbf{0.539}}{.020} \\
\textcolor{gray}{\quad\textit{w/ adaptive split}} & \textcolor{gray}{\pmv{0.655}{.007}} & \textcolor{gray}{\pmv{0.875}{.014}} & \textcolor{gray}{\pmv{0.304}{.012}} & \textcolor{gray}{\pmv{0.866}{.013}} & \textcolor{gray}{\pmv{0.598}{.015}} \\
\textcolor{gray}{\quad\textit{w/ MG 1.5, adapt.}} & \textcolor{gray}{\pmv{0.660}{.007}} & \textcolor{gray}{\pmv{0.878}{.014}} & \textcolor{gray}{\pmv{0.308}{.013}} & \textcolor{gray}{\pmv{0.860}{.015}} & \textcolor{gray}{\pmv{0.617}{.013}} \\
\bottomrule
\end{tabular}
}
\end{table}

On grounded reports (Table~\ref{tab:grg}), \ours reaches a macro hybrid of
\grgMacroHybridOurs, above MAIRA-2 (\grgMacroHybridMaira) and CURE
(\grgMacroHybridCure). Over CURE, the gain comes mostly from normal reports: \ours rarely draws
a box on a report with no gold box (unboxed IoU \grgPadUnboxedOurs on
PadChest-GR and \grgVindrUnboxedOurs on VinDr-CXR, against \grgPadUnboxedCure\
and \grgVindrUnboxedCure\ for CURE). On abnormal PadChest-GR reports it trails
CURE (boxed IoU \grgPadBoxedOurs against \grgPadBoxedCure, CXRFEScore
\grgPadAbnCxrfeOurs against \grgPadAbnCxrfeCure; see Sec.~\ref{sec:ablations}).
MAIRA-2 leads the hybrid on PadChest-GR (\grgPadHybridMaira against
\grgPadHybridOurs); besides PadChest-GR, it was trained on the proprietary
USMix grounded reports~\cite{bannur2024maira}. On VinDr-CXR \ours leads the
hybrid (\grgVindrHybridOurs against \grgVindrHybridMaira) and boxed IoU
(\grgVindrBoxedOurs against \grgVindrBoxedCure\ for CURE); VinDr-CXR's
reference text is our template, which favors our models, so boxed IoU is the
fairer comparison there.

\subsection{Finding-conditioned report generation}
\label{sec:fcrg_results}

\begin{table*}[t]
\centering
\caption{\textbf{Finding-conditioned report generation} on the comparison
subset (\fcrgSubsetPairs present or absent pairs from \fcrgSubsetStudies test
studies of the four datasets). Report generators are scored from their reports
by \fcrgPromptModel; \ours answers \texttt{Is \{finding\} present?}. Every
metric is a mean over \fcrgEvalClasses findings; head, medium and tail are
thirds of the non-device findings by training prevalence. Grey, not ranked:
ablations of \ours (Sec.~\ref{sec:ablations}), and the classifier ensemble
trained on the report labels with balanced-accuracy or F1 thresholds, a
detection reference.
\textbf{Bold}: best; \underline{underlined}: second best.}
\label{tab:fcrg}
\setlength{\tabcolsep}{4pt}
\footnotesize
\begin{tabular}{@{}l ccccc ccc@{}}
\toprule
& \multicolumn{5}{c}{Balanced accuracy} & & & \\
\cmidrule(lr){2-6}
Model & All & Head & Medium & Tail & Devices & Sens. & Spec. & AUROC \\
\midrule
CheXagent~\cite{chexagent} & \pmv{\underline{0.685}}{.004} & \pmv{\underline{0.687}}{.006} & \pmv{\underline{0.661}}{.007} & \pmv{\underline{0.604}}{.009} & \pmv{\textbf{0.869}}{.007} & \pmv{\underline{0.401}}{.008} & \pmv{\underline{0.970}}{.002} & \pmv{\underline{0.689}}{.005} \\
CXRMate-RRG24~\cite{cxrmate-rrg24} & \pmv{0.619}{.003} & \pmv{0.650}{.006} & \pmv{0.590}{.006} & \pmv{0.524}{.005} & \pmv{0.786}{.008} & \pmv{0.269}{.006} & \pmv{0.969}{.002} & \pmv{0.615}{.004} \\
MAIRA-2~\cite{bannur2024maira} & \pmv{0.635}{.003} & \pmv{0.647}{.006} & \pmv{0.611}{.007} & \pmv{0.540}{.006} & \pmv{0.822}{.006} & \pmv{0.313}{.006} & \pmv{0.957}{.003} & \pmv{0.646}{.005} \\
MedGemma 1.5~\cite{medgemma15} & \pmv{0.592}{.002} & \pmv{0.610}{.005} & \pmv{0.546}{.004} & \pmv{0.519}{.003} & \pmv{0.772}{.007} & \pmv{0.218}{.004} & \pmv{0.966}{.002} & \pmv{0.592}{.004} \\
UniRG-CXR~\cite{liu2026scaling} & \pmv{0.651}{.003} & \pmv{0.679}{.006} & \pmv{0.606}{.006} & \pmv{0.554}{.006} & \pmv{0.853}{.007} & \pmv{0.326}{.007} & \pmv{\textbf{0.975}}{.002} & \pmv{0.652}{.005} \\
\midrule
\ours & \pmv{\textbf{0.797}}{.005} & \pmv{\textbf{0.768}}{.009} & \pmv{\textbf{0.775}}{.008} & \pmv{\textbf{0.812}}{.010} & \pmv{\underline{0.864}}{.006} & \pmv{\textbf{0.817}}{.007} & \pmv{0.778}{.008} & \pmv{\textbf{0.812}}{.005} \\
\textcolor{gray}{\textcolor{gray}{\quad\textit{w/ adaptive split}}} & \textcolor{gray}{\pmv{0.808}{.005}} & \textcolor{gray}{\pmv{0.791}{.009}} & \textcolor{gray}{\pmv{0.783}{.008}} & \textcolor{gray}{\pmv{0.810}{.010}} & \textcolor{gray}{\pmv{0.880}{.006}} & \textcolor{gray}{\pmv{0.819}{.007}} & \textcolor{gray}{\pmv{0.797}{.007}} & \textcolor{gray}{\pmv{0.819}{.005}} \\
\textcolor{gray}{\textcolor{gray}{\quad\textit{w/ MG 1.5 init., adaptive split}}} & \textcolor{gray}{\pmv{0.804}{.005}} & \textcolor{gray}{\pmv{0.802}{.008}} & \textcolor{gray}{\pmv{0.772}{.009}} & \textcolor{gray}{\pmv{0.817}{.010}} & \textcolor{gray}{\pmv{0.847}{.007}} & \textcolor{gray}{\pmv{0.788}{.008}} & \textcolor{gray}{\pmv{0.821}{.007}} & \textcolor{gray}{\pmv{0.810}{.005}} \\
\midrule
\textcolor{gray}{Classifier ensemble (bal.\ acc.\ thr.)} & \textcolor{gray}{\pmv{0.835}{.004}} & \textcolor{gray}{\pmv{0.821}{.008}} & \textcolor{gray}{\pmv{0.815}{.007}} & \textcolor{gray}{\pmv{0.834}{.010}} & \textcolor{gray}{\pmv{0.901}{.005}} & \textcolor{gray}{\pmv{0.818}{.007}} & \textcolor{gray}{\pmv{0.852}{.006}} & \textcolor{gray}{\pmv{0.914}{.004}} \\
\textcolor{gray}{Classifier ensemble (F1 thr.)} & \textcolor{gray}{\pmv{0.707}{.004}} & \textcolor{gray}{\pmv{0.747}{.006}} & \textcolor{gray}{\pmv{0.684}{.007}} & \textcolor{gray}{\pmv{0.618}{.010}} & \textcolor{gray}{\pmv{0.833}{.007}} & \textcolor{gray}{\pmv{0.437}{.008}} & \textcolor{gray}{\pmv{0.976}{.002}} & \textcolor{gray}{\pmv{0.914}{.004}} \\
\bottomrule
\end{tabular}

\end{table*}

Table~\ref{tab:fcrg} shows that \ours verifies the findings a report
addresses far better than report-generation VLMs: balanced accuracy \fcrgBaOurs
against \fcrgBaBestBaseline for the best of them (\fcrgBestBaselineName), and
\fcrgTailOurs against at most \fcrgTailBestBaseline on tail findings. Report
generators rarely write a finding down (sensitivity
\fcrgSensBaselineMin--\fcrgSensBaselineMax, specificity
\fcrgSpecBaselineMin--\fcrgSpecBaselineMax); asked about the finding directly,
\ours balances the two (\fcrgSensOurs and \fcrgSpecOurs). The classifier
ensemble, trained for exactly these classes with a threshold per class, remains
stronger on these pairs with balanced-accuracy thresholds (\fcrgBaEnsemble, AUROC
\fcrgAurocEnsemble); with F1 thresholds it behaves like a report generator
(sensitivity \fcrgSensEnsembleFOne).

\subsection{Anatomy-grounded report generation}
\label{sec:agrg_results}

\begin{table}[t]
\centering
\caption{\textbf{\agrg Locate, mean IoU.} Frontal and lateral: locations boxed
on both views, averaged over MIMIC-CXR, ReXGradient and IU X-ray. ImaGenome:
MIMIC-CXR frontal Chest ImaGenome regions. One image per item
(\agrgLocNFrontal, \agrgLocNLateral\ and \agrgLocNImagenome). Standard
deviations over 1,000 bootstrap replicates. Grey: ablations of \ours
(Sec.~\ref{sec:ablations}), not ranked. Per location group in
Sec.~\ref{sec:suppl_agrg_eval}.}
\label{tab:agrg_locate}
\resizebox{\linewidth}{!}{\setlength{\tabcolsep}{4pt}
\footnotesize
\begin{tabular}{l ccc}
\toprule
Method & Frontal & Lateral & ImaGenome \\
\midrule
CheXagent~\cite{chexagent} & \pmv{0.045}{.003} & \pmv{0.018}{.002} & \pmv{0.199}{.009} \\
CheXOne~\cite{chexone} & \pmv{0.063}{.004} & \pmv{0.050}{.003} & \pmv{0.205}{.009} \\
M4CXR~\cite{park2025m4cxr} & \pmv{\underline{0.138}}{.005} & \pmv{\underline{0.059}}{.003} & \pmv{0.511}{.015} \\
MedMO-4B~\cite{deria2026medmo} & \pmv{0.058}{.004} & \pmv{0.044}{.004} & \pmv{0.056}{.008} \\
MAIRA-2~\cite{bannur2024maira} & \pmv{0.035}{.003} & \pmv{0.002}{.001} & \pmv{0.241}{.013} \\
CURE~\cite{messina2026cure} & \pmv{0.131}{.006} & \pmv{0.045}{.003} & \pmv{\underline{0.584}}{.013} \\
\ours & \pmv{\textbf{0.601}}{.006} & \pmv{\textbf{0.552}}{.007} & \pmv{\textbf{0.618}}{.013} \\
\textcolor{gray}{\quad\textit{w/ adaptive split}} & \textcolor{gray}{\pmv{0.601}{.006}} & \textcolor{gray}{\pmv{0.551}{.007}} & \textcolor{gray}{\pmv{0.622}{.013}} \\
\textcolor{gray}{\quad\textit{w/ MG 1.5 init., adaptive split}} & \textcolor{gray}{\pmv{0.570}{.007}} & \textcolor{gray}{\pmv{0.512}{.007}} & \textcolor{gray}{\pmv{0.596}{.012}} \\
\bottomrule
\end{tabular}
}
\end{table}

Table~\ref{tab:agrg_locate} shows that \ours locates anatomy on lateral views
almost as well as on frontal ones (IoU \agrgLocLateralOurs\ against
\agrgLocFrontalOurs), whereas CURE, trained on Chest ImaGenome frontals,
reaches \agrgLocFrontalCURE\ and \agrgLocLateralCURE. The phrase-grounding
models, given the location name as a phrase, reach at most
\agrgLocFrontalMFourCXR\ even on frontals: none was trained to box individual
ribs and vertebrae, 30 of the 40 locations in the Frontal and Lateral
columns of Table~\ref{tab:agrg_locate}. On the Chest ImaGenome
regions \ours and CURE are close (\agrgLocImagenomeOurs\ against
\agrgLocImagenomeCURE), so the gain comes mostly from the new locations and
views. For Describe, \ours improves over CURE on abnormal and normal
descriptions (CXRFEScore \agrgDescCxrfeAbnOurs\ against \agrgDescCxrfeAbnCURE,
and \agrgDescCxrfeNormOurs\ against \agrgDescCxrfeNormCURE), but at locations
the report does not mention it states an abnormality more often
(\agrgDescClaimsUnmentionedOurs\ against \agrgDescClaimsUnmentionedCURE), about
twice its rate at locations described as normal (\agrgDescClaimsNormalOurs;
Table~\ref{tab:agrg_describe}).

\subsection{\ours as a tool for an agent}
\label{sec:rlm}

\begin{table*}[t]
\centering
\caption{\textbf{Report generation with \ours as a tool} on 100 MIMIC-CXR test
studies (findings and impression), chosen greedily to cover the finding
classes, so denser than a random sample (median \rlmSubsetFindingsMedian\
findings per study; Sec.~\ref{sec:suppl_agent}). The agent never sees the images: its only
image information is the text of one tool, computed beforehand. Sections: the
indication, history, technique and comparison of the current report (MAIRA-2
takes only indication, technique and comparison). Last prior: the most recent
prior study; + prior reports: any prior report of the patient. Metrics:
CRIMSON~\cite{crimson} (GPT-5.2 as judge), GREEN~\cite{ostmeier2024green},
CREPE~\cite{crepe},
SRR-BERT~\cite{srrbert}, CXRFEScore~\cite{messina2024extracting} and
CXR-BERT~\cite{cxrbert}; Avg.\ averages them on a 0--100 scale (CRIMSON as $100(x+1)/2$, CREPE as
$100\max(0,1-x/15)$). Each value carries the standard deviation of 1,000
bootstrap replicates of the studies; differences in the text use unrounded
scores. \textbf{Bold}: best per group; \underline{underlined}: second best.}
\label{tab:rlm}
\resizebox{\textwidth}{!}{\begin{tabular}{lccccccc}
\toprule
Method & Avg. & CRIMSON & GREEN & CREPE$\downarrow$ & SRR-BERT & CXRFEScore & CXR-BERT \\
\midrule
\multicolumn{8}{l}{\textit{Baselines (inputs in parentheses)}} \\
CURE~\cite{messina2026cure} (frontal) & \pmv{45.9}{.8} & \pmv{-0.475}{.034} & \pmv{25.9}{1.1} & \pmv{9.54}{.10} & \pmv{51.7}{1.6} & \pmv{70.2}{.6} & \pmv{64.8}{2.3} \\
MAIRA-2~\cite{bannur2024maira} (frontal) & \pmv{50.2}{1.0} & \pmv{0.025}{.039} & \pmv{23.3}{1.3} & \pmv{8.74}{.14} & \pmv{47.0}{1.8} & \pmv{66.7}{.8} & \pmv{71.4}{2.3} \\
MAIRA-2~\cite{bannur2024maira} (frontal, lateral, sections, last prior image and report) & \pmv{\textbf{59.2}}{1.0} & \pmv{0.131}{.039} & \pmv{\textbf{41.5}}{1.7} & \pmv{\underline{7.58}}{.17} & \pmv{\textbf{56.4}}{1.5} & \pmv{\textbf{72.9}}{.9} & \pmv{\textbf{78.7}}{2.2} \\
CheXagent~\cite{chexagent} (frontal) & \pmv{55.8}{.9} & \pmv{\textbf{0.236}}{.031} & \pmv{33.2}{1.6} & \pmv{7.99}{.15} & \pmv{\underline{55.6}}{1.6} & \pmv{\textbf{72.9}}{.8} & \pmv{64.4}{2.7} \\
UniRG-CXR~\cite{liu2026scaling} (frontal, sections) & \pmv{\underline{58.1}}{.8} & \pmv{\underline{0.224}}{.026} & \pmv{\underline{36.6}}{1.3} & \pmv{\textbf{7.53}}{.15} & \pmv{53.3}{1.7} & \pmv{\underline{72.6}}{.8} & \pmv{\underline{75.3}}{2.4} \\
CXRMate-RRG24~\cite{cxrmate-rrg24} (frontal, lateral) & \pmv{55.4}{1.1} & \pmv{0.202}{.030} & \pmv{32.9}{1.3} & \pmv{7.68}{.15} & \pmv{50.3}{1.8} & \pmv{69.9}{.9} & \pmv{70.1}{3.0} \\
MedGemma 1.5~\cite{medgemma15} (all views, sections) & \pmv{51.0}{1.0} & \pmv{0.090}{.032} & \pmv{28.1}{1.3} & \pmv{8.15}{.13} & \pmv{43.8}{1.6} & \pmv{66.7}{.9} & \pmv{66.9}{3.1} \\
MedGemma 1.5~\cite{medgemma15} (all views, sections, last prior report) & \pmv{53.1}{1.3} & \pmv{0.097}{.038} & \pmv{30.5}{1.4} & \pmv{8.14}{.15} & \pmv{51.1}{1.9} & \pmv{66.9}{1.0} & \pmv{69.7}{2.9} \\
Qwen3.8-27B~\cite{qwen38} (frontal, lateral, sections) & \pmv{47.6}{1.1} & \pmv{0.031}{.030} & \pmv{26.6}{1.7} & \pmv{8.57}{.12} & \pmv{43.4}{1.6} & \pmv{66.7}{.7} & \pmv{54.5}{3.8} \\
\midrule
\multicolumn{8}{l}{\textit{Ours, agent-based (Qwen3.8-27B + tools; sections, no images)}} \\
Agent: ensemble & \pmv{56.2}{1.0} & \pmv{\underline{0.157}}{.041} & \pmv{29.5}{1.3} & \pmv{\textbf{7.99}}{.13} & \pmv{57.1}{1.8} & \pmv{66.7}{.9} & \pmv{79.1}{1.7} \\
Agent: \ours, all 78 findings & \pmv{46.6}{.8} & \pmv{-0.476}{.037} & \pmv{17.2}{1.5} & \pmv{9.48}{.09} & \pmv{52.3}{1.7} & \pmv{68.4}{.6} & \pmv{78.7}{1.7} \\
Agent: ensemble + \ours\ (rules v1) & \pmv{56.3}{.8} & \pmv{0.068}{.040} & \pmv{30.0}{1.3} & \pmv{8.30}{.11} & \pmv{56.7}{1.7} & \pmv{70.2}{.7} & \pmv{83.0}{1.4} \\
Agent: ensemble + \ours\ (rules v2) & \pmv{57.8}{.9} & \pmv{0.136}{.042} & \pmv{33.3}{1.4} & \pmv{\underline{8.09}}{.12} & \pmv{57.9}{1.8} & \pmv{70.3}{.7} & \pmv{82.7}{1.6} \\
Agent: ensemble + \ours\ (rules v1) + prior reports & \pmv{\underline{58.6}}{.8} & \pmv{0.111}{.039} & \pmv{\underline{36.5}}{1.4} & \pmv{8.30}{.13} & \pmv{\underline{59.0}}{1.6} & \pmv{\underline{71.4}}{.7} & \pmv{\textbf{84.2}}{1.4} \\
Agent: ensemble + \ours\ (rules v2) + prior reports & \pmv{\textbf{59.9}}{.8} & \pmv{\textbf{0.212}}{.040} & \pmv{\textbf{37.4}}{1.3} & \pmv{\textbf{7.99}}{.12} & \pmv{\textbf{59.2}}{1.7} & \pmv{\textbf{72.2}}{.7} & \pmv{\underline{83.5}}{1.6} \\
\bottomrule
\end{tabular}
}
\end{table*}

\mysection{Setup.}
Because \ours answers one finding at a time with its evidence, an agent can
query it like a tool. An LLM agent (Qwen3.8-27B~\cite{qwen38}, at most 20 turns of code in a Python
REPL, as in CodeAct~\cite{wang2024codeact}) writes the report from the current
report's input sections, without images; in the + prior reports rows it can
also open the patient's prior reports (\rlmPriorsOpenedMean opened on average).
Its single tool returns, depending on the row of Table~\ref{tab:rlm}, the
findings the ensemble of Table~\ref{tab:fcrg} accepts at its F1 thresholds
plus its five nearest rejections with margins; \ours's answers to all 78
findings; or the ensemble's accepted and nearly rejected findings, each followed
by \ours's answer, with rules that tell the agent which findings to report
(v1: \ours's verdict can override the ensemble; v2: the ensemble decides and
\ours describes; Sec.~\ref{sec:suppl_agent}).

\mysection{Results (Table~\ref{tab:rlm}).}
Asked about every finding, \ours calls \rlmFacetCalledPerStudy of the 78 findings present
per study, against \rlmGoldPerStudy in the references (precision
\rlmFacetPrecision, recall \rlmFacetRecall), and the agent's reports suffer
(Avg.\ \rlmAvgFacet). The ensemble is the better proposer (precision \rlmEnsPrecision, recall
\rlmEnsRecall). With the ensemble deciding which findings are reported and \ours
describing them (rules v2), the agent matches the ensemble alone on CRIMSON and
SRR-BERT (\rlmDiffFacetVsEnsCrimson and \rlmDiffFacetVsEnsSrr) and improves
GREEN by \rlmDiffFacetVsEnsGreen~\rlmDiffFacetVsEnsGreenCI, consistent with
\ours adding detail to the reported findings rather than choosing them. The
same LLM writing the report from the frontal and lateral images itself, without
the tool, reaches only \rlmAvgQwen\ (\rlmDiffNoPriorVsQwenAvg~\rlmDiffNoPriorVsQwenAvgCI
for the agent), and the agent is on par with the strongest single-study
baseline, UniRG-CXR (\rlmAvgUnirg; \rlmDiffNoPriorVsUnirgAvg~\rlmDiffNoPriorVsUnirgAvgCI). With access to prior reports, the agent reaches an Avg.\ of
\rlmAvgEnsFacetVTwoPrior, on par with MAIRA-2 given the lateral view, the prior
image and the prior report (\rlmDiffPriorVsMairaAvg~\rlmDiffPriorVsMairaAvgCI).
The rules were revised once, after we inspected v1 on these same 100 studies;
v2 raises Avg.\ by \rlmDiffVTwoVsOneNoPrior~\rlmDiffVTwoVsOneNoPriorCI
without priors and \rlmDiffVTwoVsOnePrior~\rlmDiffVTwoVsOnePriorCI with them.
Both rounds are shown, and the v2 gain should be read in that light.
Differences are paired over the same studies, with 95\% bootstrap intervals;
Sec.~\ref{sec:suppl_agent} walks through a typical run and a failure case.

\subsection{Ablations}
\label{sec:ablations}

\mysection{Adaptive normal/abnormal split.}
Reweighting the \grg normal/abnormal split shifts draws toward abnormal reports
and trades one side for the other. Abnormal-report CXRFEScore rises from
\grgPadAbnCxrfeOurs to \grgPadAbnCxrfeOursSplit on PadChest-GR and from
\grgVindrAbnCxrfeOurs to \grgVindrAbnCxrfeOursSplit on VinDr-CXR, and boxed IoU
from \grgPadBoxedOurs to \grgPadBoxedOursSplit and from \grgVindrBoxedOurs to
\grgVindrBoxedOursSplit (for two of the four, the $\pm1$ SD intervals overlap),
while unboxed IoU falls from \grgPadUnboxedOurs to \grgPadUnboxedOursSplit and
from \grgVindrUnboxedOurs to \grgVindrUnboxedOursSplit. The macro hybrid and
\pg are unchanged, and \fcrg balanced accuracy rises slightly (paired
difference \fcrgBaDiffSplitVsOurs, 95\% interval \fcrgBaDiffSplitVsOursCI).

\mysection{Initialization.}
Starting from MedGemma~1.5 instead of CURE's adapter (both with adaptive split)
gives nearly the same \pg, \grg and \fcrg results (Tables~\ref{tab:pg}--\ref{tab:fcrg}).
The clearest difference is \agrg Locate (\agrgLocFrontalOursMG\ against
\agrgLocFrontalOursAdapt\ on frontals, \agrgLocLateralOursMG\ against
\agrgLocLateralOursAdapt\ on laterals), where the CURE-initialized model may
benefit from CURE's adapter, although the base model differs too.

\mysection{Continued training.}
A checkpoint trained further from \ours improves several task metrics at the
cost of more abnormality statements, without measurably changing the agent's
scores (Sec.~\ref{sec:suppl_continued}); we release it as well.

\section{Limitations}
\label{sec:limitations}

\mysection{Automatic supervision and references.}
The \fcrg and \agrg targets are written by an LLM from the reports, and many
boxes are model or pipeline outputs rather than drawn by a radiologist
(FleXray and TorchXRayVision~\cite{cohen2022torchxrayvision} segmentations,
the latter for BrachioLab~\cite{brachiolab}; Chest ImaGenome; MIMIC-ILS), trading some label noise for scale and anatomical
coverage. Our test references are built the same way, so the
scores measure agreement with this pipeline; a radiologist judged
\reviewFcrgCorrectPct of a sample of \fcrg statements correct
(Sec.~\ref{sec:suppl_annotation}), and a
radiologist-read test set is the main next step.

\mysection{Verification, not detection.}
\fcrg and Describe are trained and tested only on findings and locations the
report addresses, so \ours never learned to reject findings or locations a
radiologist would leave unmentioned. Outside that setting both over-call
(Secs.~\ref{sec:agrg_results} and~\ref{sec:rlm}), and a classifier ensemble
trained for these classes still detects them better (Table~\ref{tab:fcrg}).

\mysection{Evaluation scope.}
Our phrase-grounding and grounded-report test sets come from datasets we train
on, while most baselines see them zero-shot, and we have no held-out dataset.
Each configuration is a single run, so differences of about 0.01 between our
variants may not survive a rerun, and neither the
curriculum nor joint training (against single-task models) is ablated. The agent study covers 100 studies chosen to
cover many findings rather than drawn at random, and its rules were revised
once on them.

\section{Conclusion}
\label{sec:conclusion}

We presented \ours, a chest X-ray VLM trained jointly on four grounded tasks,
including finding-conditioned report generation and anatomy-grounded report
generation on frontal and lateral views, built from \cxrReportsTotal reports. \ours locates
anatomy on lateral views where the compared models largely fail (IoU
\agrgLocLateralOurs\ against at most \agrgLocLateralMFourCXR), verifies
findings more accurately than report-generation VLMs (balanced accuracy
\fcrgBaOurs\ against \fcrgBaBestBaseline), and reaches the highest macro
phrase-grounding IoU over \pgNumDatasets datasets. Paired with a classifier
ensemble trained and tuned on our report labels, which decides which findings
to report while \ours describes them, it lets a text-only agent write better
reports than the same LLM reading the images (\rlmAvgEnsFacetVTwo\ against
\rlmAvgQwen). Teaching the model when a
finding or a location should not be reported at all remains open. We will
release code, data, labels, and checkpoints.

\section*{LLM Usage Statement}
The authors used Anthropic Claude for reviewer-style feedback and refinement of author-produced text and figures. AI agents were used for coding tasks. The authors take full responsibility for the paper.

\ifreviewmode\else
\section*{Acknowledgments}
P. Messina was supported by the ANID Scholarship Program (Doctorado Becas Chile 2019-21191569). This work was also funded by ANID - Millennium Science Initiative Program - ICN2021\_004 (iHEALTH) as well as ICN17\_002 (IMFD), and by the National Center for Artificial Intelligence (CENIA) FB210017, Basal Funds for Centers of Excellence (ANID). The research reported in this publication was supported by funding from King Abdullah University of Science and Technology (KAUST) - Center of Excellence for Generative AI, under award number 5940.

\fi
{
    \small
    \bibliographystyle{ieeenat_fullname}
    \bibliography{main}
}

\ifdefined\mainonly\else
\clearpage
\setcounter{page}{1}
\maketitlesupplementary
\appendix
\setcounter{figure}{0}
\setcounter{table}{0}
\renewcommand{\thefigure}{S\arabic{figure}}
\renewcommand{\thetable}{S\arabic{table}}
\renewcommand{\theHfigure}{S\arabic{figure}}
\renewcommand{\theHtable}{S\arabic{table}}
\newcommand{\ttus}{{\fontencoding{T1}\selectfont\char95}}
\makeatletter
\setlength{\@fptop}{0pt}
\setlength{\@fpbot}{0pt plus 1fil}
\setlength{\@dblfptop}{0pt}
\setlength{\@dblfpbot}{0pt plus 1fil}
\makeatother
\renewcommand{\floatpagefraction}{0.6}
\renewcommand{\dblfloatpagefraction}{0.6}
\raggedbottom

\section*{Overview}
This supplement gives the details behind the main paper.
\textbf{Training:} implementation and curriculum details
(Sec.~\ref{sec:suppl_impl}).
\textbf{Data:} datasets and task files (Sec.~\ref{sec:suppl_data}), FleXray
boxes and view tags (Sec.~\ref{sec:suppl_views}), VinDr-CXR templated reports
(Sec.~\ref{sec:suppl_vindr}), the report labels for \cxrClasses classes
(Sec.~\ref{sec:suppl_cxr79}), the annotation pipelines
(Sec.~\ref{sec:suppl_pipelines}), \agrg compared with CURE
(Sec.~\ref{sec:suppl_agrg_cure}), and annotation quality, including the
radiologist review (Sec.~\ref{sec:suppl_annotation}).
\textbf{Evaluation:} the protocol, how each grounding baseline is run, and
the metric definitions (Sec.~\ref{sec:suppl_eval}), and details for \fcrg
(Sec.~\ref{sec:suppl_fcrg_eval}) and \agrg (Sec.~\ref{sec:suppl_agrg_eval}).
\textbf{Results:} report generation with \ours as a tool, including its
location descriptions (Sec.~\ref{sec:suppl_agent}), extended tables, including the validation scores
behind the choice of \ours (Sec.~\ref{sec:suppl_results}), and qualitative
examples (Sec.~\ref{sec:suppl_qual}).
\textbf{Continued training:} four runs that train \ours further, their test
results, and the continuation as the agent's tool
(Sec.~\ref{sec:suppl_continued}).

\section{Implementation and training details}
\label{sec:suppl_impl}

\mysection{Training.}
We fine-tune with QLoRA~\cite{dettmers2023qlora}: the base model is loaded in
4-bit precision and kept frozen, and only low-rank adapter
matrices~\cite{lora} on every linear layer are trained (rank \implRank,
$\alpha=\implAlpha$, dropout \implDropout), with batches of \implBatch examples
(\implMicroBatch examples with \implAccum accumulation steps). The base model is
quantized to 4-bit NF4 with double quantization and bfloat16 compute. We
optimize with AdamW (PyTorch defaults, weight decay 0.01) and clip the gradient
norm at \implGradClip. The adapters are kept in 32 bits and computed in bfloat16 (mixed precision); at
test time they are merged into the base model, which then runs unquantized in
bfloat16. Training has two stages of \implSteps steps (\implStepsTotal in total), each
with \implWarmup warmup steps and a half cosine decay to \implLrMin; the second starts from the
best checkpoint of the first, at half the peak learning rate (\implLr, then
\implLrStageTwo), with the optimizer and the curriculum weights reset.
We train three runs (Sec.~\ref{sec:setup}). \ours\ starts from CURE:
\implCureBase~\cite{sellergren2025medgemma}, CURE's own base, with CURE's
adapter matrices copied into the adapter (CURE's copies of the embedding table
and output head are not used), and the \grg normal/abnormal split
fixed at one half. The \textit{w/ adaptive split} ablation is identical except
that the split is reweighted (Sec.~\ref{sec:suppl_curriculum}); the \textit{w/
MG 1.5 init., adaptive split} ablation trains a new adapter on
\implMgBase~\cite{medgemma15}, also with the reweighted split. All other
settings are shared.

\mysection{Images.}
Images are decoded with the short side capped at 1,024 pixels; the processor
then resizes them to $896\times896$. In training, 30\% of draws take the
evaluation path below, and the others are augmented with CLAHE (clip limit
drawn from $[1,4]$, $p=0.5$), a random resized crop (scale 0.85--1, aspect
within 5\% of the image's, $p=0.5$), and an affine transform (scale 0.92--1.08,
translation up to 5\%, rotation up to $10^\circ$, shear up to $2^\circ$,
$p=0.4$); boxes move with the image, and there is no horizontal flip, because
the targets name left and right. CLAHE uses an $8\times8$ tile grid; a box less
than 30\% visible after the crop or the affine transform is dropped from the
target, and an image that loses all its boxes is augmented again, taking the
evaluation path after three failed attempts. The evaluation path, used for the probe and at
test time for \ours and CURE, applies only CLAHE with clip limit 3. Baselines
get the 8-bit image (16-bit PNGs min-max scaled) through their own processors.

\mysection{Software and hardware.}
Training uses our own loop in PyTorch~\cite{paszke2019pytorch} with Hugging Face
Transformers~\cite{wolf2019huggingface}, PEFT for the LoRA adapters, and
bitsandbytes for 4-bit loading. Every run trains on a single GPU with
\hwGpuMemory GiB of memory and \hwRamMin--\hwRamMax GiB of system memory; peak
GPU memory stays under \hwPeakGpu GiB. Runs were scheduled with SLURM on a
cluster with two GPU models, NVIDIA \hwGpuFast and \hwGpuSlow, and ran on
whichever was free. A training step of \implBatch examples (\implAccum
micro-batches of \implMicroBatch) takes about \hwStepFast--\hwStepMg s on the
\hwGpuFast (CURE and MedGemma 1.5 initialization) and about \hwStepSlow s on
the \hwGpuSlow. A probe validation, which generates in batches of
\hwProbeBatch, takes about \hwValFastMin--\hwValFastMax min on the \hwGpuFast
and about \hwValSlow min on the \hwGpuSlow. A stage of \implSteps steps,
including the probe validations, takes about \hwHoursCure--\hwHoursMg h on the
faster GPU.

\subsection{Curriculum details}
\label{sec:suppl_curriculum}
This section completes Sec.~\ref{sec:curriculum} and
Fig.~\ref{fig:curriculum_tree}.

\mysection{Sampling tree.}
A node $n$ holds a weight $w_{n,c}$ for each child $c$, normalized over its
children, so a leaf $\ell$ with path $n_0 \rightarrow n_1 \rightarrow \dots
\rightarrow n_K = \ell$ is drawn with probability
\begin{equation}
P(\ell) = \prod_{k=0}^{K-1} w_{n_k, n_{k+1}}.
\end{equation}
All weights start uniform. The curriculum moves the class levels (location,
finding, phrase class, label bin) and the dataset levels; the group and the
\agrg subtask stay fixed, so every task keeps its share of the budget. The
\grg normal/abnormal split is either fixed at one half or, in the adaptive
split variant, reweighted like the moving levels with each side kept between
\implSplitMin and \implSplitMax of the \grg draws.
\pg puts the dataset first so that each phrase-grounding dataset starts with an
equal share regardless of how many phrase classes it has.

\mysection{Strata.}
A leaf is a set of training examples, split into strata where the label is
skewed: \agrg descriptions into normal and abnormal (whether the description
mentions an abnormality) and \fcrg rows into present and not present. With two
strata of sizes $n_1 \le n_2$, a draw picks each with probability $1/2$ when
$n_1 \ge \rho\, n_2$ ($\rho=\curBalance$), and with probability proportional
to $\log(1+n_i)$ otherwise, so a small minority is still seen without being
over-repeated. The example is then drawn uniformly within the stratum, and its
views as in Sec.~\ref{sec:tasks}.

\mysection{Validation probe and scores.}
Before training, a probe is drawn once from the validation split with a fixed
seed: up to \curPerCellAgrg examples per \agrg and \fcrg leaf and up to
\curPerCellPg per \pg and \grg leaf (fewer when a leaf has fewer validation
rows), split over strata by the same rule; each phrase-grounding
dataset is raised toward \curPgMin examples as far as its validation classes
have rows (two stay below; Table~\ref{tab:dataset_stats_full}), and each \grg
dataset gets \curGrgNormal normal reports. Four datasets with large validation
files are sampled more densely: \curPgEven take up to the given number of rows
per phrase class, each from a different image.
Views are drawn once and kept, so every validation scores the same
\curProbeItems inputs (\curProbeAgrg \agrg, \curProbeFcrg \fcrg, \curProbePg
\pg, \curProbeGrg \grg). Each output gets a score in $[0,1]$: IoU of the box
unions for Locate and \pg, per image and averaged over the images boxed in
either answer; CXRFEScore~\cite{messina2024extracting} for Describe;
$\lambda\,\mathrm{IoU} + (1-\lambda)\,\mathrm{CXRFEScore}$ with
$\lambda=\curIouWeight$ for Locate and describe and \grg; and for \fcrg the mean
of CXRFEScore on the evidence and a verdict score that is 1 for the right
verdict, 0.5 for an adjacent one on the five-level scale, and 0 otherwise. A
leaf's score $s_\ell$ is the mean over its probe examples, and an inner node's
score is the unweighted mean of its children's scores.

\mysection{Update.}
Eq.~\ref{eq:update} is applied every \curEvery steps to each node on a moving
level; the floor $\epsilon$ keeps a solved child from vanishing. Two leaves
have no probe example, both for edema on VinDr-CXR: one in \pg and one in
\grg. VinDr-CXR's official test split, from which our validation and test
images come (Table~\ref{tab:dataset_provenance}), contains no edema, so these
leaves exist only in training. A leaf without probe examples reuses its last
score, or the mean of its scored siblings. The first \curEvery steps are uniform. The best checkpoint is the
one with the highest mean of the \curGroups group scores.
Table~\ref{tab:val_selection} (Sec.~\ref{sec:suppl_results}) gives, for the
three paper runs, each group's score at the best checkpoint and the selection
score at every validation of the second stage.

\mysection{Relation to CURE.}
The curriculum follows CURE~\cite{messina2026cure} in scoring the model on
held-out data and sampling in proportion to error, and changes it in four ways.
\textit{(i)} CURE reweights data sources against each other; we keep the task
groups at equal shares, because their scores (IoU, CXRFEScore, the \fcrg hybrid score)
are not on a common scale and comparing their errors would let the metric choose
the task mix. \textit{(ii)} CURE has two levels, data source and class; our tree
reweights classes and datasets inside every group, including \grg, which CURE
sampled uniformly and which we bin by report labels. \textit{(iii)} Strata and
the \grg normal/abnormal split (fixed at one half, or bounded when reweighted)
keep normal examples in the mix: CURE traced hallucinations to
grounding data that is mostly abnormal, and normal reports, \grgNormalShare of
grounded-report training data, would otherwise be one label bin among
\grgBins and receive about $1/\grgBins$ of the draws before any reweighting. \textit{(iv)} CURE scores a random fixed-size subset per
source; we freeze a probe with examples in every leaf except the two VinDr-CXR
edema leaves (Update, above), including their views, so nearly every weight is
backed by its own score and the curves of successive validations are
comparable. CURE also reweights every 3,000 steps after a separate pre-training
stage; we reweight every \curEvery steps from the start of training.
The adaptive split is ablated in Sec.~\ref{sec:ablations}.

\section{Datasets and task formulation}
\label{sec:suppl_data}
Table~\ref{tab:dataset_stats_full} counts the data per task, dataset and split,
and Table~\ref{tab:dataset_provenance} gives what each dataset provides and how
we use it.

\begin{table*}[t]
\centering
\caption{\textbf{Data per task and dataset.} \textit{All} rows sum the
datasets. Pairs are prompt-answer pairs: one per (study, location) and subtask
for \agrg, (study, finding) for \fcrg, phrase for \pg, and report for \grg.
+Views counts every allowed view tuple of every pair (Sec.~\ref{sec:tasks}), an
upper bound on distinct training triples before image augmentation. Validation
and test count pairs.
$^\dagger$Every validation scores a fixed probe drawn from the validation split
(\statProbeItems items in total).
$^\ddagger$Training draws divided by training pairs (\% below one, $\times$
above): a run of \statTrainSteps steps (both stages) of \statBatch examples
draws \statTrainExamples, \statPerGroup per task group and an equal share per
\agrg subtask. Draws are with replacement and follow the curriculum, so this is
an average, not the share of pairs seen.
Test for \fcrg and \agrg is the full test pool, from which the evaluated sets
are drawn; CheXpert Plus has no test split. \pg and \grg test counts are the
evaluated sets (BrachioLab capped at 20 per anatomy).}
\label{tab:dataset_stats_full}
\setlength{\tabcolsep}{4pt}
\footnotesize
\begin{tabular}{l l r r r r r r}
\toprule
& & \multicolumn{2}{c}{Train} & & & & \\
\cmidrule(lr){3-4}
Task & Dataset & Pairs & +Views & Val. & Probe$^\dagger$ & Test & Draws/pair$^\ddagger$ \\
\midrule
FCRG & \textit{All} & 324,640 & 676,173 & 27,745 & 936 & 26,049 & 23.1\% \\
 & CheXpert Plus~\cite{chexpertplus} & 103,097 & 158,214 & 3,547 & 234 & -- & \\
 & IU X-ray~\cite{iuxray} & 13,257 & 37,013 & 5,660 & 234 & 6,056 & \\
 & MIMIC-CXR~\cite{mimiccxr,johnson2019mimic} & 113,295 & 274,058 & 8,142 & 234 & 9,394 & \\
 & ReXGradient~\cite{rexgradient} & 94,991 & 206,888 & 10,396 & 234 & 10,599 & \\
\midrule
AGRG Locate & \textit{All} & 29,040,707 & 65,866,521 & 533,292 & 597 & 638,592 & 0.09\% \\
 & CheXpert Plus~\cite{chexpertplus} & 7,393,817 & 11,625,474 & 7,868 & 123 & -- & \\
 & IU X-ray~\cite{iuxray} & 118,899 & 440,633 & 11,861 & 123 & 23,659 & \\
 & MIMIC-CXR~\cite{mimiccxr,johnson2019mimic} & 16,174,781 & 37,000,071 & 131,156 & 228 & 233,008 & \\
 & ReXGradient~\cite{rexgradient} & 5,353,210 & 16,800,343 & 382,407 & 123 & 381,925 & \\
\midrule
AGRG Describe & \textit{All} & 246,052 & 668,561 & 12,107 & 224 & 12,825 & 10.2\% \\
 & CheXpert Plus~\cite{chexpertplus} & 63,198 & 101,502 & 862 & 48 & -- & \\
 & IU X-ray~\cite{iuxray} & 13,904 & 41,606 & 1,507 & 47 & 3,015 & \\
 & MIMIC-CXR~\cite{mimiccxr,johnson2019mimic} & 99,057 & 330,262 & 5,535 & 81 & 5,615 & \\
 & ReXGradient~\cite{rexgradient} & 69,893 & 195,191 & 4,203 & 48 & 4,195 & \\
\midrule
AGRG Locate and describe & \textit{All} & 171,209 & 497,257 & 8,847 & 129 & 9,339 & 14.6\% \\
 & CheXpert Plus~\cite{chexpertplus} & 31,191 & 51,817 & 469 & 21 & -- & \\
 & IU X-ray~\cite{iuxray} & 8,195 & 24,532 & 887 & 21 & 1,811 & \\
 & MIMIC-CXR~\cite{mimiccxr,johnson2019mimic} & 93,432 & 310,963 & 5,231 & 66 & 5,254 & \\
 & ReXGradient~\cite{rexgradient} & 38,391 & 109,945 & 2,260 & 21 & 2,274 & \\
\midrule
PG & \textit{All} & 552,449 & 552,449 & 7,266 & 1,245 & 9,855 & 13.6\% \\
 & BrachioLab~\cite{brachiolab,wang2017chestx} & 320,073 & 320,073 & 2,073 & 196 & 280 & \\
 & ChestX-Det~\cite{chestx_det} & 5,165 & 5,165 & 466 & 195 & 706 & \\
 & CheXlocalize~\cite{chexlocalize} & 1,200 & 1,200 & 643 & 169 & 334 & \\
 & LATTE-CXR~\cite{latte_cxr,ghelichkhan2025latte} & 5,466 & 5,466 & 208 & 49 & 1,775 & \\
 & MIMIC-ILS~\cite{mimic_ils,choi2026ils} & 161,914 & 161,914 & 1,357 & 196 & 2,892 & \\
 & MS-CXR~\cite{mscxr} & 964 & 964 & 69 & 31 & 127 & \\
 & NODE21~\cite{node21} & 934 & 934 & 100 & 40 & 100 & \\
 & Object-CXR~\cite{object_cxr} & 4,300 & 4,300 & 100 & 40 & 100 & \\
 & PadChest-GR~\cite{padchest-gr} & 8,842 & 8,842 & 1,290 & 96 & 2,518 & \\
 & RANZCR~\cite{ranzcr_clip} & 14,846 & 14,846 & 177 & 37 & 158 & \\
 & RSNA~\cite{rsna_pneumonia} & 5,812 & 5,812 & 100 & 40 & 100 & \\
 & SIIM~\cite{siim_acr} & 2,379 & 2,379 & 100 & 40 & 190 & \\
 & TBX11K~\cite{tbx11k} & 1,221 & 1,221 & 202 & 40 & 205 & \\
 & VinDr-CXR~\cite{vindrcxr} & 19,333 & 19,333 & 381 & 76 & 370 & \\
\midrule
GRG & \textit{All} & 20,553 & 20,553 & 771 & 232 & 1,231 & $\times$3.6 \\
 & PadChest-GR~\cite{padchest-gr} & 3,185 & 3,185 & 455 & 118 & 915 & \\
 & VinDr-CXR~\cite{vindrcxr} & 17,368 & 17,368 & 316 & 114 & 316 & \\
\bottomrule
\end{tabular}

\end{table*}

\begin{table*}[p]
\centering
\caption{\textbf{Datasets: what each provides and how we use it.} Native
annotation is what the dataset releases; our adaptation is how its task files are
built; splits say where our training, validation, and test examples come from.
Where a dataset provides patient identifiers, our training, validation, and test
patients are disjoint; datasets without patient identifiers are split by image,
and our test files never share an image with training. Classes are counted in the training
files (FCRG findings / AGRG locations; PG phrase classes; GRG label bins). Gemini
is Gemini 3.5 Flash-Lite~\cite{gemini35flashlite}; FleXray boxes come
from~\cite{butoi2026flexray}.}
\label{tab:dataset_provenance}
\scriptsize
\renewcommand{\arraystretch}{1.0}
\setlength{\tabcolsep}{2.5pt}
\begin{tabularx}{\textwidth}{@{}>{\raggedright\arraybackslash}p{2.3cm} >{\raggedright\arraybackslash}X >{\raggedright\arraybackslash}X >{\raggedright\arraybackslash}p{4.2cm} r@{}}
\toprule
Dataset & Native annotation & Our adaptation & Splits & Classes \\
\midrule
\multicolumn{5}{@{}l}{\textit{FCRG and AGRG (classes: findings / locations)}} \\
\multicolumn{5}{@{}p{\textwidth}@{}}{\textit{All four:} every exam with a frontal or lateral view (FleXray view tags) enters the AGRG files with boxes for Locate; Gemini writes current-study descriptions per location on the exams below. For FCRG, report labels select per finding up to 1,000 positives and 800 negatives in training (300 and 150 for IU X-ray; Sec.~\ref{sec:suppl_pipelines}) and 100 and 100 in validation and test; Gemini answers with evidence and a verdict, \textit{not mentioned} answers are dropped, and template absences fill scarce findings.} \\
\addlinespace[2pt]
MIMIC-CXR~\cite{mimiccxr,johnson2019mimic} & Free-text reports; frontal and lateral views; Chest ImaGenome boxes on frontals. & Chest ImaGenome boxes its regions on frontals; FleXray boxes the other structures on frontals and all of them on laterals. Descriptions on a sample drawn over findings and locations. Exams with descriptions: train 11,921 of 221,676, val. 694 of 1,797, test 697 of 3,239. & Official. & 78 / 81 \\
CheXpert Plus~\cite{chexpertplus} & Free-text reports; frontal and lateral views; no boxes. & FleXray boxes; an exam is a study folder. Descriptions on a sample of training studies and on all validation studies. Exams with descriptions: train 11,998 of 187,149, val. 200 of 200. & Official train and validation; no test split. & 78 / 50 \\
ReXGradient~\cite{rexgradient} & Free-text reports; multi-view studies; no boxes. & FleXray boxes. Descriptions on a sample of every split. Exams with descriptions: train 11,972 of 138,421, val. 699 of 9,879, test 699 of 9,871. & Official. & 78 / 50 \\
IU X-ray~\cite{iuxray} & Free-text reports; frontal and lateral views; no boxes. & FleXray boxes. Descriptions on every report with a frontal view. Exams with descriptions: train 2,784 of 2,965, val. 293 of 296, test 590 of 590. & Validation and test of R2Gen~\cite{chen2020generating}; every other report in train. & 78 / 50 \\
\midrule
\multicolumn{5}{@{}l}{\textit{PG (classes: phrase classes)}} \\
MS-CXR~\cite{mscxr} & Report phrases with boxes on MIMIC-CXR frontals, with a category each. & One example per (image, phrase); the category is the class. & Official MIMIC-CXR train; other subjects split into validation and test by subject. & 8 \\
PadChest-GR~\cite{padchest-gr} & Report sentences and their labels with boxes. & Sentence and label phrases; the label group is the class; \textit{Normal} dropped. & Official. & 24 \\
VinDr-CXR~\cite{vindrcxr} & Boxes per reader for local labels; image-level global labels. & Readers merged at IoU 0.3; boxes a reader copied from an aortic or cardiac box under another label dropped; the label, lowercased with abbreviations spelled out, is the phrase; lung opacity also takes its subtypes' boxes. & Train: official train plus the official test images not held out. Validation and test: 100 official test images each, picked so that rare classes are covered. & 22 \\
LATTE-CXR~\cite{latte_cxr,ghelichkhan2025latte} & REFLACX ellipses and report sentences paired with them. & Label, label-combination, and report-sentence phrases at every certainty level; boxes are ellipse extents, pooled over readers. & Official MIMIC-CXR train; other subjects split into validation and test by subject. & 15 \\
RSNA~\cite{rsna_pneumonia} & Lung-opacity boxes. & Positive images only; one phrase. & 100 images each for validation and test, the rest train. & 1 \\
NODE21~\cite{node21} & Nodule boxes. & Positive images only; one phrase. & 100 images each for validation and test, the rest train. & 1 \\
TBX11K~\cite{tbx11k} & Active and latent tuberculosis boxes. & Positive images only; phrases for each type and for tuberculosis, one class. & Official train; official validation split into validation and test (100 images each). & 1 \\
SIIM~\cite{siim_acr} & Pneumothorax segmentation masks. & Positive images only; masks become one box per 8-connected region. & Official train; 100 official-test images for validation, the rest test. & 1 \\
MIMIC-ILS~\cite{mimic_ils,choi2026ils} & Lesion masks with instructions, generated automatically. & Phrases from the lesion type and the instruction's location; masks become one box per 8-connected region. & Official. & 7 \\
CheXlocalize~\cite{chexlocalize} & Radiologist segmentations of findings on CheXpert validation and test images. & Masks become one box per 8-connected region; the finding is the phrase. & Train: official test minus our test images. Test: up to half of each finding's official test images, from patients with no training image. Validation: official validation. & 10 \\
ChestX-Det~\cite{chestx_det} & Instance polygons of findings on NIH ChestX-ray14 images. & Polygons become boxes; the finding is the phrase (four names changed). & Official train; 150 official-test images for validation, the rest test. & 13 \\
BrachioLab~\cite{brachiolab,wang2017chestx} & Anatomy masks predicted by a TorchXRayVision model on NIH images. & Masks become one box per 8-connected region; the anatomy name is the phrase. & Official train; 150 official-test images for validation, the rest test (evaluated at 20 per anatomy). & 14 \\
RANZCR~\cite{ranzcr_clip} & Line and tube traces on an annotated subset. & A box around each trace; the device type is the class. & Patients drawn, rarest line label first, until validation and test hold about 150 studies each; 91 and 81 of them have traces. & 4 \\
Object-CXR~\cite{object_cxr} & Foreign objects as boxes, ellipses, or polygons. & A box per object; one phrase. & Official train; official dev split into validation and test (100 each, balanced over annotation shapes). & 1 \\
\midrule
\multicolumn{5}{@{}l}{\textit{GRG (classes: label bins)}} \\
PadChest-GR~\cite{padchest-gr} & Grounded reports: sentences with boxes and labels. & Sentences in report order, each followed by its boxes; label groups give the bins. & Official. & 26 \\
VinDr-CXR~\cite{vindrcxr} & Image labels and reader boxes (no reports). & Reports templated from the labels and merged boxes; \textit{No finding} when nothing is present. & As PG; validation and test add normal images in proportion. & 28 \\
\bottomrule
\end{tabularx}

\end{table*}

\subsection{Phrase-grounding phrases and boxes}
\label{sec:suppl_pg_phrases}
A \pg example is one image and one phrase; the answer lists every box of that
phrase on the image. The phrase is used exactly as stored, and its phrase class
serves only for sampling and per-class results.
\textit{Report text.} MS-CXR uses its report phrases verbatim. PadChest-GR uses
each finding's English report sentence and, as separate examples, each of the
finding's fine labels, all with the finding's boxes (about half of the test
examples are sentences). LATTE-CXR uses REFLACX report sentences that LATTE pairs with
ellipses, plus one phrase per REFLACX label and per label combination on one
ellipse (\textit{atelectasis or consolidation}), at every certainty level.
\textit{Templates.} MIMIC-ILS phrases are its automatically generated
instructions without the segmentation wording (\textit{pleural effusion in the
right lung base}) and the bare lesion name; an instruction about opacity also
yields the opacity subtype with the same location.
\textit{Class names.} The other datasets use the class name. VinDr-CXR and
CheXlocalize names are lowercased, with VinDr-CXR abbreviations spelled out
(\textit{ILD} $\rightarrow$ \textit{interstitial lung disease}), and BrachioLab
names become plain anatomy (\textit{Weasand} $\rightarrow$ \textit{trachea});
ChestX-Det (four classes renamed), RSNA, and SIIM keep the dataset's
capitalization (\textit{Fibrotic Lung Change}, \textit{Lung Opacity},
\textit{Pneumothorax}). TBX11K adds \textit{Tuberculosis} over both types.
\textit{Boxes.} Native boxes are kept, with VinDr-CXR readers merged at IoU 0.3
and LATTE-CXR ellipse extents pooled over readers. Masks and polygons become one
box per 8-connected component; Object-CXR ellipses and polygons become their
extents; a RANZCR line becomes the extent of its stroke.
Table~\ref{tab:pg_phrase_sources} lists the phrase and box sources per
dataset, and Table~\ref{tab:dataset_stats_full} the counts per split.

\begin{table*}[t]
\centering
\caption{\textbf{Phrase-grounding phrases and boxes per dataset.} Phrases:
distinct phrases in the training and test files; classes are the phrase classes
used for sampling and per-class results. Every example phrase occurs in the
task files.}
\label{tab:pg_phrase_sources}
\scriptsize
\begin{tabularx}{\textwidth}{l X X r r X}
\toprule
Dataset & Phrase & Boxes from & Phrases (train / test) & Classes & Example phrase \\
\midrule
MS-CXR & Report phrase, verbatim & Native boxes of the phrase & 640 / 72 & 8 & \textit{small right apical pneumothorax} \\
PadChest-GR & Report sentence (English) and each of its fine labels & The finding's boxes & 2,350 / 888 & 24 & \textit{aortic elongation} \\
LATTE-CXR & REFLACX report sentence, label, or label combination & Ellipse extents, pooled over readers & 1,282 / 495 & 15 & \textit{atelectasis or consolidation} \\
MIMIC-ILS & Lesion name, or lesion and location from the instruction & Masks, one box per component & 277 / 77 & 7 & \textit{pleural effusion in the right lung base} \\
VinDr-CXR & Class name, lowercased, abbreviations spelled out & Readers merged at IoU 0.3 & 22 / 21 & 22 & \textit{interstitial lung disease} \\
ChestX-Det & Class name (four renamed) & Polygons, one box per component & 13 / 13 & 13 & \textit{Fibrotic Lung Change} \\
CheXlocalize & Class name, lowercased & Filled outlines, one box per component & 10 / 10 & 10 & \textit{cardiomegaly} \\
BrachioLab & Anatomy name & Masks, one box per component & 14 / 14 & 14 & \textit{trachea} \\
RANZCR & Device name & Extent of each line trace & 4 / 4 & 4 & \textit{nasogastric tube} \\
TBX11K & Tuberculosis type, and \textit{Tuberculosis} over both & Native boxes & 3 / 3 & 1 & \textit{active tuberculosis} \\
RSNA & One fixed phrase & Native boxes & 1 / 1 & 1 & \textit{Lung Opacity} \\
NODE21 & One fixed phrase & Native boxes & 1 / 1 & 1 & \textit{nodule} \\
Object-CXR & One fixed phrase & Boxes; extents of ellipses and polygons & 1 / 1 & 1 & \textit{foreign object} \\
SIIM & One fixed phrase & Masks, one box per component & 1 / 1 & 1 & \textit{Pneumothorax} \\
\bottomrule
\end{tabularx}

\end{table*}

\begin{table*}[t]
\centering
\caption{\textbf{Tasks, view rules, prompts, and example answers.} Views drawn: the
rule the sampler applies each time an example is drawn (validation probes draw
once and keep the result). Answers are real validation examples, in the format
of the training targets. In AGRG answers, every boxed view is tagged, also when
it is the only one (\texttt{A:} and \texttt{B:} name the views in the order
shown, which is random, so a lateral shown first is \texttt{A:lateral}); a view without a box is not listed. Boxes are normalized
\texttt{[cx,cy,w,h]}.}
\label{tab:task_summary}
\footnotesize
\renewcommand{\arraystretch}{1.15}
\begin{tabularx}{\textwidth}{@{}>{\raggedright\arraybackslash}p{1.9cm} >{\raggedright\arraybackslash}p{3.3cm} >{\raggedright\arraybackslash}p{3.2cm} >{\raggedright\arraybackslash}X@{}}
\toprule
Task & Views drawn & Prompt & Example answer (dataset, views shown) \\
\midrule
FCRG & A frontal (a lateral if none), then with $p{=}0.5$ any other view & \texttt{Is loculated or fissural pleural effusion present?} & There is lobulated and loculated fluid within the left hemithorax, therefore a loculated/fissural effusion is definitely present. \hfill{\scriptsize\textit{(ReXGradient, frontal + lateral)}} \\
 &  & \texttt{Is pneumonia present?} & The lungs are hyperinflated without focal alveolar opacity, therefore pneumonia is definitely absent. \hfill{\scriptsize\textit{(IU X-ray, frontal + lateral)}} \\
\midrule
AGRG Locate & One or two views with a box & \texttt{Locate the C7 vertebra.} & Location of the C7 vertebra: A:frontal [0.50,0.05,0.18,0.10] B:lateral [0.62,0.08,0.16,0.08] \hfill{\scriptsize\textit{(CheXpert Plus, frontal + lateral)}} \\
\midrule
AGRG Describe & A frontal, then with $p{=}0.5$ any other view; none without a frontal & \texttt{Describe the mediastinum.} & Description of the mediastinum: Prominence of the mediastinal contour near the right hilum, which may represent the ascending aorta or mediastinal lymphadenopathy. \hfill{\scriptsize\textit{(IU X-ray, frontal)}} \\
\midrule
AGRG Locate and describe & A frontal with a box, then with $p{=}0.5$ any other view; if no frontal has a box, a frontal and a lateral with one & \texttt{Locate and describe the upper mediastinum.} & Location of the upper mediastinum: A:frontal [0.52,0.27,0.22,0.24]. Description: Mild mediastinal widening on the right side is from an air-filled neoesophagus. \hfill{\scriptsize\textit{(MIMIC-CXR, frontal)}} \\
\midrule
PG & One image & \texttt{Ground the phrase: Calcified pleural thickening in the left hemithorax} & Calcified pleural thickening in the left hemithorax: [0.83,0.54,0.16,0.31] [0.79,0.76,0.28,0.09] \hfill{\scriptsize\textit{(PadChest-GR, frontal)}} \\
\midrule
GRG & One image & \texttt{Generate a grounded report.} & Sternal cerclage wires from median sternotomy [0.48,0.41,0.14,0.34]. Left pleural effusion [0.72,0.57,0.39,0.59]. \hfill{\scriptsize\textit{(PadChest-GR, frontal)}} \\
\bottomrule
\end{tabularx}

\end{table*}

Table~\ref{tab:task_summary} gives each task's view rule and prompt with
example answers, and Fig.~\ref{fig:task_examples} shows one example per task
with its images.

\begin{figure*}[p]
\centering
\begin{minipage}[c]{0.40\textwidth}\centering
\def\taskimgw{0.40\linewidth}
\input{figures/tasks/agrg_suppl_images}
\end{minipage}\hfill
\begin{minipage}[c]{0.57\textwidth}
{\small\textbf{\agrg Locate and describe (IU X-ray; FleXray boxes on both views)}}\par\smallskip
\input{figures/tasks/agrg_suppl_text}
\end{minipage}
\par\medskip\hrule\medskip
\begin{minipage}[c]{0.40\textwidth}\centering
\def\taskimgw{0.40\linewidth}
\input{figures/tasks/fcrg_images}
\end{minipage}\hfill
\begin{minipage}[c]{0.57\textwidth}
{\small\textbf{\fcrg (IU X-ray; frontal and lateral, no boxes)}}\par\smallskip
\input{figures/tasks/fcrg_text}
\end{minipage}
\par\medskip\hrule\medskip
\begin{minipage}[c]{0.40\textwidth}\centering
\def\taskimgw{0.40\linewidth}
\input{figures/tasks/pg_images}
\end{minipage}\hfill
\begin{minipage}[c]{0.57\textwidth}
{\small\textbf{\pg (VinDr-CXR)}}\par\smallskip
\input{figures/tasks/pg_text}
\end{minipage}
\par\medskip\hrule\medskip
\begin{minipage}[c]{0.40\textwidth}\centering
\def\taskimgw{0.40\linewidth}
\input{figures/tasks/grg_padchest_images}
\end{minipage}\hfill
\begin{minipage}[c]{0.57\textwidth}
{\small\textbf{\grg (PadChest-GR; one color per sentence)}}\par\smallskip
\input{figures/tasks/grg_padchest_text}
\end{minipage}
\par\medskip\hrule\medskip
\begin{minipage}[c]{0.40\textwidth}\centering
\def\taskimgw{0.40\linewidth}
\input{figures/tasks/grg_vindr_images}
\end{minipage}\hfill
\begin{minipage}[c]{0.57\textwidth}
{\small\textbf{\grg (VinDr-CXR; report templated from labels and merged reader boxes)}}\par\smallskip
\input{figures/tasks/grg_vindr_text}
\end{minipage}
\caption{\textbf{One validation example per task}: the images, the prompt,
and the target answer, in the format of the training targets. Box colors match
the coordinates in the answer.}
\label{fig:task_examples}
\end{figure*}

\newpage%
\section{FleXray: boxes and view tags}
\label{sec:suppl_views}

\mysection{From masks to boxes.}
FleXray~\cite{butoi2026flexray} segments anatomical structures on X-rays of
any view. It pads each image to a square, resizes it to $256\times256$ and
returns one mask per structure at that size. We map each mask back to the
original image, ignore the padding, and turn every 8-connected component of at
least 16 pixels into a box, so paired structures (\eg, the clavicles) get one
box per side. A structure with no such component has no box on that image.
These boxes serve two purposes: \agrg Locate targets
(Sec.~\ref{sec:suppl_agrg_cure}) and the view tags below.

\mysection{View tags.}
\agrg and \fcrg need to know which image of a study is a frontal and which a
lateral, but the metadata cannot be relied on: IU X-ray has no view labels,
only \viewRexLabeledShare of ReXGradient images carry one, and some images are
not usable chest radiographs. We therefore tag every image from its FleXray
boxes alone, with the rule in Table~\ref{tab:view_rule}: a frontal has lungs on
both sides of the spine and the sternum over it, while a lateral has almost
all thoracic structures on one side of the spine. Images tagged \textit{noisy}
(missing or fragmented lungs or heart) or \textit{other} (neither pattern) are
dropped, \viewDropShare of the \viewImages images. For the heart count in row 3
and for rows 6 and 7, lung, heart, and clavicle boxes smaller than
\viewKeepLung, \viewKeepHeart, and \viewKeepClavicle of the largest box of the
same structure are discarded; the spine is its largest box.

Where metadata exists, the tags agree with it on \viewAgreeFrontal of the
frontals and \viewAgreeLateral of the laterals among \viewLabeled labeled
images (Table~\ref{tab:view_tags}); only \viewSwapShare are tagged as the
opposite view, and the rest are dropped as noisy or other. Agreement is lower on
ReXGradient's labeled subset (\viewAgreeFrontalRex and \viewAgreeLateralRex,
with \viewSwapShareRex tagged as the opposite view), the only check outside
MIMIC-CXR and CheXpert Plus; IU X-ray has no view labels.
Fig.~\ref{fig:view_tags} shows one image per tag.

\begin{table}[!ht]
\centering
\scriptsize
\caption{\textbf{View rule.} Conditions are checked in order on the FleXray
boxes of one image; areas and distances are fractions of the image size.}
\label{tab:view_rule}
\begin{tabularx}{\linewidth}{@{}r l >{\raggedright\arraybackslash}X@{}}
\toprule
\# & Tag & Condition (first match wins) \\
\midrule
1 & noisy & no lung box, or the largest lung box covers less than 0.03 of the image \\
2 & noisy & more than 140 boxes in total \\
3 & noisy & no heart box covering at least 0.03 of the image, or more than 2 heart boxes \\
4 & noisy & three or more lung boxes, the largest under 0.1 of the image \\
5 & other & no spine box \\
6 & frontal & the lungs extend at least 0.02 past both sides of the spine, the shorter side at least 0.25 of the longer; the clavicles, when present, lie above the spine's center; when there is a sternum box, at least 0.3 of its width lies within the spine's horizontal extent \\
7 & lateral & at least 0.9 of the area of the lungs, heart, clavicles, and sternum lies on one side of the spine \\
8 & other & anything else \\
\bottomrule
\end{tabularx}

\end{table}

\begin{table*}[t]
\centering
\small
\caption{\textbf{View tags.} Tags over every image with FleXray boxes, and
agreement with the dataset's view label where there is one (the number of
labeled images in parentheses). An image counts as agreeing only when its tag
equals its label; noisy and other tags count as disagreement. ReXGradient
labels cover part of the dataset; IU X-ray has none. CheXpert Plus has one
image fewer than its 223,462 released images: \texttt{PNG\_train/patient32368/study1/view1\_frontal.png}
is truncated in the release and cannot be read.}
\label{tab:view_tags}
\setlength{\tabcolsep}{3pt}
\begin{tabular}{@{}l r r r r r r r@{}}
\toprule
 & & \multicolumn{4}{c}{Tag (all images)} & \multicolumn{2}{c}{Agreement with metadata} \\
\cmidrule(lr){3-6}\cmidrule(l){7-8}
Dataset & Images & Frontal & Lateral & Noisy & Other & Frontal & Lateral \\
\midrule
MIMIC-CXR & 377,110 & 250,510 & 124,563 & 1,553 & 484 & 98.6\% (243,334) & 99.6\% (117,986) \\
CheXpert Plus & 223,461 & 190,229 & 32,739 & 343 & 150 & 99.6\% (191,070) & 99.9\% (32,391) \\
ReXGradient & 273,004 & 165,834 & 100,763 & 5,257 & 1,150 & 94.6\% (23,414) & 94.7\% (6,471) \\
IU X-ray & 7,470 & 3,819 & 3,636 & 15 & 0 & -- & -- \\
\bottomrule
\end{tabular}

\end{table*}

\begin{figure*}[t]
\centering
\input{figures/views/examples}
\caption{\textbf{One image per view tag}, with the FleXray boxes the rule reads:
lungs (green), heart (orange), spine (red), clavicles (blue), and sternum
(purple). The noisy image is not a chest radiograph and has no lung box; the
other image is rotated, so neither the frontal nor the lateral pattern holds.}
\label{fig:view_tags}
\end{figure*}

\section{VinDr-CXR: readers, lung opacity, and templated reports}
\label{sec:suppl_vindr}

VinDr-CXR~\cite{vindrcxr} has no reports: each image carries image-level labels
and, for \vindrLocalClasses local findings, boxes. Training images were read by
three radiologists independently; test images carry one consensus set. Our
validation and test sets are 100 official test images each (plus normal images
for \grg); the remaining official test images join training
(Table~\ref{tab:dataset_provenance}), so our training set mixes both kinds of
labels. The
same boxes feed \pg and \grg, after the following steps.

\mysection{Merging readers.}
Boxes of one finding on one image are clustered when they come from different
readers and overlap with IoU of at least \vindrMergeIou, and each cluster is
replaced by the box that encloses it; a box no other reader overlaps is kept.
The threshold makes the number of training boxes per image and finding
closest to that of the test consensus.

\mysection{Boxes copied onto the heart or aorta.}
A reader can give one rectangle several labels. When the same reader labeled a
rectangle as aortic enlargement or cardiomegaly and also as another finding,
the other label is dropped (\eg, a clavicle fracture on the aortic knob);
calcification is kept, since it occurs on the aortic knob. This removes
\vindrMislabelDropped boxes.

\mysection{Lung opacity and its subtypes.}
On the advice of a radiologist, we treat \vindrLoSubclasses findings as
subtypes of lung opacity: consolidation, nodule or mass, atelectasis,
pulmonary fibrosis, edema, infiltration, and interstitial lung disease. Their
boxes are copied into lung opacity and merged with its own boxes as above,
while each subtype keeps its own label and boxes. Interstitial lung disease is
here a boxed local finding that marks an opacity; the report labels of
Sec.~\ref{sec:suppl_cxr79} treat it as a report-level diagnosis with no parent,
as reports use the term. Over all \vindrGrgReports images of both official
splits, lung opacity thus grows from
\vindrLoImagesNative images and \vindrLoBoxesNative merged boxes to
\vindrLoImagesExtended images and \vindrLoBoxesExtended boxes. In \pg, the
phrase \textit{lung opacity} is grounded with all of them.

\mysection{Templated reports.}
A grounded report lists one sentence per local finding that has boxes (a
finding marked by any reader, or by the consensus on official test images), in a
fixed order (heart and mediastinum, lungs, pleura, bones), each followed by its
boxes; the \vindrGlobalClasses image-level diagnoses (\eg, pneumonia,
tuberculosis) follow without boxes. To avoid repeating a box, the lung-opacity
sentence keeps only the boxes that no subtype sentence already gives (IoU of
at least \vindrMergeIou); in \vindrGrgLoUnboxedShare of the
\vindrGrgLoSentences reports that mention lung opacity, the sentence therefore
has no box (Fig.~\ref{fig:task_examples}). An image with no finding gets the
report \textit{No finding}. When one or two readers marked no finding but
another reader found something, the report lists the findings and ends with
\textit{No other relevant findings are noted}. Splits are given in
Table~\ref{tab:dataset_provenance}.

\mysection{Label bins.}
For curriculum sampling, each \grg report is filed under a label bin for every
finding it reports (a PadChest-GR label group or a VinDr-CXR finding class),
or under \textit{no finding}: PadChest-GR has \grgBinsPadchest bins and
VinDr-CXR \grgBinsVindr, counting \textit{no finding}; \grgBinsShared names
occur in both and are shared (atelectasis, cardiomegaly, pleural effusion,
pleural thickening, and \textit{no finding}), giving \grgBins bins in all.

\section{Report labels for \cxrClasses classes}
\label{sec:suppl_cxr79}

\mysection{Classes.}
The label set has \cxrClasses classes: \fcrgFindings findings, devices, and states, plus
\textit{no finding}. It harmonizes the labels of VinDr-CXR~\cite{vindrcxr}
(\cxrVindrLabels labels), CXR-LT 2024~\cite{lin2025cxr} (\cxrCxrltLabels labels), and an
internal radiologist-curated label set into one image-oriented hierarchy: a
parent is a true is-a generalization of its children, so a present child makes
its parents present; classes describe radiographic appearance rather than
etiology where the radiograph cannot establish etiology; and entities a
radiograph cannot reliably separate are merged (e.g., nodule and mass). Each
class has a short definition in the ontology and a detailed one used for
labeling, which states what in a report supports the class and what does not
(pleural effusion is shown below). The definitions were drafted and refined
iteratively with LLM assistants, consulting radiology references such as
RadLex and Radiopaedia, and checked against the labeled reports during the
regular-expression work described next.
Tables~\ref{tab:cxr79_classes_a} and~\ref{tab:cxr79_classes_b} list the classes
in \ontologyCategories categories with their parents and short definitions.
Fig.~\ref{fig:cxr79_hierarchy} draws the \ontologyLinks parent links: they join
\ontologyGroupClasses classes into \ontologyGroups groups, \ontologyMultiParent
classes have two parents (\eg, hydropneumothorax is both a pleural effusion and
a pneumothorax), and \ontologyIsolated classes stand alone.

\begin{table*}[p]
\centering
\scriptsize
\caption{\textbf{Report label classes (1 of 2)}, by category (number of classes
in parentheses). Parents are the classes a present class makes present
(Fig.~\ref{fig:cxr79_hierarchy}). The short definition is the one in the
ontology; labeling uses a longer one per class (pleural effusion is shown in
Sec.~\ref{sec:suppl_cxr79}). Every class except \textit{no finding} is an \fcrg
finding.}
\label{tab:cxr79_classes_a}
\begin{tabularx}{\textwidth}{@{}>{\raggedright\arraybackslash}p{2.9cm}>{\raggedright\arraybackslash}p{2.5cm}>{\raggedright\arraybackslash}X@{}}
\toprule
Class & Parents & Short definition \\
\midrule
\multicolumn{3}{@{}l}{\textit{Global} (1)} \\
No finding & -- & Adequate chest radiograph with none of the modeled abnormal findings or support devices/hardware present. \\
\addlinespace[2pt]
\multicolumn{3}{@{}l}{\textit{Calcific findings} (1)} \\
Calcification & -- & Any radiopaque calcific density in the chest field of view, including nonspecific calcification and localized aortic, cardiac/valvular, pleural, pulmonary, nodal, or other soft-tissue calcification. \\
\addlinespace[2pt]
\multicolumn{3}{@{}l}{\textit{Pulmonary opacity} (11)} \\
Lung opacity & -- & Any increased pulmonary attenuation on CXR, including nonspecific opacity and more specific airspace, alveolar, interstitial, atelectatic, edematous, fibrotic, scar-like, or nodular patterns. \\
Ground-glass opacity/pattern & Lung opacity & Hazy pulmonary opacity that preserves underlying bronchovascular margins as judged on CXR. \\
Consolidation & Lung opacity & Dense airspace opacity that obscures underlying vessel margins and may contain air bronchograms. \\
Atelectasis & Lung opacity & Pulmonary volume loss with associated increased opacity or displacement of fissures, vessels, hilum, or mediastinum. \\
Lobar atelectasis & Atelectasis & Atelectasis localized to a pulmonary lobe with compatible lobar volume-loss signs. \\
Rounded atelectasis & Atelectasis & Rounded peripheral atelectatic opacity with pleural association and characteristic converging bronchovascular markings when visible. \\
Reticular interstitial opacity/pattern & Lung opacity & Network-like pulmonary linear opacities forming a reticular pattern on CXR. \\
Kerley lines & Lung opacity & Visible linear opacities produced by thickened pulmonary interlobular septa, including Kerley A, B, and C lines and equivalent septal-line descriptions on CXR. \\
Pulmonary edema & Lung opacity & Interstitial or alveolar pulmonary fluid accumulation visible on CXR and interpreted as pulmonary edema. \\
Fibrotic lung change & Lung opacity & Chronic fibrotic parenchymal remodeling with coarse reticulation, architectural distortion, volume loss, honeycombing, or traction bronchiectasis, beyond isolated focal scarring. \\
Focal pulmonary scarring & Lung opacity & Focal or limited chronic linear, apical, or pleuroparenchymal opacity with scar-like distortion. \\
\addlinespace[2pt]
\multicolumn{3}{@{}l}{\textit{Diagnostic label} (3)} \\
Pneumonia & Lung opacity & Explicit radiographic or report-level diagnosis of pneumonia supported by the CXR interpretation. \\
Tuberculosis & -- & Thoracic tuberculosis on CXR: explicit active or suspected TB involving lung, pleura, nodes, or other thoracic structures, or currently visible radiographic sequelae explicitly attributed to prior TB. \\
Interstitial lung disease & -- & Explicit report-level diagnosis or diagnostic impression of interstitial lung disease on CXR. \\
\addlinespace[2pt]
\multicolumn{3}{@{}l}{\textit{Focal lesion findings} (4)} \\
Pulmonary nodule or mass & Lung opacity & Discrete intrapulmonary nodular or mass-like opacity of any size, without requiring a nodule-versus-mass size cutoff. \\
Calcified pulmonary nodule or granuloma & Calcification; Pulmonary nodule or mass & Intrapulmonary nodule or granuloma with convincing calcification, or an explicitly calcified pulmonary granulomatous focus. \\
Pulmonary cavity & -- & Gas-containing lucency within a pulmonary opacity, mass, or nodule with a discernible wall. \\
Pulmonary cyst or bulla & -- & Discrete thin-walled intrapulmonary lucency described as a cyst, bulla, or bleb, without requiring a cyst-versus-bulla distinction. \\
\addlinespace[2pt]
\multicolumn{3}{@{}l}{\textit{Pulmonary parenchyma} (1)} \\
Emphysema & -- & Hyperlucent lungs with vascular attenuation or bullous change compatible with emphysematous destruction. \\
\addlinespace[2pt]
\multicolumn{3}{@{}l}{\textit{Lung volume} (2)} \\
Low lung volume & -- & Reduced overall inspiratory lung expansion on the available projection, whether from technique, effort, or physiology, reflected by report-supported low volumes, hypoinflation, or poor inspiration. \\
Hyperinflation & -- & Increased overall lung volume with excessive expansion on the available projection, including report-supported hyperinflation, hyperexpansion, overdistention, or hyperaeration. \\
\addlinespace[2pt]
\multicolumn{3}{@{}l}{\textit{Pleura} (9)} \\
Pleural effusion & -- & Fluid in the pleural space producing meniscus, dependent opacity, or other compatible pleural-fluid morphology. \\
Loculated/fissural effusion & Pleural effusion & Non-free pleural fluid confined by adhesions or collecting within an interlobar fissure. \\
Costophrenic angle blunting & -- & Loss of the normally sharp costophrenic angle, sulcus, or recess on an appropriate projection. \\
Pneumothorax & -- & Pleural gas with a visible visceral pleural line and absent peripheral lung markings or equivalent compatible signs. \\
Hydropneumothorax & Pleural effusion; Pneumothorax & Concurrent pleural gas and fluid, often producing a straight air-fluid level. \\
Pleural thickening & -- & Focal or diffuse increased pleural density or width consistent with pleural thickening. \\
Pleural plaque & Pleural thickening & Discrete focal pleural thickening with plaque or plaque-like morphology, whether calcified or noncalcified. \\
Pleural calcification & Pleural thickening; Calcification & Calcific density localized to the pleura. \\
Pleural nodule or mass & -- & Focal pleural-based soft-tissue opacity described as a nodule or mass. \\
\addlinespace[2pt]
\multicolumn{3}{@{}l}{\textit{Cardiomediastinal} (14)} \\
Enlarged cardiomediastinal silhouette & -- & Enlargement or widening of the cardiac, mediastinal, or combined cardiomediastinal silhouette on CXR. \\
Enlarged cardiac silhouette & Enlarged cardiomediastinal silhouette & Cardiac silhouette larger than expected for projection and thoracic size. \\
Pulmonary vascular congestion & -- & Prominent or redistributed pulmonary vessels indicating increased pulmonary vascular volume or pressure. \\
Enlarged pulmonary artery & -- & Enlargement of the main or central pulmonary arterial contour on CXR. \\
Aortic enlargement/ectasia & Enlarged cardiomediastinal silhouette & Increased caliber or ectatic contour of the thoracic aorta visible on CXR. \\
Aortic tortuosity/elongation & -- & Elongated or tortuous thoracic aortic contour independent of definite caliber enlargement. \\
Aortic calcification & Calcification & Calcific density localized to the wall or contour of the thoracic aorta. \\
\bottomrule
\end{tabularx}

\end{table*}

\begin{table*}[p]
\centering
\scriptsize
\caption{\textbf{Report label classes (2 of 2).} Continued from
Table~\ref{tab:cxr79_classes_a}.}
\label{tab:cxr79_classes_b}
\setlength{\tabcolsep}{4pt}%
\begin{tabularx}{\textwidth}{@{}>{\raggedright\arraybackslash}p{2.9cm}>{\raggedright\arraybackslash}p{2.5cm}>{\raggedright\arraybackslash}X@{}}
\toprule
Class & Parents & Short definition \\
\midrule
\multicolumn{3}{@{}l}{\textit{Cardiomediastinal} (14), continued} \\
Cardiac/valvular/pericardial calcification & Calcification & Calcific density localized to a native cardiac valve or annulus, myocardium, pericardium, coronary arteries, or another cardiac structure. \\
Hilar enlargement & -- & Enlargement or abnormal prominence of one or both hila without assigning vascular, nodal, or mass etiology. \\
Hilar or mediastinal nodal enlargement & -- & Hilar or mediastinal contour abnormality interpreted radiographically as enlarged lymph nodes. \\
Mediastinal widening & Enlarged cardiomediastinal silhouette & Generalized widening of the mediastinal contour beyond that expected for projection and patient positioning, including named regional widening such as the superior mediastinum. \\
Mediastinal mass & -- & Focal mediastinal soft-tissue opacity or contour abnormality characterized as a mass or mass-like lesion. \\
Mediastinal shift & -- & Displacement of mediastinal structures from their expected central position. \\
Pneumomediastinum & -- & Gas outlining mediastinal structures outside the normal airway or esophagus. \\
\addlinespace[2pt]
\multicolumn{3}{@{}l}{\textit{Airway} (3)} \\
Bronchiectasis & -- & Radiographic bronchial dilatation suggested by tram-track lines, ring shadows of dilated bronchi, or report-supported airway enlargement, including traction bronchiectasis and, by ontology convention, bronchiolectasis. \\
Bronchial wall thickening & -- & Visible thickening of the bronchial walls or peribronchial tissues producing bronchial or peribronchial cuffing. \\
Tracheal deviation & -- & Tracheal air column displaced from its expected position after accounting for patient rotation and positioning. \\
\addlinespace[2pt]
\multicolumn{3}{@{}l}{\textit{Diaphragm} (4)} \\
Elevated/eventrated hemidiaphragm & -- & A right or left hemidiaphragm is abnormally elevated or has a focal elevated contour compatible with eventration. \\
Flattened diaphragm & -- & Reduced normal curvature of the diaphragmatic dome, including explicitly flattened or straightened diaphragmatic contour. \\
Hernia & -- & Any hernia visible on CXR, including hiatal, other diaphragmatic, and thoracic-wall lung herniation. \\
Hiatal hernia & Hernia & Retrocardiac or lower mediastinal herniation through the esophageal hiatus, often with an air-fluid level. \\
\addlinespace[2pt]
\multicolumn{3}{@{}l}{\textit{Upper abdomen} (1)} \\
Pneumoperitoneum & -- & Free intraperitoneal gas visible beneath the diaphragm or elsewhere on the included upper abdomen. \\
\addlinespace[2pt]
\multicolumn{3}{@{}l}{\textit{Bone fracture findings} (4)} \\
Bone fracture & -- & Any osseous fracture visible on CXR, including nonspecific fracture annotations and site-specific rib, clavicle, vertebral, or other included bone fractures within the field of view. \\
Clavicle fracture & Bone fracture & Acute, healing, or residual/sequelae of a clavicle fracture visible on CXR. \\
Rib fracture & Bone fracture & Acute, healing, or residual/sequelae of one or more rib fractures visible on CXR. \\
Vertebral compression fracture & Bone fracture & Loss of vertebral body height characterized as a compression fracture or compression deformity visible on CXR. \\
\addlinespace[2pt]
\multicolumn{3}{@{}l}{\textit{Musculoskeletal} (5)} \\
Focal osseous lesion & -- & One or more discrete lytic, sclerotic, expansile, or otherwise abnormal lesions in a bone within the CXR field of view. \\
Degenerative osseous change & -- & Visible spondylotic or arthritic osseous change within the CXR field of view, including osteophytes or joint-space degeneration. \\
Radiographic osteopenia & -- & Subjectively reduced osseous radiodensity on CXR suggestive of osteopenia. \\
Scoliosis & -- & Lateral curvature of the included spine visible on CXR. \\
Kyphosis & -- & Excessive thoracic sagittal curvature visible on an appropriate projection. \\
\addlinespace[2pt]
\multicolumn{3}{@{}l}{\textit{Support device} (13)} \\
Support device present & -- & Any therapeutic medical device, line, tube, implant, prosthesis, or surgical/fixation hardware visible on CXR, including nonspecific device mentions and named device subtypes. \\
Support line present & Support device present & One or more therapeutic intravascular or vascular-access lines visible on CXR, including nonspecific line mentions and named line subtypes. \\
Support tube present & Support device present & One or more therapeutic tubes visible on CXR, including nonspecific tube mentions and named tube subtypes. \\
Endotracheal tube & Support tube present & A tube identified as an endotracheal tube whose radiopaque course or tip is visible on CXR, including when malpositioned. \\
Enteric tube & Support tube present & An enteral feeding or decompression tube (e.g., NG/OG, Dobhoff, NJ, gastrostomy, PEG) whose course or tip is visible on CXR, including when malpositioned. \\
Central venous catheter & Support line present & A catheter identified as a central venous access device whose course or tip is visible on CXR, including PICC and implanted venous ports; includes malpositioned intended CVCs. \\
Chest tube & Support tube present & A tube or catheter identified as a pleural drainage device whose course or tip is visible on CXR, including when malpositioned. \\
Pacemaker/ICD & Support device present & Permanent implanted cardiac rhythm device hardware (pacemaker, ICD, or CRT) or associated leads visible on CXR, including retained leads without a generator. \\
Prosthetic cardiac valve & Support device present & Visible prosthetic heart-valve apparatus, including mechanical, bioprosthetic, and TAVR/TAVI prostheses. \\
Vascular graft/stent & Support device present & A vascular stent, stent-graft, endoprosthesis, or other vascular prosthesis visible within the CXR field of view. \\
Breast implant & Support device present & One or more breast implants or prostheses visible or explicitly identified on the current CXR, including ruptured or otherwise abnormal implants. \\
Sternotomy wires & Support device present & Metallic sternal closure wires, cables, or equivalent wire-based median sternotomy closure hardware visible on CXR. \\
Device abnormality & Support device present & A currently visible therapeutic device has a radiographically characterized abnormality of course, location, tip position, or structural integrity. \\
\addlinespace[2pt]
\multicolumn{3}{@{}l}{\textit{Soft tissue} (1)} \\
Subcutaneous emphysema & -- & Gas lucencies track within chest-wall or neck soft tissues. \\
\addlinespace[2pt]
\multicolumn{3}{@{}l}{\textit{Other} (1)} \\
Nontherapeutic foreign body & -- & Unexpected internal or retained foreign material not intended as a medical device, prosthesis, or therapeutic implant. \\
\addlinespace[2pt]
\multicolumn{3}{@{}l}{\textit{Anatomic variant} (1)} \\
Azygos lobe & -- & Accessory azygos fissure and arch create the characteristic right upper-lung azygos lobe appearance. \\
\bottomrule
\end{tabularx}

\end{table*}

\begin{figure*}[p]
\centering
\begin{tikzpicture}[
  cls/.style={draw=gray!65,rounded corners=1.5pt,fill=white,font=\scriptsize,inner sep=0pt,inner ysep=0.070cm,text width=3.00cm,align=center},
  root/.style={draw=black!70,font=\scriptsize\bfseries},
  link/.style={draw=gray!70,-{Stealth[length=3pt,width=2.4pt]},line width=0.4pt},
]
\node[cls,root] (calcification) at (1.500,-1.226) {Calcification};
\node[cls,root] (pleural_thickening) at (1.500,-2.270) {Pleural thickening};
\node[cls,root] (lung_opacity) at (1.500,-5.997) {Lung opacity};
\node[cls] (aortic_calcification) at (5.050,-0.215) {Aortic calcification};
\node[cls] (cardiac_or_valvular_calcification) at (5.050,-1.015) {Cardiac/valvular/\\pericardial\\calcification};
\node[cls] (pleural_calcification) at (5.050,-2.015) {Pleural calcification};
\node[cls] (pleural_plaque) at (5.050,-2.525) {Pleural plaque};
\node[cls] (pulmonary_nodule_or_mass) at (5.050,-3.180) {Pulmonary nodule or\\mass};
\node[cls] (ground_glass_opacity_pattern) at (5.050,-3.980) {Ground-glass opacity/\\pattern};
\node[cls] (consolidation) at (5.050,-4.635) {Consolidation};
\node[cls] (pneumonia) at (5.050,-5.145) {Pneumonia};
\node[cls] (atelectasis) at (5.050,-5.655) {Atelectasis};
\node[cls] (reticular_interstitial_opacity_pattern) at (5.050,-6.310) {Reticular interstitial\\opacity/pattern};
\node[cls] (kerley_lines) at (5.050,-6.965) {Kerley lines};
\node[cls] (pulmonary_edema) at (5.050,-7.475) {Pulmonary edema};
\node[cls] (fibrotic_lung_change) at (5.050,-7.985) {Fibrotic lung change};
\node[cls] (focal_pulmonary_scarring) at (5.050,-8.640) {Focal pulmonary\\scarring};
\node[cls] (calcified_pulmonary_nodule_or_granuloma) at (8.600,-2.420) {Calcified pulmonary\\nodule or granuloma};
\node[cls] (lobar_atelectasis) at (8.600,-5.400) {Lobar atelectasis};
\node[cls] (rounded_atelectasis) at (8.600,-5.910) {Rounded atelectasis};
\node[cls,root] (support_device_present) at (1.500,-12.023) {Support device present};
\node[cls] (support_line_present) at (5.050,-10.075) {Support line present};
\node[cls] (support_tube_present) at (5.050,-10.585) {Support tube present};
\node[cls] (pacemaker_or_icd) at (5.050,-11.095) {Pacemaker/ICD};
\node[cls] (prosthetic_cardiac_valve) at (5.050,-11.750) {Prosthetic cardiac\\valve};
\node[cls] (vascular_graft_or_stent) at (5.050,-12.405) {Vascular graft/stent};
\node[cls] (breast_implant) at (5.050,-12.915) {Breast implant};
\node[cls] (sternotomy_wires) at (5.050,-13.425) {Sternotomy wires};
\node[cls] (device_abnormality) at (5.050,-13.935) {Device abnormality};
\node[cls] (central_venous_catheter) at (8.600,-9.565) {Central venous catheter};
\node[cls] (endotracheal_tube) at (8.600,-10.075) {Endotracheal tube};
\node[cls] (enteric_tube) at (8.600,-10.585) {Enteric tube};
\node[cls] (chest_tube) at (8.600,-11.095) {Chest tube};
\node[cls,root] (pleural_effusion) at (12.200,-0.596) {Pleural effusion};
\node[cls,root] (pneumothorax) at (12.200,-1.106) {Pneumothorax};
\node[cls] (loculated_or_fissural_pleural_effusion) at (15.750,-0.360) {Loculated/fissural\\effusion};
\node[cls] (hydropneumothorax) at (15.750,-1.015) {Hydropneumothorax};
\node[cls,root] (enlarged_cardiomediastinal_silhouette) at (12.200,-2.783) {Enlarged\\cardiomediastinal\\silhouette};
\node[cls] (enlarged_cardiac_silhouette) at (15.750,-2.031) {Enlarged cardiac\\silhouette};
\node[cls] (aortic_enlargement_or_ectasia) at (15.750,-2.831) {Aortic enlargement/\\ectasia};
\node[cls] (mediastinal_widening) at (15.750,-3.486) {Mediastinal widening};
\node[cls,root] (hernia) at (12.200,-4.266) {Hernia};
\node[cls] (hiatal_hernia) at (15.750,-4.266) {Hiatal hernia};
\node[cls,root] (bone_fracture) at (12.200,-5.605) {Bone fracture};
\node[cls] (clavicle_fracture) at (15.750,-5.046) {Clavicle fracture};
\node[cls] (rib_fracture) at (15.750,-5.556) {Rib fracture};
\node[cls] (vertebral_compression_fracture) at (15.750,-6.211) {Vertebral compression\\fracture};
\node[cls] (no_finding) at (12.200,-7.586) {No finding};
\node[cls] (tuberculosis) at (12.200,-8.096) {Tuberculosis};
\node[cls] (interstitial_lung_disease) at (12.200,-8.751) {Interstitial lung\\disease};
\node[cls] (pulmonary_cavity) at (12.200,-9.406) {Pulmonary cavity};
\node[cls] (pulmonary_cyst_or_bulla) at (12.200,-9.916) {Pulmonary cyst or bulla};
\node[cls] (emphysema) at (12.200,-10.426) {Emphysema};
\node[cls] (low_lung_volume) at (12.200,-10.936) {Low lung volume};
\node[cls] (hyperinflation) at (12.200,-11.446) {Hyperinflation};
\node[cls] (costophrenic_angle_blunting) at (12.200,-12.101) {Costophrenic angle\\blunting};
\node[cls] (pleural_nodule_or_mass) at (12.200,-12.756) {Pleural nodule or mass};
\node[cls] (pulmonary_vascular_congestion) at (12.200,-13.411) {Pulmonary vascular\\congestion};
\node[cls] (enlarged_pulmonary_artery) at (12.200,-14.211) {Enlarged pulmonary\\artery};
\node[cls] (aortic_tortuosity_or_elongation) at (12.200,-15.011) {Aortic tortuosity/\\elongation};
\node[cls] (hilar_enlargement) at (12.200,-15.666) {Hilar enlargement};
\node[cls] (hilar_or_mediastinal_nodal_enlargement) at (12.200,-16.321) {Hilar or mediastinal\\nodal enlargement};
\node[cls] (mediastinal_mass) at (12.200,-16.976) {Mediastinal mass};
\node[cls] (mediastinal_shift) at (15.750,-7.586) {Mediastinal shift};
\node[cls] (pneumomediastinum) at (15.750,-8.096) {Pneumomediastinum};
\node[cls] (bronchiectasis) at (15.750,-8.606) {Bronchiectasis};
\node[cls] (bronchial_wall_thickening) at (15.750,-9.261) {Bronchial wall\\thickening};
\node[cls] (tracheal_deviation) at (15.750,-9.916) {Tracheal deviation};
\node[cls] (elevated_or_eventrated_hemidiaphragm) at (15.750,-10.571) {Elevated/eventrated\\hemidiaphragm};
\node[cls] (flattened_diaphragm) at (15.750,-11.226) {Flattened diaphragm};
\node[cls] (pneumoperitoneum) at (15.750,-11.736) {Pneumoperitoneum};
\node[cls] (focal_osseous_lesion) at (15.750,-12.246) {Focal osseous lesion};
\node[cls] (degenerative_osseous_change) at (15.750,-12.901) {Degenerative osseous\\change};
\node[cls] (radiographic_osteopenia) at (15.750,-13.556) {Radiographic osteopenia};
\node[cls] (scoliosis) at (15.750,-14.066) {Scoliosis};
\node[cls] (kyphosis) at (15.750,-14.576) {Kyphosis};
\node[cls] (subcutaneous_emphysema) at (15.750,-15.086) {Subcutaneous emphysema};
\node[cls] (nontherapeutic_foreign_body) at (15.750,-15.741) {Nontherapeutic foreign\\body};
\node[cls] (azygos_lobe) at (15.750,-16.396) {Azygos lobe};
\draw[link] (lung_opacity.east) to[out=0,in=180] (ground_glass_opacity_pattern.west);
\draw[link] (lung_opacity.east) to[out=0,in=180] (consolidation.west);
\draw[link] (lung_opacity.east) to[out=0,in=180] (pneumonia.west);
\draw[link] (lung_opacity.east) to[out=0,in=180] (atelectasis.west);
\draw[link] (atelectasis.east) to[out=0,in=180] (lobar_atelectasis.west);
\draw[link] (atelectasis.east) to[out=0,in=180] (rounded_atelectasis.west);
\draw[link] (lung_opacity.east) to[out=0,in=180] (reticular_interstitial_opacity_pattern.west);
\draw[link] (lung_opacity.east) to[out=0,in=180] (kerley_lines.west);
\draw[link] (lung_opacity.east) to[out=0,in=180] (pulmonary_edema.west);
\draw[link] (lung_opacity.east) to[out=0,in=180] (fibrotic_lung_change.west);
\draw[link] (lung_opacity.east) to[out=0,in=180] (focal_pulmonary_scarring.west);
\draw[link] (lung_opacity.east) to[out=0,in=180] (pulmonary_nodule_or_mass.west);
\draw[link] (calcification.east) to[out=0,in=180] (3.550,-1.660) -- (6.550,-1.660) to[out=0,in=180] (calcified_pulmonary_nodule_or_granuloma.west);
\draw[link] (pulmonary_nodule_or_mass.east) to[out=0,in=180] (calcified_pulmonary_nodule_or_granuloma.west);
\draw[link] (pleural_thickening.east) to[out=0,in=180] (pleural_plaque.west);
\draw[link] (pleural_thickening.east) to[out=0,in=180] (pleural_calcification.west);
\draw[link] (calcification.east) to[out=0,in=180] (pleural_calcification.west);
\draw[link] (calcification.east) to[out=0,in=180] (aortic_calcification.west);
\draw[link] (calcification.east) to[out=0,in=180] (cardiac_or_valvular_calcification.west);
\draw[link] (support_device_present.east) to[out=0,in=180] (support_line_present.west);
\draw[link] (support_device_present.east) to[out=0,in=180] (support_tube_present.west);
\draw[link] (support_tube_present.east) to[out=0,in=180] (endotracheal_tube.west);
\draw[link] (support_tube_present.east) to[out=0,in=180] (enteric_tube.west);
\draw[link] (support_line_present.east) to[out=0,in=180] (central_venous_catheter.west);
\draw[link] (support_tube_present.east) to[out=0,in=180] (chest_tube.west);
\draw[link] (support_device_present.east) to[out=0,in=180] (pacemaker_or_icd.west);
\draw[link] (support_device_present.east) to[out=0,in=180] (prosthetic_cardiac_valve.west);
\draw[link] (support_device_present.east) to[out=0,in=180] (vascular_graft_or_stent.west);
\draw[link] (support_device_present.east) to[out=0,in=180] (breast_implant.west);
\draw[link] (support_device_present.east) to[out=0,in=180] (sternotomy_wires.west);
\draw[link] (support_device_present.east) to[out=0,in=180] (device_abnormality.west);
\draw[link] (pleural_effusion.east) to[out=0,in=180] (loculated_or_fissural_pleural_effusion.west);
\draw[link] (pleural_effusion.east) to[out=0,in=180] (hydropneumothorax.west);
\draw[link] (pneumothorax.east) to[out=0,in=180] (hydropneumothorax.west);
\draw[link] (enlarged_cardiomediastinal_silhouette.east) to[out=0,in=180] (enlarged_cardiac_silhouette.west);
\draw[link] (enlarged_cardiomediastinal_silhouette.east) to[out=0,in=180] (aortic_enlargement_or_ectasia.west);
\draw[link] (enlarged_cardiomediastinal_silhouette.east) to[out=0,in=180] (mediastinal_widening.west);
\draw[link] (hernia.east) to[out=0,in=180] (hiatal_hernia.west);
\draw[link] (bone_fracture.east) to[out=0,in=180] (clavicle_fracture.west);
\draw[link] (bone_fracture.east) to[out=0,in=180] (rib_fracture.west);
\draw[link] (bone_fracture.east) to[out=0,in=180] (vertebral_compression_fracture.west);
\end{tikzpicture}
\caption{\textbf{Class hierarchy of the report labels.} An arrow goes from a
parent to a subtype; a present class makes all its ancestors present. Bold:
classes without a parent that have subtypes. Bottom right: the
\ontologyIsolated classes with no parent and no subtype, by category.}
\label{fig:cxr79_hierarchy}
\end{figure*}
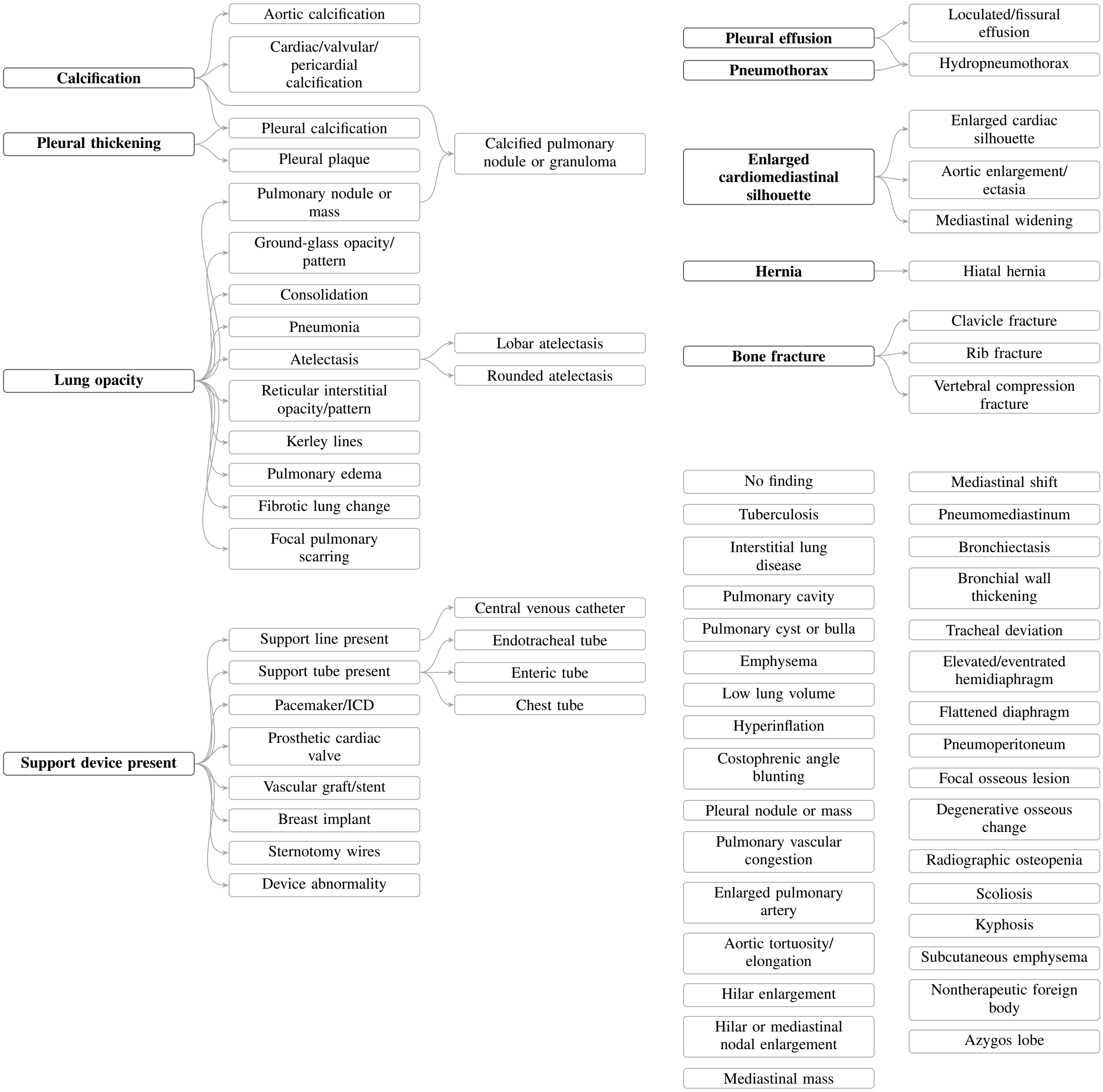

\mysection{Stage 1: candidates.}
Regular expressions, one set per class, run over every report and
propose the report-class pairs to label; a pair also becomes a candidate when a
descendant class matches. The patterns were written and refined by LLM coding
agents in two loops, always taking the detailed class definition as the
reference. First, agents compared the patterns with LLM labels of all
\cxrClasses classes on a sample of \cxrRegexSample reports, drawn per dataset in
three parts (the most complex reports, a round-robin over classes so rare classes
appear, and reports spread over complexity), and fixed
false negatives and false positives; when a missed report did not support the
class under its definition (e.g., an effusion labeled as costophrenic angle
blunting, or a generic opacity labeled as consolidation), the LLM label was
judged wrong and the pattern was left unchanged. Second, \cxrWaves waves
alternated hunting agents, which looked for reports that support a class but
escape its patterns, and fitting agents, which extended the patterns to cover
them without losing precision on the sample. In the first
\cxrWavesSyntheticFrom waves the hunts walked the four report corpora; in the
remaining ones they searched the corpora by keyword and also wrote synthetic
reports to probe gaps in the patterns. Over all waves the hunts accepted about
\cxrHuntAccepted counter-examples, counted per class, over \cxrHuntClasses
classes. Against the sample LLM labels, the final patterns reach
a macro recall of \cxrRegexMacroRecall and a macro precision of
\cxrRegexMacroPrecision over the \cxrRegexClassesScored classes with patterns
(\textit{no finding} has none). The sample is
the one the patterns were developed on, so both figures are optimistic for
unseen reports; on the other hand, part of the remaining misses are LLM labels
that contradict the definitions. A report-class pair without a candidate is coded
\textit{no pattern match}.

\mysection{Stage 2: presence.}
For each candidate, Gemini 2.5 Flash-Lite (an earlier model than the one of
Sec.~\ref{sec:suppl_pipelines}; the report labels came first) reads the report
and the class
definition, framed as a hypothesis, and answers definitely present, likely
present, unknown, likely absent, or definitely absent (the prompt's
Definitely True, Likely True, Unknown, Likely False, and Definitely False),
following the system prompt below. \textit{No finding} is decided last, from the other labels and
an LLM call when they do not settle it. Every report of MIMIC-CXR
(\cxrReportsMimic), CheXpert Plus (\cxrReportsChexpert), ReXGradient
(\cxrReportsRex), and IU X-ray (\cxrReportsIu) is labeled. CheXpert Plus lists
each exam's report once per image, with different de-identified dates, so the
labeler ran on its \cxrRowsChexpert image rows; the rows of one exam are merged,
keeping the strongest answer for each class (a present finding on any row
wins).

\mysection{Use in this work.}
In the annotation pipelines (Sec.~\ref{sec:suppl_pipelines}), the labels only
choose which studies are sent to the \fcrg annotation and how the \agrg samples
are drawn and queried; the \fcrg verdicts and targets come from the \fcrg
prompt reading the report itself. A pattern that misses a finding therefore
costs a candidate, not a wrong target. Outside the pipelines, the labels train
the classifier ensemble (Sec.~\ref{sec:suppl_fcrg_eval}), set the prevalence
tiers of the \fcrg evaluation (Sec.~\ref{sec:suppl_eval}), and are the
references of the agent study (Sec.~\ref{sec:suppl_agent}). In these three
uses a missed candidate does become a false negative, so the ensemble's
training labels and the agent study's references under-count findings the
patterns miss.

\begin{small}\noindent\textbf{Stage-2 system prompt.}\end{small}
\begin{lstlisting}[style=promptstyle]
You are an expert radiologist performing Clinical Concept Extraction to generate image-classifier labels. Your task is to determine whether the finding in the <hypothesis> is visually present on the chest X-ray based *only* on the <report>.

Core Principle: Base the label on explicit statements or direct radiographic entailment (e.g., “consolidation” visually entails “opacity”). Do *not* rely on broad clinical associations (e.g., “pulmonary edema” does *not* necessarily entail “vascular congestion”). Clinical history, symptoms, and examination indications alone do not establish a visual finding.

Classify the hypothesis into exactly one of the following:

* Definitely True: Explicitly stated as present, or an unavoidable visual component or parent category of a stated finding (e.g., “left lower lobe consolidation” → “opacity”). Findings described as improving or resolving are still present unless complete resolution is stated.
* Likely True: The hypothesized finding is described with hedging language indicating suspicion or uncertainty, such as “suggestive of,” “concerning for,” “possible,” “consistent with,” or “cannot exclude.” The hedge must apply to the hypothesis itself; uncertainty about the cause of an explicitly observed finding does not make that observed finding uncertain.
* Unknown: There is insufficient information to infer presence or absence. Use when the finding is not mentioned, appears only in clinical history (e.g., “History: CHF”), or cannot be strictly and unavoidably deduced from a stated finding. A bare “cannot exclude” without a supporting radiographic abnormality may also be Unknown.
* Likely False: The report explicitly considers the hypothesized finding improbable, using language such as “less likely,” “unlikely,” or “doubtful.” Do not use this label merely because a present finding is improving or resolving.
* Definitely False: Explicitly negated (e.g., “no pneumothorax”), stated to have resolved completely, or incompatible with stated normal radiographic anatomy (e.g., “clear lungs” → radiographically visible pneumonia is Definitely False).

Output Format:

Provide your response as a valid JSON object:

```json
{
  "relevant_quote": "Short quote from the report supporting the label. Summarize if the quote is too long.",
  "reasoning": "Concise, step-by-step analysis.",
  "uses_hedging_language": "yes if hedging applies to the hypothesized finding; otherwise no",
  "label": "<definitely true | likely true | unknown | likely false | definitely false>"
}
```
\end{lstlisting}

\begin{small}\noindent\textbf{Example class definition (pleural effusion).}\end{small}
\begin{lstlisting}[style=promptstyle,breakindent=0pt]
According to the report, the current CXR image(s) show abnormal fluid within the pleural space. Presence is supported by an explicit pleural effusion, pleural fluid, or hydrothorax of any size, laterality, or configuration, as well as hemothorax, empyema or pyothorax, chylothorax, and the fluid component of a current hydropneumothorax. Fissural or interlobar effusion and a pleural pseudotumor, phantom tumor, or vanishing tumor support presence when explicitly attributed to loculated fissural pleural fluid. A meniscus sign or costophrenic-angle blunting or obscuration supports presence only when attributed to pleural fluid. Do not infer an effusion from pleural thickening, plaques, scarring, fibrosis, an elevated hemidiaphragm, consolidation, atelectasis, pulmonary edema, pericardial effusion, or ascites without evidence of pleural fluid. Findings described only in clinical history or only on a prior examination do not establish this finding on the current CXR. Apply the general instructions for hedging, negation, temporality, and current-versus-prior findings.
\end{lstlisting}

\begin{small}\noindent\textbf{Example regular expression (pleural effusion).}
\cxrRegexExampleExcerptLines of the \cxrRegexExampleLines lines of the file,
without comments; [...] marks omitted lines. A match starts at a clause
boundary, scans forward over words that do not negate or hedge, and ends on an
effusion term; the omitted parts add exceptions to the scan, more phrasings
(e.g., meniscus or costophrenic-angle blunting attributed to fluid), and
checks after the match for resolved or absent effusions.\end{small}
\begin{lstlisting}[style=promptstyle,breakindent=0pt,breakatwhitespace=false,
  postbreak=\mbox{\textcolor{gray}{$\hookrightarrow$}\space}]
(?:
    (?:^|[.!;:\n]|\b(?:although|however|but)\s+|\?(?!\s*recurrent\b))
    (?:
        [...]
        (?:
            (?!\b(?:
                no|not|without|nor|neither|
                free\s+of|clear(?:ing)?\s+of|negative\s+for|lack\s+of|
                absent|absence\s+of|denies|denied|
                ruled?\s+out|rule\s+out|
                resolution\s+of|resolved|resolving|resorption\s+of|
                removal\s+of|removed|
                exclud(?:e|es|ed|ing)|
                history\s+of|h/?o|hx\b|
                clinical\s+history|indication|
                eval(?:uate|uation)?(?:\s+for)?|assess(?:ment)?\s+for|
                r/?o\b|question(?:able)?|suspected|suspect\b|
                concern(?:s)?\s+(?:for|of)|
                doubt|doubtful|
                rather\s+than|
                years?[\s\-]?old
            )\b)
            [^.!?;:\n]
        )
    ){0,240}
    (?<!\?)(?<!\?\s)(?<!history:\s)(?<!hx:\s)(?<!insertion\sfor\s)(?<!tube\sfor\s)
    (?:
        (?<!\bpericardial\s)(?<!\bpericarical\s)
        \b(?:pl(?:e)?ural|plrural|pleaural)\s+ef+u(?:s{1,2}ion\w*|ion)
        |
        \b(?:pl(?:e)?ural|plrural|pleaural)\s+fluid\b
        |
        [...]
        \b(?:hydrothora(?:x|ces)|hem(?:o|a)?thorax|haemothorax|empyema|pyothorax|chylothorax)\b
        [...]
    )
    (?!\s*\?)
    [...]
)
\end{lstlisting}

\section{Annotation pipelines}
\label{sec:suppl_pipelines}

The \fcrg and \agrg pipelines read the original report of each study with
\fcrgPromptModel~\cite{gemini35flashlite}, through its batch API at
temperature 0 and at most 2,048 output tokens (\fcrg with reasoning effort low,
\agrg with minimal effort), and keep only what the report states about the
current radiographs. Counts per dataset are in
Table~\ref{tab:dataset_provenance}.

\mysection{AGRG: studies.}
Every study with a frontal or lateral view enters the \agrg task files with
boxes for Locate. Descriptions come from a subset. Every IU X-ray study with a
report and a frontal view is annotated.
For MIMIC-CXR, a first sample is drawn round-robin over bins, one per finding
present in the report labels plus one for reports with no finding, among studies
with a frontal Chest ImaGenome scene graph and a non-empty report; a second
sample is drawn the same way over bins of locations the report mentions, so rare
structures are covered. CheXpert Plus and ReXGradient have no scene graphs: a
study needs a non-empty report and a frontal view, and is drawn by the same
two-step scheme over bins of findings and of the locations their reports
mention; the CheXpert Plus validation set is annotated in full. In total,
\agrgDescTrain of the \agrgExamsTrain training exams, \agrgDescVal validation
exams, and \agrgDescTest test exams carry descriptions.

\begin{figure*}[t]
\centering
\includegraphics[width=\textwidth]{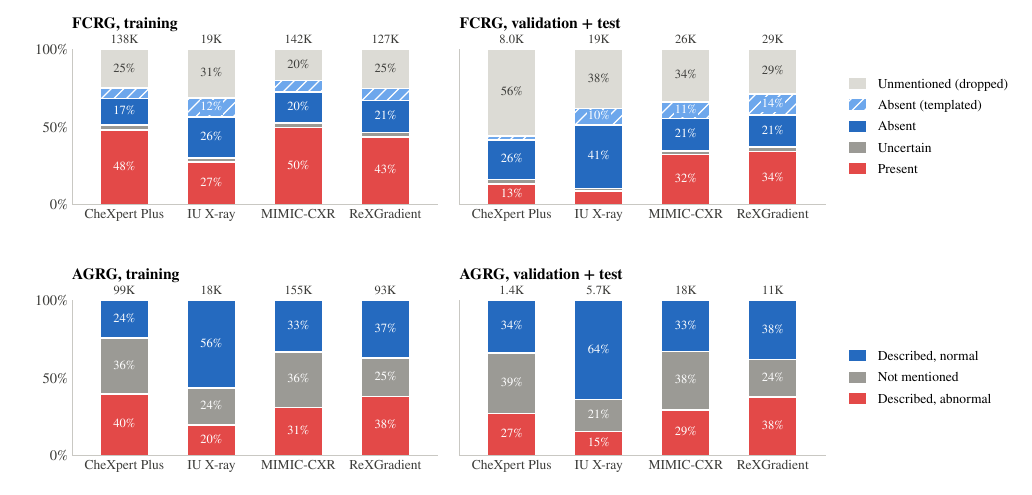}
\caption{\textbf{Annotation labels per dataset}, as shares of the number above
each bar. Left: training; right: validation and test together (CheXpert Plus
has only its validation set). \textit{Top,} \fcrg (one study and finding each):
the examples kept, present (definitely or likely), uncertain, absent, and templated
absences, and on top the \fcrgPromptModel answers that were
\textit{unmentioned}, which are dropped from the task. \textit{Bottom,} \agrg
\fcrgPromptModel requests (one study and location each): the location is described
with an abnormality, described as normal, or not mentioned (with the few
comparison-only answers).}
\label{fig:annotation_distribution}
\end{figure*}

\mysection{AGRG: locations per study.}
On MIMIC-CXR, each study is queried for a fixed core of nine locations (both
lungs, both costophrenic angles, the spine, both clavicles, the mediastinum, and
the cardiac silhouette); for twelve further regions (both hila, both
hemidiaphragms, the trachea, the carina, the superior vena cava, the upper
mediastinum, the aorta, the right atrium, the abdomen, and the cavoatrial
junction) when the study's Chest ImaGenome scene graph links report text to
them; and for seven locations the report mentions (the ribs, breasts, chest
wall, neck, shoulders, axillae, and the aorta, which is thus queried when either
condition holds, but only once): \agrgOursDescribeMimic location names in all. A location counts as mentioned when
its own regular expression matches the report, when a related report label
(Sec.~\ref{sec:suppl_cxr79}) has an explicit code, or when the scene graph
links report text to it without a box. The expressions, one per location, were
written by an LLM coding agent and checked on random samples of reports from
each dataset. For example, the aorta's regular expression matches ``aorta'', ``aortic'' (but not
``aortic valve'' or ``aortic stenosis''), ``aortopulmonary window'' or ``AP
window'', ``aortic knob'', and ``the arch'', and the aorta also counts as
mentioned when aortic calcification, tortuosity, or enlargement is coded. On
the other datasets, a fixed set of locations is always
queried, plus the mentioned locations. One request covers one report and one
location; only answers with status \textit{described} and a non-empty
description are kept.

\mysection{AGRG: prompt version.}
The prompt below is the final version. The MIMIC-CXR training sample was first
annotated with an earlier version that differs in five clarifications: general
statements about the bones (\eg, ``bony structures are intact'') apply to the
spine, both clavicles, and the ribs; a sentence that places a device relative
to the location describes the location; the final report takes precedence over
a wet read; surgical removal or alteration of a structure is an abnormality;
and a tortuous, dilated, or calcified structure stays abnormal when the same
sentence calls its size normal.
After the revision, we annotated again with the final version the pairs it
targets (the spine, clavicles, and ribs, and the aorta, which the earlier pass
had queried as the aortic arch), annotated new locations and a second sample of
studies, and annotated the validation and test samples. Every other dataset and
split uses the final version only. The remaining \agrgEarlierPromptShare of
MIMIC-CXR training descriptions come from the first pass.
On the \agrgRedoPairs spine, clavicle, and rib pairs annotated by both
versions, the pairs most affected by the revision, the two versions agree on
whether the location is described in \agrgRedoStatusAgree of cases, and on the
abnormality flag in \agrgRedoAbnormalAgree of the pairs both describe. The
disagreements go both ways and mostly concern general statements about the
bones: the final version describes \agrgRedoGained locations the earlier one
left out (\eg, the spine from ``no acute osseous abnormalities''), and leaves
out \agrgRedoDropped that the earlier one described (\eg, the bones of a report
that calls them diffusely demineralized, or fractures named only in the
indication); these keep the earlier description in training. One example of
each follows the prompt.

\begin{figure*}[t]
\centering
\input{figures/annotation_example}
\caption{\textbf{One report through both annotation prompts.} Left: an IU X-ray
report. Right: the request \fcrgPromptModel receives for one \fcrg finding and
one \agrg location, and the JSON object it returns. Only the system prompt
(printed below) and the report (left) are replaced by placeholders. The \fcrg
\texttt{image\_reasoning} and the \agrg \texttt{description} become training
targets. The report is the one whose length is closest to the 90th percentile
of IU X-ray report lengths among those with a present \fcrg answer and an
abnormal \agrg description; its first such finding and location are shown.}
\label{fig:annotation_example}
\end{figure*}

\mysection{FCRG: studies and findings.}
Report labels give each study and finding a code: definitely or likely present,
likely or definitely absent, unknown, or no pattern match
(Sec.~\ref{sec:suppl_cxr79}). For every finding, dataset, and split, positives
are studies coded definitely present, then likely present; negatives are studies
whose report matches a negation pattern for the finding (and that are not coded
present), then studies coded
definitely absent, then likely absent, then any other study not coded present.
Within each group, studies with more findings and longer reports come first, and
ties keep file order, so the draw has no random component. Training takes up to \fcrgTrainPos positives and
\fcrgTrainNeg negatives per finding and dataset (\fcrgIuPos and \fcrgIuNeg for
IU X-ray), and validation and test \fcrgEvalPos and \fcrgEvalNeg. Studies need a non-empty report and a frontal or
lateral view. The training split adds a second batch of up to \fcrgExtraNeg
negatives per finding for MIMIC-CXR, CheXpert Plus, and ReXGradient, drawn in
the same order from the studies not drawn yet.

\mysection{FCRG: from answers to examples.}
\fcrgPromptModel returns an analysis, the report evidence, an image-based
description ending in \textit{therefore} and a verdict, and the verdict itself.
We drop answers whose verdict is \textit{unmentioned}
(\fcrgUnmentionedShareTrain of training answers) and answers whose
description does not end in its own verdict. For \fcrgTemplateFindings findings
that radiologists rarely negate (e.g., scoliosis, aortic calcification, Kerley
lines), we add templated absences until each finding has \fcrgAbsentTarget
absent examples per training dataset (\fcrgAbsentTargetIu for IU X-ray) and
\fcrgEvalNeg per validation and test dataset. A templated absence consists of
one to three fixed observation phrases; it is used when patterns find a normal
statement about the finding's region in the report, nothing in the report
mentions, hedges, or limits the finding, and the report labels give the study
at most two present findings.

\mysection{Label distribution.}
Fig.~\ref{fig:annotation_distribution} shows the labels per dataset. Present
is the largest \fcrg training label except in IU X-ray, where absent and
templated-absent rows together outnumber it: training draws more positives than
negatives per finding (up to \fcrgTrainPos against \fcrgTrainNeg, plus the
second batch of \fcrgExtraNeg), and most \textit{unmentioned}
answers, which are dropped, come from the last negative tier, studies whose
labels say nothing about the finding. Validation and test draw as many
negatives as positives, so more answers are unmentioned, and absent rows
dominate where positives are scarce (IU X-ray, whose reports are
mostly normal, and the small CheXpert Plus validation set). The \agrg
\fcrgPromptModel requests (one study and location each;
Fig.~\ref{fig:annotation_distribution}, bottom) end as described
abnormal, described normal, or not mentioned, each outcome between about a
quarter and two fifths of them, except in IU X-ray, where most described
locations are normal.

\mysection{Prompts.}
The two system prompts follow. Each request sends the system prompt and a user
message with the report and the location, or the finding with its definition
and, when it has them, its parent classes and subtypes. Fig.~\ref{fig:annotation_example} shows one report with both
requests and the answers, exactly as sent and returned.

\begin{small}\noindent\textbf{AGRG description prompt.}\end{small}
\begin{lstlisting}[style=promptstyle]
You will be given one chest X-ray report, in its original wording, plus one anatomical location. Describe only that location, as it appears on the current study.

Return one JSON object and nothing else:

{"reasoning": "<one paragraph>", "description": "<current-study text or null>", "status": "described | not_mentioned | comparison_only", "mentions_abnormalities": "yes | no", "mentions_devices": "yes | no"}

reasoning: Begin your reasoning by identifying and naming anatomical regions in close proximity to the specified location. Then, briefly summarize the report as a sequence of findings/observations. Lastly, identify all findings relevant to the specified location. A finding or observation is relevant if it meets any of the following criteria: (1) it explicitly describes the specified anatomical location; (2) it explicitly describes a region anatomically very close to the specified location, where the description is highly likely to also apply to the specified location; (3) it makes a general description from which it logically and with absolute certainty follows that the description applies to the specified location as a specific instance (e.g., "both lungs are clear" implies "the right lung is clear"; "no bone abnormalities", "bony structures are intact", and "no acute bony injuries" imply the spine, both clavicles, and the ribs have no bone abnormality); or (4) it describes devices, tubes, or other objects traversing or situated within the specified anatomical location. A sentence that places a device relative to this location, such as "the tube ends above the clavicles", describes this location: keep that sentence and set mentions_devices to yes. Present your reasoning as a single, continuous paragraph, strictly avoiding newlines and special characters.

description: The current appearance of this location, in the present tense, written the way a radiology report would. Keep every relevant detail the report gives for this location: size, degree, side, where it sits inside the location, hedges, and devices or lines that pass through it. Do not shorten a detailed description to a single summary sentence. Also write every certain inference from the reasoning into the description. "There is no pleural effusion" describes each costophrenic angle: "No pleural effusion." "No focal consolidation" describes each lung. A finding the report limits to the other side does not transfer: blunting of the left costophrenic sulcus does not describe the right costophrenic angle. When status is described, description is a non-empty string. When status is not_mentioned or comparison_only, description is null.

status: described when the report states this location, or a general statement applies to it with certainty under reasoning criterion (3). described also covers a device sentence that uses this location as a landmark, such as "the tube ends above the clavicles". not_mentioned only when no statement, specific or general, applies to this location. comparison_only when the report only says that something changed, improved, or is stable, and never names the current finding.

mentions_abnormalities: yes or no. yes when the description affirms a pathological finding, including a hedged one such as "possible" or "cannot exclude". no when the location is normal, explicitly clear, or not described. A device by itself is not an abnormality. Surgical removal or alteration of a structure, such as a rib resection or a lobectomy, is an abnormality.

mentions_devices: yes or no. yes when a device, tube, line, or other foreign object traverses or sits in this location. no otherwise. This is independent of mentions_abnormalities.

Comparisons:
- Keep the current finding and drop the change. "The pneumothorax has decreased" becomes a current pneumothorax, without "decreased" or "new".
- "Persistent mild edema" keeps the mild edema.
- When the sentence only says that something changed, improved, or is stable, and it never names the current finding, set status to comparison_only and description to null. Do not guess the current severity.
- Drop any clause that points at another exam: a prior radiograph, a CT, an MR, or an ultrasound. "Left upper lobe calcified nodule, better appreciated on CT" keeps the nodule and drops the CT. "Unchanged from the prior" keeps the current finding and drops the other study.
- When the report says a finding belongs to another study and not to this radiograph, do not import it. "CT showed a small pneumothorax, not seen on this radiograph" becomes "No pneumothorax." If the sentence only says "see the chest CT" and gives no appearance on this film, set status to not_mentioned and description to null.
- Do not upgrade "possible", "cannot exclude", or "upper limits of normal" into a definite finding. Those stay hedged in the description. A structure that is tortuous, dilated, or calcified is still abnormal when the same sentence says "normal size" or "upper limits of normal."

When the report has a wet read and a final report, describe the final report. A finding that appears only in the wet read is not mentioned.

Write the description from the full report you were given.
\end{lstlisting}

\begin{small}\noindent\textbf{AGRG prompt versions: two disagreements.}\end{small}
For each direction, the pair with the shortest report among the
\agrgRedoGained and the \agrgRedoDropped (prompt version, above), with both
versions' full outputs. Described by the final version only:
\begin{lstlisting}[style=promptstyle]
Report:
FINAL REPORT
 INDICATION:   ___F with AMS s/p fall  // infiltrate, bleed or fracture?
 
 TECHNIQUE:  PA and lateral views of the chest.
 
 COMPARISON:  ___.
 
 FINDINGS: 
 
 The lungs are clear.  The cardiomediastinal silhouette is within normal
 limits.  No acute osseous abnormalities.  Degenerative changes are seen at the
 shoulders.
 
 IMPRESSION: 
 
 No acute cardiopulmonary process.

Anatomical location: spine

Earlier prompt, output:
{"reasoning": "The specified anatomical location is the spine. Neighboring anatomical regions include the lungs, cardiomediastinal silhouette, osseous structures, and shoulders. The report provides findings indicating that the lungs are clear, the cardiomediastinal silhouette is within normal limits, there are no acute osseous abnormalities, and degenerative changes are seen at the shoulders. The impression states there is no acute cardiopulmonary process. While the report mentions no acute osseous abnormalities (which logically includes the bones of the thorax, such as the ribs, clavicles, and parts of the visualized spine) and degenerative changes at the shoulders, it does not explicitly describe the spine itself, nor does a general statement necessarily apply to the spine with absolute certainty as a specific instance in this context (as osseous abnormalities often refer to ribs or fracture checks in trauma indications, and spine evaluation on a PA/lateral chest is limited). Therefore, the spine is not mentioned in the report.", "description": null, "status": "not_mentioned", "mentions_abnormalities": "no", "mentions_devices": "no"}

Final prompt, output:
{"reasoning": "In close proximity to the spine are the ribs, clavicles, scapulae, and shoulders. The report begins with an indication for altered mental status and a fall, followed by a technique describing PA and lateral views of the chest. The findings state that the lungs are clear, the cardiomediastinal silhouette is within normal limits, there are no acute osseous abnormalities, and degenerative changes are seen at the shoulders. The impression concludes there is no acute cardiopulmonary process. The finding 'No acute osseous abnormalities' serves as a general statement from which it logically and with absolute certainty follows that the spine has no acute osseous abnormality, as the spine is a primary bony structure of the chest imaged on these views. Therefore, this finding is relevant to the spine under reasoning criterion 3.", "description": "No acute osseous abnormalities.", "status": "described", "mentions_abnormalities": "no", "mentions_devices": "no"}
\end{lstlisting}
Described by the earlier version only:
\begin{lstlisting}[style=promptstyle]
Report:
FINAL REPORT
 REASON FOR EXAMINATION:  Desaturating in a patient with multiple rib fractures
 bilaterally.
 
 AP and lateral radiograph of the chest was reviewed in comparison to ___.
 
 Bilateral pleural effusions and bibasal atelectasis are noted, not
 substantially changed since the prior study.  There is no pneumothorax.  No
 evidence of pulmonary edema is present.

Anatomical location: ribs

Earlier prompt, output:
{"reasoning": "The anatomical location in question is the ribs. In close proximity are the lungs, pleural spaces, and soft tissues of the chest wall. The report begins by noting the reason for examination as desaturating in a patient with multiple rib fractures bilaterally, mentions comparison to a prior study, describes bilateral pleural effusions and bibasal atelectasis without substantial change, states there is no pneumothorax, and notes no evidence of pulmonary edema. The finding directly relevant to the ribs is the indication of multiple rib fractures bilaterally.", "description": "Multiple rib fractures bilaterally.", "status": "described", "mentions_abnormalities": "yes", "mentions_devices": "no"}

Final prompt, output:
{"reasoning": "The anatomical location of interest is the ribs. The report mentions reasons for examination involving multiple bilateral rib fractures. The findings include bilateral pleural effusions, bibasal atelectasis, no pneumothorax, and no evidence of pulmonary edema. There are no direct descriptions of the ribs in the body of the report, only in the indication for examination. Therefore, the ribs are not directly described as having acute abnormalities or being intact in the findings section, and the indication alone does not provide a definitive current finding for the description of the location.", "description": null, "status": "not_mentioned", "mentions_abnormalities": "no", "mentions_devices": "no"}
\end{lstlisting}

\begin{small}\noindent\textbf{FCRG prompt.}\end{small}
Its \texttt{image\_reasoning} field is the answer that \ours is trained to give
and, on the test sets, the reference answer: the description, then
``therefore'' and the verdict.
\begin{lstlisting}[style=promptstyle]
You will be given one chest X-ray report, in its original wording, and one finding from a chest X-ray ontology. Write the text a model should produce from the current radiographs alone when asked about that finding.

Return one JSON object and nothing else. Keys, in this order:

{"analysis": "<one paragraph>", "report_evidence": "<one paragraph or null>", "image_reasoning": "<one paragraph or null>", "verdict": "definitely_present | likely_present | uncertain | likely_absent | definitely_absent | unmentioned"}

analysis: Your own reading of the report, without quoting these instructions. Say which statements bear on this finding, apply the definition, and note hedges, qualified negations, comparisons, indications, or other exams. A subtype of this finding is evidence for it, and a negated finding also negates its subtypes. A parent class alone does not confirm this finding, and a negated subtype does not negate this finding.

report_evidence: Everything the report says about this finding, quoted or closely paraphrased. When the verdict rests on coverage (below), quote the covering statements. Null only when unmentioned.

image_reasoning: Present-tense observations a reader of this study's current images would write, ending with "therefore" and a short conclusion that names the finding and the verdict. Include location, side, size, severity, pattern, and associated signs. Keep hedges, alternatives, and a differential ("consistent with collapse and/or consolidation; the differential includes pneumonia"). Keep partial negations partial ("no large effusion"). For an absence by coverage, write the covering statements as observations: "The heart is normal, the lungs are clear, and the bones are intact, therefore a support device is definitely absent." Describe only the current film, as it is now: "the edema has resolved" becomes "there is no edema", "improved edema" becomes "there is edema", "seen on CT but not on this study" becomes "is not visualized", "nodules seen on a prior CT" becomes "there are small nodules". Leave out the indication, history, other exams, and change over time. Never say where an observation came from. Before returning, remove from it every one of these words: report, radiograph, CT, tomography, ultrasound, MRI, described, describes, mention, mentioned, mentions, noted, prior, previous, previously, resolved, resolving, improved, unchanged, stable, continued, interval, new, since. Words such as increased or prominent are fine when they compare this film with normal ("increased retrocardiac density"). The definition is not an observation. When the verdict is unmentioned, report_evidence and image_reasoning are null; never write a sentence explaining the omission.

Examples of image_reasoning:

- definitely_present: There is a moderate layering right pleural effusion, therefore a pleural effusion is definitely present.
- likely_present: At the right lung apex there is a focal ovoid lucency measuring about 1.3 cm, which could indicate cavitation, therefore a pulmonary cavity is likely present.
- uncertain: There is increased retrocardiac density with air bronchograms and obscuration of the left hemidiaphragm, consistent with left lower lobe collapse and/or consolidation, and the differential includes a pneumonic consolidation, therefore pneumonia is uncertain.
- likely_absent: No convincing acute bony findings are seen, therefore a fracture is likely absent.
- definitely_absent: The lungs are clear, with no focal consolidation, and there is no acute intrathoracic process, therefore pneumonia is definitely absent.
- unmentioned: null

verdict:
- definitely_present: the report affirms the finding without a hedge.
- likely_present: the report favors this finding with a hedge ("likely", "probable", "possible", "suggestive of", "may represent", "most likely represents") and names no competing possibility. On a frontal film the lung bases overlie the liver dome, so a calcified nodule projecting over the liver that most likely represents a granuloma is a likely present calcified pulmonary granuloma.
- uncertain: the wording is borderline, only partly addresses the finding, says "cannot exclude", or lists this finding as one of several possibilities ("atelectasis or pneumonia", "effusion versus thickening"). "Upper limits of normal" is uncertain. A negation limited by "new", "large", or "gross" ("no new opacity", "no large effusion") is uncertain for the finding it limits, not likely_absent: "no new pulmonary opacity" gives "Consolidation is not excluded, therefore consolidation is uncertain."
- likely_absent: the report leans against the finding without a full negation ("unlikely", "no convincing", "not clearly seen", "not evident").
- definitely_absent: the report negates the finding, or a statement covers it (Coverage, below). "No acute cardiopulmonary findings" covers atelectasis.
- unmentioned: the report neither names the finding nor covers it. A mention only in the history or the indication does not describe the film. A statement that the finding is not seen on the current images is absence, not unmentioned.

Coverage. Radiologists name what they see in a region they describe, so silence inside a described region is evidence of absence. "The lungs are clear" or "no acute cardiopulmonary process, findings, or disease" makes pneumonia, consolidation, atelectasis, a pleural effusion, and a pneumothorax absent. Each of these is definitely absent, never unmentioned, when the report describes the anatomy after the colon and does not name the finding:
- any device, line, tube, implant (breast implants included), prosthesis, wires, or surgical hardware: any of the heart, lungs, mediastinum, bones, chest, or abdomen, even in an abnormal study. A report that lists some devices lists all of them, so an unlisted device is absent; a device removed with none remaining is absent.
- scoliosis: bones intact, normal, or unremarkable ("no acute osseous abnormality" does not cover alignment).
- an azygos lobe: the lungs or the mediastinum.
- any hernia, hiatal included: the chest, the mediastinum, or the diaphragm. "Cannot exclude" a hernia is not absence.
- a pleural nodule, mass, or thickening: the pleura, or for a nodule or mass, a statement that no nodule, mass, or focal opacity is seen. "No pleural effusion" alone covers neither.
- hilar enlargement: the hila or the mediastinum.
Any other finding a radiologist would report if seen (a cavity, cyst, bulla, mass, nodule, scarring, fibrosis, interstitial pattern, bronchiectasis, vascular congestion, low lung volumes, a fracture, tracheal deviation, an enlarged pulmonary artery or aorta, which a normal cardiomediastinal silhouette covers) is likely absent when the report describes its region (lungs, heart and mediastinum, bones), even with other abnormalities, and nothing raises suspicion for it: "The heart is normal, the lungs are clear, and the bones are intact, therefore a pulmonary cavity is likely absent." It is unmentioned when its region is not described.
Mild degenerative change of the spine, aortic calcification or tortuosity, a calcified granuloma, and osteopenia are often left out even when present: they are absent only when that structure itself is described ("the spine aligns normally without significant degenerative disease", "thoracic aorta unremarkable", "bones normal"), otherwise unmentioned.

Rules:
- Indication, history, and the clinical question are context, not evidence. Follow the final report over a wet read, and the impression over the findings when they disagree.
- Never invent a negation. Write "there is no" plus a finding only when the report negates it or coverage applies. Edema, atelectasis, effusion, or "no new lung abnormalities" without the word pneumonia does not make pneumonia absent.
- A pneumothorax and a pleural effusion on the same side are a hydropneumothorax, present without the words "air-fluid level".
\end{lstlisting}

\section{\agrg compared with CURE}
\label{sec:suppl_agrg_cure}

CURE~\cite{messina2026cure} trained \agrg on Chest ImaGenome~\cite{chestImagenome},
which covers MIMIC-CXR frontals only. \ours keeps the task and changes its data.
Table~\ref{tab:agrg_vs_cure} lists what stays and what changes, and
Table~\ref{tab:agrg_locations} the location names.

\begin{table}[h]
\centering
\scriptsize
\caption{\textbf{\agrg in CURE and in \ours.} Location counts are for
Locate / Describe / Locate and describe.}
\label{tab:agrg_vs_cure}
\begin{tabularx}{\linewidth}{@{}>{\raggedright\arraybackslash}p{1.45cm}
  >{\raggedright\arraybackslash}X >{\raggedright\arraybackslash}X@{}}
\toprule
 & CURE & \ours \\
\midrule
Subtasks & Locate, Describe, Locate and describe & unchanged \\
Prompts, answers & one template per subtask; boxes as \texttt{[cx,cy,w,h]} & unchanged, except that boxes are tagged with their image's position and view (\texttt{A:frontal}), also when only one image is given \\
Subtask shares & equal & unchanged \\
\midrule
Datasets & MIMIC-CXR & MIMIC-CXR, CheXpert Plus, ReXGradient, IU X-ray \\
Images & one frontal & one or two images, frontal or lateral; Describe needs a frontal \\
Boxes & Chest ImaGenome & Chest ImaGenome on MIMIC-CXR frontals; FleXray~\cite{butoi2026flexray} on every other image and for structures Chest ImaGenome does not box \\
Descriptions & Chest ImaGenome report snippets; LLM-written only for a test subset & LLM-written for every split, about the current study only (Sec.~\ref{sec:suppl_pipelines}) \\
Locations & \agrgCureLocate{} / \agrgCureDescribe{} / \agrgCureLocDesc & \agrgOursLocate{} / \agrgOursDescribe{} / \agrgOursLocDesc \\
Curriculum & location within each subtask & location and dataset within each subtask; normal and abnormal strata (Sec.~\ref{sec:curriculum}) \\
\bottomrule
\end{tabularx}
\end{table}

\begin{table*}[t]
\centering
\scriptsize
\caption{\textbf{\agrg locations per subtask and dataset} (training split; validation
and test use the same names). The three datasets in the right column share one
set. MIMIC-CXR has more locations because it merges two sources: Chest
ImaGenome, which boxes its regions on frontals and names finer, sided regions
in its scene graphs, and FleXray, which boxes the structures in the right column on every other
image and, on MIMIC-CXR frontals, those Chest ImaGenome does not box. For Locate, the right column is a subset of MIMIC-CXR's
names, and the extra MIMIC-CXR names are Chest ImaGenome regions (plus the whole
aorta). For Describe and Locate and describe, MIMIC-CXR keeps the sided regions
(\eg, left/right lung) where the other datasets use unsided ones (\eg, lungs).
Counts in parentheses; ``each'' marks structures that are also queried one by one.}
\label{tab:agrg_locations}
\begin{tabularx}{\linewidth}{@{}>{\raggedright\arraybackslash}p{1.5cm} >{\raggedright\arraybackslash}X >{\raggedright\arraybackslash}X@{}}
\toprule
Subtask & MIMIC-CXR & CheXpert Plus, ReXGradient, IU X-ray \\
\midrule
Locate & (76) abdomen, aorta, aortic arch, left/right apical zone, right atrium, cardiac silhouette, left/right cardiac silhouette, left/right cardiophrenic angle, carina, cavoatrial junction, left/right clavicle, clavicles, left/right costophrenic angle, descending aorta, left/right hemidiaphragm, left/right hilar structures, humeri, liver, left/right lower lung zone, left/right lung, lungs, mediastinum, left/right mid lung zone, ribs 1--12 (each), ribs, scapulae, spine, spleen, sternum, SVC, trachea, left/right upper abdomen, upper abdomen, left/right upper lung zone, upper mediastinum, vertebrae C3--L1 (each, 18) & (41) cardiac silhouette, clavicles, humeri, liver, lungs, ribs 1--12 (each), ribs, scapulae, spine, spleen, sternum, upper abdomen, vertebrae C3--L1 (each, 18) \\
\addlinespace
Describe & (27) abdomen, aorta, right atrium, axillae, breasts, cardiac silhouette, carina, cavoatrial junction, chest wall, left/right clavicle, left/right costophrenic angle, left/right hemidiaphragm, left/right hilar structures, left/right lung, mediastinum, neck, ribs, shoulders, spine, SVC, trachea, upper mediastinum & (16) aorta, cardiac silhouette, chest wall, clavicles, diaphragm, hila, lungs, mediastinum, neck, pleural space, ribs, shoulders, spine, sternum, trachea, upper abdomen \\
\addlinespace
Locate and describe & (22) abdomen, aorta, right atrium, cardiac silhouette, carina, cavoatrial junction, left/right clavicle, left/right costophrenic angle, left/right hemidiaphragm, left/right hilar structures, left/right lung, mediastinum, ribs, spine, SVC, trachea, upper mediastinum & (7) cardiac silhouette, clavicles, lungs, ribs, spine, sternum, upper abdomen \\
\bottomrule
\end{tabularx}

\end{table*}

\mysection{Locate: more structures.}
Every one of CURE's \agrgCureLocate Chest ImaGenome names is kept on MIMIC-CXR
frontals. We add \agrgNewLocate names. Three are unions of Chest ImaGenome
boxes: the whole aorta (aortic arch and descending aorta), and the lungs and
clavicles (left and right). The other 37 are FleXray structures that Chest
ImaGenome does not box: the sternum, upper abdomen, liver, spleen, scapulae,
and humeri, the ribs together and one by one (1--12), and each vertebra from
C3 to L1. On MIMIC-CXR frontals FleXray supplies only these, minus the upper
abdomen: frontals have Chest ImaGenome's abdomen and left and right upper
abdomen instead, so FleXray's upper abdomen is used on MIMIC-CXR laterals only.
MIMIC-CXR laterals and every image of the other datasets use all
\agrgOursLocateOther FleXray names, including its own lungs, clavicles,
cardiac silhouette and spine. About \agrgNoSgTrain of MIMIC-CXR training
frontals (\agrgNoSgTest of test frontals) have no Chest ImaGenome scene graph
and get only the FleXray structures that Chest ImaGenome does not box.

\mysection{Describe: fewer, broader regions.}
Reports seldom refer to lung subregions such as the mid lung zone; they speak
of the left lung, the right lung, or both. Since an LLM writes each
description with one request per report and location, broader regions also
mean fewer requests. On MIMIC-CXR (\agrgOursDescribeMimic names), the
\agrgLungZones lung zones therefore fold into the left and right lung, the
aortic arch becomes the whole aorta, and left and right breast, shoulder, and
chest wall become one region each. The arms are dropped: Chest ImaGenome
attaches report text to an arm in only \agrgCigArmShare of frontal images, often
about a line inserted through the arm or about the shoulder. We add the
axillae, which, unlike the arms, lie within the radiograph, and the ribs.
The other datasets have no scene graph and use \agrgOursDescribeOther names:
\agrgDescribeShared shared with MIMIC-CXR, the lungs, hila, diaphragm and
clavicles where MIMIC-CXR names each side, and the pleural space, sternum and
upper abdomen, which MIMIC-CXR does not describe. The remaining
\agrgDescribeOnlyMimic MIMIC-CXR names (\eg, the costophrenic angles, carina,
SVC and axillae) have no counterpart there. MIMIC-CXR's abdomen and the other
datasets' upper abdomen both cover the area below the diaphragm, but take
their names, and their boxes for Locate and describe, from Chest ImaGenome and
FleXray respectively.

\mysection{Locate and describe.}
A location qualifies when it has both a description and a box:
\agrgOursLocDescMimic names on MIMIC-CXR, which are CURE's \agrgCureLocDesc
without the lung zones and the aortic arch, plus the aorta and the ribs, and
\agrgOursLocDescOther FleXray names on frontals of the other datasets.

\section{Annotation quality}
\label{sec:suppl_annotation}

\mysection{FCRG prompt checks.}
The FCRG annotation prompt was frozen only after three checks were acceptable.
The \emph{hard-case set} has \fcrgDevPairs{} hand-picked report-finding pairs from
\fcrgDevStudies{} studies, each tagged with one of \fcrgDevTags{} kinds of
difficult wording. The \emph{polarity set} tests whether the verdict lands on
the right side. It has \fcrgPolarityPairs{} report-finding pairs, two positives
and two negatives per finding (\fcrgPolarityShortFinding has a single
negative). A positive is a report that affirms the finding. A negative is a
report that rules it out, by negating it or by describing the structures it
involves without it (\eg, ``the lungs are clear'' for pneumonia). Candidates
come from the report labels (Sec.~\ref{sec:suppl_cxr79}): positives coded
definitely present, negatives drawn from the other codes. LLM coding agents
read each candidate's report and the finding's definition and kept the first
two that qualify on each side. A positive is right when the verdict is
definitely or likely present, a negative when it is definitely or likely
absent; uncertain and unmentioned count as misses. The \emph{format set} has
\fcrgFormatPairs{} pairs built to expose formatting failures. On the final
prompt, the verdict matches the expected one on \fcrgDevAgree{} of hard cases,
and the format set yields \fcrgFormatIssues{} rule violations, both a
likely-absent answer without report evidence. On the polarity set, positives
are right \fcrgPolarityPos{} of the time and negatives \fcrgPolarityNeg{}; only
\fcrgPolarityOpposite{} pair gets the opposite verdict, and \fcrgPolarityNegUnmentioned{} of the
\fcrgPolarityNegMisses{} misses on negatives answer \textit{unmentioned}, the
neutral label for a report that is silent about the finding.
Table~\ref{tab:fcrg_prompt_eval} breaks these down.

\begin{table}[t]
\centering
\caption{\textbf{FCRG prompt checks} on the final prompt. Hard cases: verdict agreement per tag and
per dataset. Tags name the difficulty, \eg, \textit{subtype as evidence}: the
report names only a subtype (hydropneumothorax for pneumothorax);
\textit{parent class does not confirm a child}: consolidation does not confirm
pneumonia; \textit{another exam named in the report}: a CT or prior study is
mentioned. Polarity: share of reviewed positives and negatives answered on the
right side.}
\label{tab:fcrg_prompt_eval}
\footnotesize
\begin{tabular}{l r r}
\toprule
Group & Agree & $n$ \\
\midrule
\multicolumn{3}{l}{\textit{Hard-case set, by tag}} \\
explicit negation & 97.4\% & 39 \\
detailed explicit positive & 93.8\% & 32 \\
implied normal & 86.7\% & 15 \\
hedge & 83.3\% & 12 \\
borderline wording & 88.9\% & 9 \\
qualified negation & 85.7\% & 7 \\
comparison-only wording & 100.0\% & 6 \\
indication-only mention & 100.0\% & 5 \\
not addressed & 100.0\% & 5 \\
subtype as evidence & 100.0\% & 5 \\
terse negative report & 100.0\% & 4 \\
another exam named in the report & 100.0\% & 3 \\
parent class does not confirm a child & 100.0\% & 2 \\
wet read that disagrees with the final report & 100.0\% & 1 \\
\midrule
\multicolumn{3}{l}{\textit{Hard-case set, by dataset}} \\
CheXpert Plus~\cite{chexpertplus} & 94.7\% & 38 \\
IU X-ray~\cite{iuxray} & 97.1\% & 35 \\
MIMIC-CXR~\cite{mimiccxr,johnson2019mimic} & 92.3\% & 39 \\
ReXGradient~\cite{rexgradient} & 90.9\% & 33 \\
\textbf{All} & \textbf{93.8\%} & 145 \\
\midrule
\multicolumn{3}{l}{\textit{Polarity set}} \\
Negatives & 84.5\% & 155 \\
Positives & 98.7\% & 156 \\
\bottomrule
\end{tabular}

\end{table}

\mysection{Radiologist review.}
One radiologist rated a fixed sample (Table~\ref{tab:review}), judging whether
each statement or description is correct for the study. The report was shown,
and the images could be opened on request; the reader opened them for some
studies, but how often was not recorded. \fcrg shows
\reviewFcrgN statements from \reviewFcrgStudies studies, at most
\reviewFcrgPerStudy per study, and covers every finding at least once as
present and once as absent. \agrg shows \reviewAgrgN descriptions of \reviewAgrgLocations
locations from \reviewAgrgStudies studies, at most \reviewAgrgPerStudy per
study. The rows are chosen to cover findings and locations, not at random, so
these rates are not a random audit of the corpus. Of the \fcrg rows,
\reviewFcrgTrain are from training, \reviewFcrgVal from validation and
\reviewFcrgTest from test; of the \agrg rows, \reviewAgrgTrain, \reviewAgrgVal
and \reviewAgrgTest.
Present and absent \fcrg statements are judged alike: \reviewFcrgPresentCorrect
of \reviewFcrgPresentN present and \reviewFcrgAbsentCorrect of
\reviewFcrgAbsentN absent are correct. Definite verdicts are correct more often
than likely ones (\reviewFcrgDefiniteCorrect of \reviewFcrgDefiniteN against
\reviewFcrgLikelyCorrect of \reviewFcrgLikelyN; small counts), and
likely-absent statements are the weakest cell, with \reviewFcrgLikelyAbsentCorrect of \reviewFcrgLikelyAbsentN correct
and \reviewFcrgLikelyAbsentIncorrect incorrect (Table~\ref{tab:review}).
The \reviewFcrgTemplate templated absent statements are all correct.
\reviewFcrgComments comments mark an image that shows a finding the report
does not, a negative the radiograph cannot exclude, a device label that is
only position, a lesion that is not visible, or an alternative diagnosis for
the same image. No \agrg description was marked partly correct or incorrect,
and none has a comment.
Fig.~\ref{fig:review} is one \fcrg study from that sample. Each statement was
marked after reading the report.

\begin{figure*}[t]
\centering
\includegraphics[width=\textwidth]{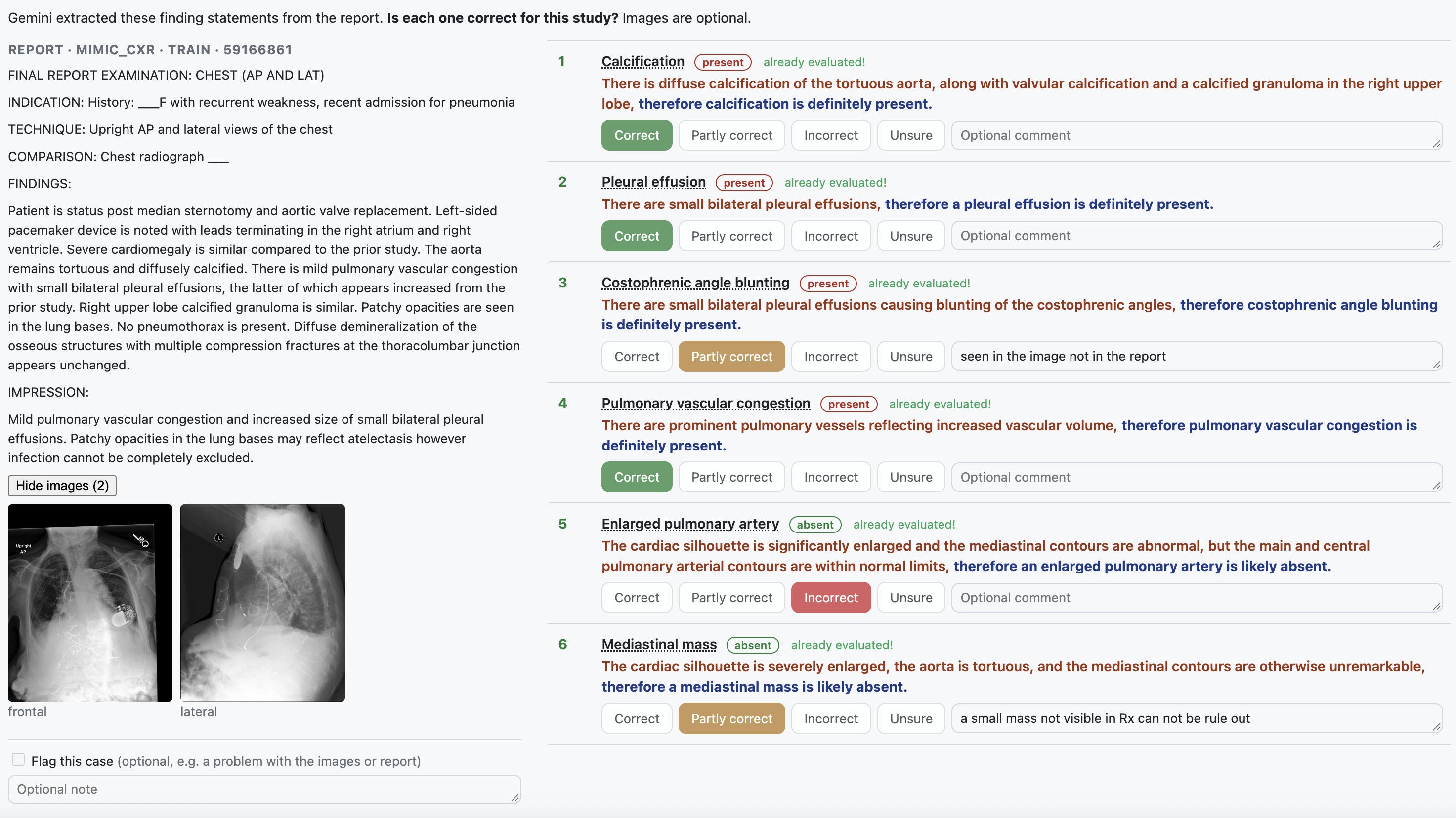}
\caption{\textbf{Radiologist review of one \fcrg study.}
MIMIC-CXR~\cite{mimiccxr,johnson2019mimic} study 59166861, training split.
The left column is the report and the frontal and lateral views. The right
column is the six statements in the sample, each with the reader's rating.
Rows the reader commented on show the comment.}
\label{fig:review}
\end{figure*}

\begin{table}[t]
\centering
\caption{\textbf{Radiologist review} of the annotation sample. One reader
rated each shown statement or description as correct, partly correct,
incorrect, or unsure; \fcrg statements are also split by their verdict.
Parentheses are the share of that row.}
\label{tab:review}
\resizebox{\linewidth}{!}{\setlength{\tabcolsep}{4pt}
\footnotesize
\begin{tabular}{l r r r r r}
\toprule
Task / verdict & $n$ & Correct & Partly & Incorrect & Unsure \\
\midrule
\fcrg & 157 & 124 (79.0\%) & 15 (9.6\%) & 17 (10.8\%) & 1 (0.6\%) \\
\quad Definitely present & 65 & 53 (81.5\%) & 7 (10.8\%) & 5 (7.7\%) & 0 \\
\quad Likely present & 13 & 9 (69.2\%) & 3 (23.1\%) & 1 (7.7\%) & 0 \\
\quad Definitely absent & 59 & 51 (86.4\%) & 2 (3.4\%) & 5 (8.5\%) & 1 (1.7\%) \\
\quad Likely absent & 20 & 11 (55.0\%) & 3 (15.0\%) & 6 (30.0\%) & 0 \\
\agrg & 53 & 53 (100\%) & 0 & 0 & 0 \\
\bottomrule
\end{tabular}
}%
\end{table}

\section{Evaluation protocol}
\label{sec:suppl_eval}

\mysection{Grounding baselines.}
Each phrase-grounding baseline gets a grounding prompt with the phrase (for
\agrg Locate, the location name), and its boxes are read from every grounded
object in the output and mapped to normalized coordinates of the original
image. All baselines receive 8-bit images; 16-bit PNGs are min-max scaled as
for \ours, which also applies its fixed contrast enhancement
(Sec.~\ref{sec:suppl_impl}). Per model, with the licence of its weights:
\textit{MAIRA-2}~\cite{bannur2024maira} (Microsoft Research License) uses its processor's
phrase-grounding input and output parser. The processor resizes the shortest
edge to 518 pixels and center-crops a square, and the boxes, in $[0,1]$ of that
crop, are mapped to the full image as the processor's
\texttt{adjust\_box\_for\_original\_image\_size} does.
\textit{CheXagent}~\cite{chexagent} (MIT) and \textit{CheXOne}~\cite{chexone}
(CC BY-NC 4.0) get ``Please locate the following phrase: \{phrase\}'' (CheXOne
with a final period) and answer on a 0--100 scale of the whole image; neither
crops, but CheXagent resizes to a $512\times512$ square.
\textit{M4CXR}~\cite{park2025m4cxr} (CC BY-NC 4.0) gets the grounding prompt
of its model card (``radiology image: \texttt{<image>} Provide the bounding box
coordinate of the region this phrase describes: \{phrase\}'') and runs with the
library versions its code pins. Its processor also resizes the shortest edge to
518 pixels and center-crops; its boxes, on a 0--100 scale of that crop (the
\texttt{normalize\_bbox} function of its training code), are mapped back the same way.
\textit{MedMO-4B}~\cite{deria2026medmo} (Apache 2.0): we evaluate MedMO-4B, not
the later -Next variants. The model card in its repository, shared across the
family, loads the processor with its
defaults and shows one localization example (``Detect and localize all
abnormalities in this image.'', answered with
\texttt{<box>[[x1,y1,x2,y2]]</box>}) without saying what the coordinates are
relative to. Its paper trains at $768\times768$, then at $1280\times1280$,
and in a last reinforcement-learning stage at native resolution, and states
neither an inference resolution nor the frame of the boxes. With the released processor configuration
(transformers 5.14), every image becomes $32\times32$ pixels, so the card's
recipe cannot be used as is. We therefore resize the input to $768\times768$ (its first training resolution) ourselves, give
the processor bounds that keep that size, ask ``Locate the \{phrase\} in this
image and output the bbox coordinates in JSON format.'' (the card has no phrase
prompt), parse both the JSON and the \texttt{<box>} forms, and read the boxes in
pixels of the $768\times768$ input. We chose the prompt and the frame, and checked the input size, on 42
phrase-grounding test items (three per dataset). Among four prompt wordings this
one scored best (mean IoU 0.17, against at most 0.08), and with it the boxes do
not scale with the input size: mean IoU peaks for frames of 768--800 pixels with
$768$, $1280$ and native-size inputs (0.17 at 768, against 0.07 in the
$[0,1000]$ frame of Qwen3-VL). These choices can only favour MedMO-4B; nothing
else was set on test data.

\mysection{Grounded reports.}
These paragraphs complete the Metrics paragraph of Sec.~\ref{sec:setup}.
Unboxed IoU is $1$ when neither side has a box and $0$ when the model draws a
box on a report with none; boxed IoU uses only reports that have a gold box.
SRR-BERT~\cite{srrbert}, which we run through RadEval (Xu \etal, EMNLP 2025
System Demonstrations) everywhere in the paper, labels each text with its
leaves-with-statuses model (163 finding--status labels). For grounded reports
and the agent's reports it is the support-weighted label F1 over the whole set;
for \agrg Describe it is the same F1 computed per description and averaged over
descriptions, then over datasets, like the other Describe scores.
The hybrid score averages the normal and abnormal text means (CXRFEScore,
CXR-BERT and SRR-BERT), averages the two IoUs, and averages those two.

\mysection{\fcrg: hybrid score.}
Each (study, finding) pair is scored against the reference answer, the
description and verdict extracted from the original report
(Sec.~\ref{sec:data}). With verdicts coded $v\in\{-2,\dots,2\}$ from definitely
absent to definitely present (uncertain $0$), the verdict score is
$s=\max(0,1-|v-\hat v|/2)$, and the hybrid score is the mean of $s$ and the
CXRFEScore between the predicted and reference descriptions.

\mysection{\fcrg: detection metrics.}
Both verdicts are collapsed to present ($v>0$) or absent ($v<0$);
reference-uncertain pairs are left out, and a predicted uncertain or unparsed
verdict is wrong on either side. An answer is unparsed when no verdict can be
read from it: for \ours, its final \textit{therefore} clause names none of the
five verdicts; for a generated report, the judge's reply has no valid verdict.
None of the evaluated answers was unparsed. Per finding $c$,
$\mathrm{BA}_c=\tfrac12\big(\mathrm{TP}_c/(\mathrm{TP}_c+\mathrm{FN}_c)
+\mathrm{TN}_c/(\mathrm{TN}_c+\mathrm{FP}_c)\big)$; we report its mean over the
\fcrgEvalClasses findings with at least five pairs on each side, the mean
sensitivity and specificity (so balanced accuracy is their average), and the
mean AUROC, which ranks pairs by $\hat v$ with ties counted half; an unmentioned
answer ranks as definitely absent ($\hat v=-2$). For the classifier ensemble
and its members, AUROC ranks pairs by the predicted probability instead, so it
is not limited to five levels and is not directly comparable with the AUROC of
the verdict-based models.

\mysection{\fcrg: finding groups.}
Findings are grouped into \fcrgTierDevice devices and, by training prevalence,
head, medium and tail thirds of the rest (\fcrgTierHead, \fcrgTierMedium,
\fcrgTierTail). Prevalence comes from the report labels, which cover every
report; the \fcrg pairs are drawn stratified and do not reflect it.

\mysection{\fcrg: test sets.}
The full test set has \fcrgFullRows pairs from \fcrgFullStudies studies.
Two findings, breast implant and rounded atelectasis, were set aside in
advance: they have the fewest reference positives over all evaluation data
(\fcrgDroppedPos, against at least \fcrgMinKeptPos for every other finding).
Their \fcrgDroppedPairs pairs are scored only by the text metrics of the full
set (Table~\ref{tab:fcrg_full}). The five-pair rule of the detection metrics above applies to the other
\fcrgKeptFindings findings, all of which pass it in the comparison subset and
in the pooled full set.
Report generators answer through a generated report per study, which the
annotation prompt then reads once per finding (one LLM call per pair and
model), so all models are compared on a fixed subset of it (Table~\ref{tab:fcrg}); \ours and the classifier ensemble,
which answer each pair directly, are also scored on the full set
(Tables~\ref{tab:fcrg_references} and~\ref{tab:fcrg_full}).
Table~\ref{tab:fcrg_test_sets} counts both sets, and
Sec.~\ref{sec:suppl_fcrg_eval} gives how the subset is drawn. No reference
verdict is \textit{unmentioned}: such answers are dropped when the data are
built, and for findings that radiologists rarely negate, templated absences
are added where the report describes the finding's region
(Sec.~\ref{sec:suppl_pipelines}). They are \fcrgTemplateAbsentFull of the
\fcrgAbsentFull absent references in the full set and \fcrgTemplateAbsentSubset
of \fcrgAbsentSubset in the subset; for these pairs the report addresses
the finding's region rather than the finding by name. A model answer that does not mention the
finding counts as absent.

\mysection{\agrg.}
\agrg is scored on fixed test subsets of MIMIC-CXR, ReXGradient and IU X-ray
(Sec.~\ref{sec:suppl_agrg_eval}). CheXpert Plus has no test split; its
validation set enters only the \fcrg evaluation
(Table~\ref{tab:fcrg_test_sets}). Locate gives one image per item, frontal or
lateral, and is scored by the IoU of the union of boxes. Its block A holds
the \agrgLocNFrontal\ frontal and \agrgLocNLateral\ lateral items of the
locations boxed on both views in all three datasets (the Frontal and Lateral
columns of Table~\ref{tab:agrg_locate}); block B holds the
\agrgLocNImagenome\ MIMIC-CXR frontal items of the other Chest ImaGenome
regions, nearly all of which CURE was trained on (the ImaGenome column).
Describe gives the first frontal and, when the study has one, the first
lateral (CURE: the frontal only).

\mysection{Report generation.}
CRIMSON~\cite{crimson} (Tables~\ref{tab:rlm} and~\ref{tab:rlm_v3}) runs with OpenAI's GPT-5.2 as its judge, through the
API, rather than its default judge model; its scores depend on the judge.

\mysection{Bootstrap.}
Every $\pm$ in the result tables is the standard deviation of 1,000 bootstrap
replicates, resampled within each dataset: images for phrase grounding (with
all the phrases of an image) and for \grg (one report per image), and studies,
with all their pairs or items, for \fcrg and \agrg. The \grg macro average
combines the two datasets' spreads as independent estimates,
$\sqrt{s_1^2+s_2^2}/2$. Differences quoted in the text are computed from
unrounded scores, so they can differ by one in the last digit from the
difference of the rounded values in a table.

\section{Finding-conditioned report generation: evaluation details}
\label{sec:suppl_fcrg_eval}

\mysection{Test sets.}
Table~\ref{tab:fcrg_test_sets} counts both \fcrg test sets per dataset. The
comparison subset is picked greedily per dataset: a study's gain is the number
of still-needed pairs it adds, until every finding has \fcrgSubsetK present
and \fcrgSubsetK absent pairs or none is left (ties go to the smaller study
id). The
full set is every \fcrg test pair (CheXpert Plus: validation pairs, see
$\dagger$). Each study is read from fixed views: its first frontal and, when
there is one, its first lateral. Breast implant and rounded atelectasis, the two findings
set aside in Sec.~\ref{sec:suppl_eval}, are left out of
the binary metrics, the comparison subset and Table~\ref{tab:fcrg_test_sets}
(\fcrgDroppedPairs pairs). The comparison subset
keeps only studies with a frontal view, because two baselines read the frontal
only; a picked study brings all of its pairs, so many findings have more than
\fcrgSubsetK pairs on each side.

\begin{table}[t]
\centering
\caption{\textbf{\fcrg test sets.} All models are compared on the comparison
subset (Table~\ref{tab:fcrg}), because report generators are scored through
their reports, read once per finding by the annotation prompt; \ours and the
classifier ensemble, which answer each pair directly, are also scored on the
full set (Tables~\ref{tab:fcrg_references} and~\ref{tab:fcrg_full}). Present and
absent are reference verdicts; absent includes templated absences
(Sec.~\ref{sec:suppl_eval}). Unc.\ counts reference-uncertain pairs, which are
left out of the binary metrics. No reference is unmentioned: such answers are
dropped when the data are built. Pairs of breast implant and rounded
atelectasis (Sec.~\ref{sec:suppl_eval}) are not counted; Studies counts every
study of the set. $^\dagger$Validation split (CheXpert Plus has no test split), also
used for checkpoint selection.}
\label{tab:fcrg_test_sets}
\resizebox{\columnwidth}{!}{\setlength{\tabcolsep}{3.5pt}
\footnotesize
\begin{tabular}{@{}l l rrrr rrr@{}}
\toprule
& & \multicolumn{4}{c}{Full test set} & \multicolumn{3}{c}{Comparison subset} \\
\cmidrule(lr){3-6}\cmidrule(lr){7-9}
Dataset & Split & Studies & Present & Absent & Unc. & Studies & Present & Absent \\
\midrule
MIMIC-CXR~\cite{mimiccxr,johnson2019mimic} & test & 2,073 & 4,943 & 3,940 & 338 & 516 & 2,319 & 2,250 \\
CheXpert Plus~\cite{chexpertplus}$^\dagger$ & valid & 200 & 1,071 & 2,164 & 215 & 142 & 897 & 1,988 \\
ReXGradient~\cite{rexgradient} & test & 3,001 & 5,158 & 4,841 & 417 & 618 & 2,154 & 2,254 \\
IU X-ray~\cite{iuxray} & test & 463 & 880 & 4,823 & 163 & 197 & 748 & 3,631 \\
\midrule
\textit{All} & & 5,737 & 12,052 & 15,768 & 1,133 & 1,473 & 6,118 & 10,123 \\
\bottomrule
\end{tabular}
}
\end{table}

\mysection{Scoring report generators.}
Each baseline writes a report from the current study only, with no prior
study or report section: CheXagent~\cite{chexagent} (CheXagent-2-3b-srrg-findings
and -impression, the structured-report models, not the base CheXagent-2-3b of
the grounding tables) and UniRG-CXR~\cite{liu2026scaling} from the frontal view, MAIRA-2~\cite{bannur2024maira},
CXRMate-RRG24~\cite{cxrmate-rrg24} and MedGemma 1.5~\cite{medgemma15} from the
frontal and lateral views. MAIRA-2 writes a plain and a grounded findings
section, which we concatenate (box coordinates removed); it writes no
impression. Each gets the study's fixed views as 8-bit images with the long
side at most 1,024 pixels; MedGemma 1.5 samples at temperature 0.2 with a fixed
seed, as in the agent study, and the others decode greedily.
Each generated report goes through the \fcrg annotation prompt in place of
the original report, with the same model and settings, once per pair of the
study in the comparison subset. A finding the report does not mention (\texttt{unmentioned}) counts as
absent. Table~\ref{tab:fcrg_rates} gives the share of uncertain and unmentioned
answers. Nearly all of each baseline's errors (\fcrgMissShareMin to
\fcrgMissShareMax) are missed findings, so their specificity is high and their
sensitivity low. Most missed findings (\fcrgSilentMissMin to
\fcrgSilentMissMax) are findings the generated report never mentions, which
count as absent.
Fig.~\ref{fig:fcrg_baselines} follows one study of the comparison subset
through this pipeline.

\begin{figure*}[t]
\centering
\begin{minipage}[t]{0.25\textwidth}\vspace{0pt}\centering
\begin{minipage}[t]{0.49\linewidth}\centering\includegraphics[width=\linewidth,height=2.9cm,keepaspectratio]{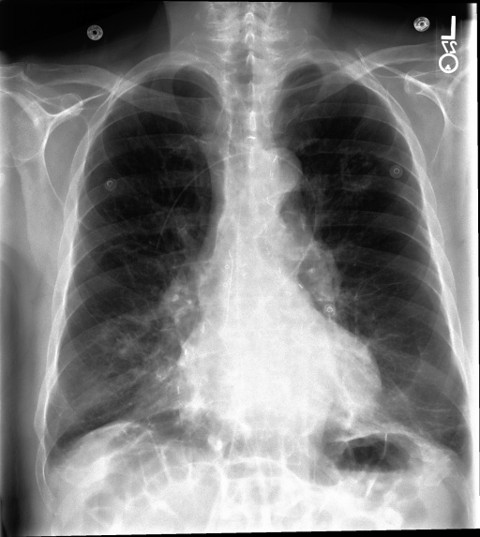}\\[-1pt]{\tiny frontal}\end{minipage}\hfill
\begin{minipage}[t]{0.49\linewidth}\centering\includegraphics[width=\linewidth,height=2.9cm,keepaspectratio]{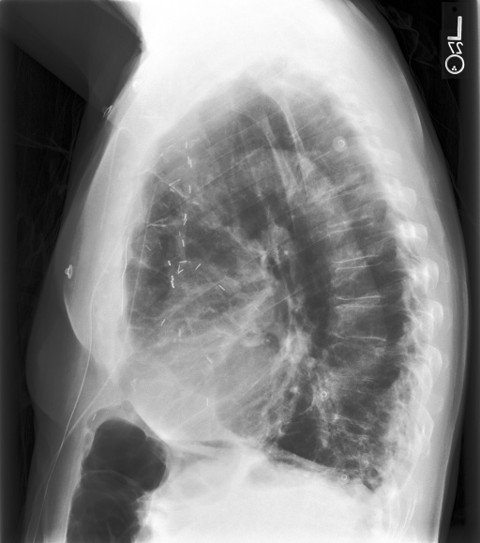}\\[-1pt]{\tiny lateral}\end{minipage}
\end{minipage}\hfill
\begin{minipage}[t]{0.73\textwidth}\vspace{0pt}\scriptsize\raggedright
\textbf{Radiologist report (reference):} FINAL REPORT PA AND LATERAL CHEST, \_\_\_ HISTORY: \_\_\_-year-old man after pectoralis flaps and sternal plating. Evaluate the lungs. IMPRESSION: PA and lateral chest compared to \_\_\_: New heterogeneous opacification in the right lower lung at least some of which is in the middle lobe, obscuring the right heart border, the remainder at the base, is all new since \_\_\_, considered pneumonia until proved otherwise. New anterior chest wall drains are noted. Heart is normal size. The hyperinflation and vascular deficiency of emphysema are longstanding. A ring shadow in the left upper lung at the level of the aortic arch is more prominent today than it has been since an abnormality in this region was demonstrated on chest CT scanning in \_\_\_. There may be a second similar region in the right lower lung at the level of the sixth anterior rib. These findings are suggestive of active bronchiectasis, which can be seen with mycobacterial infection, either tuberculosis or atypical species. There is no appreciable pleural effusion. Dr. \_\_\_, was paged at 11:05 a.m., one minute following recognition of the findings. Findings were discussed ten minutes later with the NP caring for the patient.\par
\end{minipage}\par\medskip
\begin{minipage}[t]{0.49\textwidth}\scriptsize\raggedright
\textbf{MAIRA-2 report:} FINDINGS: Marked radiological signs of COPD. Calcified granulomas in both hemithoraxes. The lungs are hyperinflated. There is an ill-defined mass in the right upper lobe. There is an ill-defined mass in the left lower lobe. There is an ill-defined mass in the right lower lobe. There is no evidence of pneumothorax. The heart is enlarged. There is no evidence of abnormality of the pulmonary vessels. There is no evidence of focal lung parenchymal nodule. There is no evidence of bone lesion.\par
\end{minipage}\hfill
\begin{minipage}[t]{0.49\textwidth}\scriptsize\raggedright
\textbf{UniRG-CXR report:} FINDINGS: PA and lateral views of the chest were obtained. The lungs are hyperinflated. There is patchy opacity in the right lower lobe concerning for pneumonia. There is also linear opacity in the left lung base, likely atelectasis. The heart size is normal. The aorta is tortuous. No pleural effusion or pneumothorax is seen. IMPRESSION: COPD with right lower lobe opacity concerning for pneumonia.\par
\end{minipage}\par\medskip
{\scriptsize
\begin{tabularx}{\textwidth}{@{}>{\raggedright\arraybackslash}p{1.7cm}>{\raggedright\arraybackslash}p{1.5cm}>{\raggedright\arraybackslash}X>{\raggedright\arraybackslash}X>{\raggedright\arraybackslash}X@{}}
\toprule
Finding & Reference & MAIRA-2: judge's evidence $\rightarrow$ verdict & UniRG-CXR: judge's evidence $\rightarrow$ verdict & \ours answer \\
\midrule
Bronchiectasis & \textit{definitely present} & $\rightarrow$ \textit{unmentioned} \textcolor{badred}{\xmark} & ``The lungs are hyperinflated. There is patchy opacity in the right lower lobe concerning for pneumonia. There is also linear opacity in the left lung base, likely atelectasis.'' $\rightarrow$ \textit{likely absent} \textcolor{badred}{\xmark} & There are tram-track lines and ring shadows of dilated bronchi in the lower lobes, therefore bronchiectasis is definitely present. \textcolor{goodgreen}{\cmark} \\
Emphysema & \textit{definitely present} & ``Marked radiological signs of COPD. ... The lungs are hyperinflated.'' $\rightarrow$ \textit{definitely present} \textcolor{goodgreen}{\cmark} & ``The lungs are hyperinflated. IMPRESSION: COPD'' $\rightarrow$ \textit{definitely present} \textcolor{goodgreen}{\cmark} & There is hyperinflation of the lungs, therefore emphysema is definitely present. \textcolor{goodgreen}{\cmark} \\
Hyperinflation & \textit{definitely present} & ``Marked radiological signs of COPD. The lungs are hyperinflated.'' $\rightarrow$ \textit{definitely present} \textcolor{goodgreen}{\cmark} & ``The lungs are hyperinflated.'' $\rightarrow$ \textit{definitely present} \textcolor{goodgreen}{\cmark} & The lung volumes are increased with flattening of the hemidiaphragms, therefore hyperinflation is definitely present. \textcolor{goodgreen}{\cmark} \\
Pneumonia & \textit{definitely present} & $\rightarrow$ \textit{unmentioned} \textcolor{badred}{\xmark} & ``There is patchy opacity in the right lower lobe concerning for pneumonia. IMPRESSION: COPD with right lower lobe opacity concerning for pneumonia.'' $\rightarrow$ \textit{likely present} \textcolor{goodgreen}{\cmark} & There is a patchy opacity in the right lower lobe, therefore pneumonia is definitely present. \textcolor{goodgreen}{\cmark} \\
Chest tube & \textit{definitely absent} & $\rightarrow$ \textit{definitely absent} \textcolor{goodgreen}{\cmark} & ``The lungs are hyperinflated. ... The heart size is normal. The aorta is tortuous. No pleural effusion or pneumothorax is seen.'' $\rightarrow$ \textit{definitely absent} \textcolor{goodgreen}{\cmark} & A chest tube is visible in the right hemithorax, therefore a chest tube is definitely present. \textcolor{badred}{\xmark} \\
\bottomrule
\end{tabularx}}

\caption{\textbf{Scoring report generators on one study} of the \fcrg comparison
subset (MIMIC-CXR test). Top: the radiologist's report, from which the
reference verdicts were extracted, and the reports of MAIRA-2 and UniRG-CXR,
each as the annotation prompt read it. Table: for every finding of the study
with a present or absent reference, the evidence and verdict that the judge
(\fcrgPromptModel with the annotation prompt) takes from each generated report, and the answer of \ours to \texttt{Is \{finding\}
present?}; \textcolor{goodgreen}{\cmark} and \textcolor{badred}{\xmark} mark the
present/absent side against the reference. An unmentioned finding counts as
absent. For chest tube, the reference is absent: the report's anterior
chest-wall drains are not identified as pleural drains (see the definition in
Table~\ref{tab:cxr79_classes_b}). The study was chosen by a rule. We kept the subset's studies that have
a frontal and a lateral view, at most eight such findings, and at least two
present and one absent (\qualCmpCandidates studies), and took the one where
the three models' accuracies are closest to their accuracies on the whole
subset.}
\label{fig:fcrg_baselines}
\end{figure*}

\begin{table}[t]
\centering
\caption{\textbf{Answer rates} on the comparison subset: share of its
\fcrgSubsetPairs pairs whose predicted verdict is uncertain or unmentioned (no statement about the finding).
No answer was unparsed (Sec.~\ref{sec:suppl_eval}).}
\label{tab:fcrg_rates}
\resizebox{\columnwidth}{!}{\setlength{\tabcolsep}{4pt}
\footnotesize
\begin{tabular}{@{}l cc@{}}
\toprule
Model & Uncertain & Unmentioned \\
\midrule
CheXagent~\cite{chexagent} & 1.4\% & 25.8\% \\
CXRMate-RRG24~\cite{cxrmate-rrg24} & 1.0\% & 32.2\% \\
MAIRA-2~\cite{bannur2024maira} & 1.7\% & 33.6\% \\
MedGemma 1.5~\cite{medgemma15} & 1.0\% & 31.6\% \\
UniRG-CXR~\cite{liu2026scaling} & 1.3\% & 33.1\% \\
\midrule
\ours & 1.8\% & 0.0\% \\
\textcolor{gray}{\quad\textit{w/ adaptive split}} & 0.8\% & 0.0\% \\
\textcolor{gray}{\quad\textit{w/ MG 1.5 init., adaptive split}} & 0.6\% & 0.0\% \\
\bottomrule
\end{tabular}
}
\end{table}

\mysection{Classifier ensemble.}
The members are RAD-DINO-MAIRA-2 (the RAD-DINO version used as the MAIRA-2
image encoder~\cite{bannur2024maira}),
MedSigLIP~\cite{sellergren2025medgemma} and the UniFormer encoder of
CXRMate-RRG24~\cite{cxrmate-rrg24}, each with a linear head, and the zero-shot
models WhyXrayCLIP~\cite{yang2024textbook} and CARZero~\cite{lai2024carzero}.
The five members score every image of a study and keep the maximum per class.
The three encoders with linear heads are fine-tuned end to end on the report
labels of the four training splits; their
checkpoints were selected on validation streams that include CheXpert Plus.
WhyXrayCLIP scores the cosine between the image and a phrase for the class,
and CARZero its similarity for the prompt ``There is \{phrase\}''. One logistic
regression per class (balanced class weights) combines the five member scores
of that class. It is fit on \fcrgEnsTuneStudies validation studies of
MIMIC-CXR, IU X-ray and ReXGradient (every validation study with a report
label), and each class's threshold is chosen on the
fitted probabilities of the same studies; CheXpert Plus is left out of both.

\mysection{Choosing the ensemble threshold.}
We tune each threshold for the metric it is judged by. Balanced accuracy
weighs sensitivity and specificity equally and, unlike F1, does not change with
prevalence~\cite{brodersen2010balanced}; the threshold that maximizes it is the
one that maximizes Youden's index~\cite{youden1950index}. F1 ignores true
negatives, and its optimal threshold moves with
prevalence~\cite{lipton2014optimal}. The ensemble is fit on validation
studies with natural prevalence, where most findings are rare, while the \fcrg
test sets are drawn with up to \fcrgEvalPos present and \fcrgEvalNeg absent
pairs per finding and dataset, far from natural prevalence.
Thresholds tuned for F1 are therefore set for the wrong prevalence: their
median over the \fcrgEvalClasses findings is \fcrgEnsThrMedianFOne against \fcrgEnsThrMedianBa for balanced
accuracy, and with them the ensemble reaches a sensitivity of
\fcrgSensEnsembleFOne and a balanced accuracy of \fcrgBaEnsembleFOne on the
comparison subset (Table~\ref{tab:fcrg_references} for the full test set).
Table~\ref{tab:fcrg} shows both rows; the balanced-accuracy row is the fair
detection reference. F1 suits the
opposite case, listing the findings of a study for a report: studies come
with natural prevalence there, and a false positive becomes a wrong sentence.

\begin{table*}[t]
\centering
\caption{\textbf{\fcrg on the full test set:} \ours against the classifier
ensemble with both threshold rules and its five members. The top block repeats
the rows of Table~\ref{tab:fcrg} that are also scored on the full set, so the
two test sets can be compared. Members have no
threshold of their own, so only AUROC is given. AUROC ranks pairs by \ours's
five-level verdict but by the ensemble's and members' predicted probabilities
(Sec.~\ref{sec:suppl_eval}), so the ensemble's is not limited to five levels and
the two are not directly comparable. Same metrics as Table~\ref{tab:fcrg}.}
\label{tab:fcrg_references}
\setlength{\tabcolsep}{4pt}
\footnotesize
\begin{tabular}{@{}l ccccc ccc@{}}
\toprule
& \multicolumn{5}{c}{Balanced accuracy} & & & \\
\cmidrule(lr){2-6}
Model & All & Head & Medium & Tail & Devices & Sens. & Spec. & AUROC \\
\midrule
\multicolumn{9}{@{}l}{\textit{Comparison subset (Table~\ref{tab:fcrg})}} \\
\ours & \pmv{0.797}{.005} & \pmv{0.768}{.009} & \pmv{0.775}{.008} & \pmv{0.812}{.010} & \pmv{0.864}{.006} & \pmv{0.817}{.007} & \pmv{0.778}{.008} & \pmv{0.812}{.005} \\
Classifier ensemble (bal.\ acc.\ thr.) & \pmv{0.835}{.004} & \pmv{0.821}{.008} & \pmv{0.815}{.007} & \pmv{0.834}{.010} & \pmv{0.901}{.005} & \pmv{0.818}{.007} & \pmv{0.852}{.006} & \pmv{0.914}{.004} \\
Classifier ensemble (F1 thr.) & \pmv{0.707}{.004} & \pmv{0.747}{.006} & \pmv{0.684}{.007} & \pmv{0.618}{.010} & \pmv{0.833}{.007} & \pmv{0.437}{.008} & \pmv{0.976}{.002} & \pmv{0.914}{.004} \\
\midrule
\multicolumn{9}{@{}l}{\textit{Full test set}} \\
\ours & \pmv{0.802}{.004} & \pmv{0.766}{.008} & \pmv{0.788}{.006} & \pmv{0.816}{.010} & \pmv{0.863}{.005} & \pmv{0.814}{.006} & \pmv{0.789}{.007} & \pmv{0.816}{.005} \\
\midrule
Classifier ensemble (bal.\ acc.\ thr.) & \pmv{0.835}{.004} & \pmv{0.809}{.007} & \pmv{0.829}{.005} & \pmv{0.833}{.010} & \pmv{0.893}{.004} & \pmv{0.826}{.006} & \pmv{0.843}{.005} & \pmv{0.912}{.003} \\
Classifier ensemble (F1 thr.) & \pmv{0.707}{.004} & \pmv{0.738}{.005} & \pmv{0.691}{.005} & \pmv{0.619}{.010} & \pmv{0.840}{.004} & \pmv{0.444}{.007} & \pmv{0.971}{.002} & \pmv{0.912}{.003} \\
\quad RAD-DINO-MAIRA-2 + linear & -- & -- & -- & -- & -- & -- & -- & \pmv{0.916}{.003} \\
\quad MedSigLIP + linear & -- & -- & -- & -- & -- & -- & -- & \pmv{0.902}{.003} \\
\quad CXRMate UniFormer + linear & -- & -- & -- & -- & -- & -- & -- & \pmv{0.902}{.003} \\
\quad WhyXrayCLIP (zero-shot) & -- & -- & -- & -- & -- & -- & -- & \pmv{0.807}{.004} \\
\quad CARZero (zero-shot) & -- & -- & -- & -- & -- & -- & -- & \pmv{0.846}{.004} \\
\bottomrule
\end{tabular}

\vspace{10pt}
\caption{\textbf{\ours\ on the full \fcrg test set} per dataset. Pairs: all
test pairs of the dataset, including those of breast implant and rounded
atelectasis, which Table~\ref{tab:fcrg_test_sets} leaves out
(Sec.~\ref{sec:suppl_eval}). Description: CXRFEScore between the predicted and
reference descriptions (the text before ``therefore''). Verdict: 1 for the
reference verdict, 0.5 for an adjacent one on the five-level scale, 0
otherwise. Hybrid: their mean, the \fcrg hybrid score of
Sec.~\ref{sec:suppl_eval} (unlike the \grg hybrid of Table~\ref{tab:grg}, it
involves no boxes). These three include reference-uncertain pairs.
Findings: the findings with at least five present and five absent pairs, which
enter balanced accuracy and AUROC (Sec.~\ref{sec:suppl_eval}). \textit{All}:
every metric on the pairs of the four datasets pooled. $\pm$: bootstrap
standard deviation, studies resampled within dataset. $^\dagger$Validation
split, also used for checkpoint selection.}
\label{tab:fcrg_full}
\setlength{\tabcolsep}{7pt}
\footnotesize
\begin{tabular}{@{}l rr ccc cc@{}}
\toprule
Dataset & Pairs & Findings & Description & Verdict & Hybrid & Bal.\ acc. & AUROC \\
\midrule
MIMIC-CXR~\cite{mimiccxr,johnson2019mimic} & 9,394 & 67 & \pmv{0.667}{.005} & \pmv{0.762}{.005} & \pmv{0.714}{.004} & \pmv{0.780}{.006} & \pmv{0.795}{.007} \\
CheXpert Plus~\cite{chexpertplus}$^\dagger$ & 3,547 & 34 & \pmv{0.615}{.010} & \pmv{0.718}{.010} & \pmv{0.666}{.009} & \pmv{0.771}{.015} & \pmv{0.795}{.014} \\
ReXGradient~\cite{rexgradient} & 10,599 & 75 & \pmv{0.693}{.005} & \pmv{0.767}{.005} & \pmv{0.730}{.005} & \pmv{0.792}{.006} & \pmv{0.804}{.007} \\
IU X-ray~\cite{iuxray} & 6,056 & 33 & \pmv{0.743}{.008} & \pmv{0.762}{.007} & \pmv{0.752}{.007} & \pmv{0.788}{.015} & \pmv{0.811}{.015} \\
\midrule
\textit{All} & 29,596 & 76 & \pmv{0.686}{.003} & \pmv{0.758}{.003} & \pmv{0.722}{.003} & \pmv{0.802}{.004} & \pmv{0.816}{.005} \\
\bottomrule
\end{tabular}

\end{table*}

\mysection{Results per dataset.}
Table~\ref{tab:fcrg_full} gives \ours on the full test set per dataset. Every
row uses the rule of Table~\ref{tab:fcrg}: a finding enters balanced accuracy
and AUROC only when it has at least five present and five absent reference
pairs among that row's pairs. How many findings pass depends on how many test
reports state each finding, so the small sets keep fewer (IU X-ray, with
\fcrgFullStudiesIu studies, keeps \fcrgFullFindingsIu; the
\fcrgFullStudiesChexpert CheXpert Plus validation exams keep
\fcrgFullFindingsChexpert), mostly because too few of their reports call the
finding present. The \textit{All} row computes every metric on the pairs of the
four datasets pooled: the text metrics are means over all pairs, and each
finding's balanced accuracy and AUROC use all its pairs, where all
\fcrgFullFindingsAll findings pass. The rows therefore average different sets
of findings, and the \textit{All} row is not their average: its balanced
accuracy lies above every row's.

\section{Anatomy-grounded report generation: evaluation details}
\label{sec:suppl_agrg_eval}

\mysection{Test subsets.}
All draws are seeded and fixed before any model is run. Locate block A (the
Frontal and Lateral columns of Table~\ref{tab:agrg_locate}) takes the
locations boxed on both views in every test split of MIMIC-CXR, ReXGradient
and IU X-ray: vertebrae C3--L1, ribs 1--12, and the other structures of
Table~\ref{tab:agrg_locations}'s right column except the upper abdomen, which
MIMIC-CXR frontals lack, 40 locations in all (Table~\ref{tab:agrg_locate_groups}).
Their boxes are FleXray's, except Chest
ImaGenome's on MIMIC-CXR frontals for the lungs, clavicles, cardiac silhouette
and spine. Block A draws, per dataset,
view and location, 10 studies with a box on that view. The item is that
view's first boxed image. Block B (the ImaGenome column) takes the MIMIC-CXR frontal locations outside block A, 34 of CURE's
36 Chest ImaGenome regions plus the whole aorta, 10 studies each.
Describe draws, per dataset, location and bucket, up to 15 study-location
pairs from the AGRG annotations: described abnormal, described normal, and
not mentioned (the report says nothing that applies to the location). Its
items give the first frontal and, when there is one, the first lateral. This
gives \agrgDescItems items over \agrgDescLocations location names
(\agrgDescMimicItems from MIMIC-CXR, \agrgDescRexItems from ReXGradient and
\agrgDescIuItems from IU X-ray; \agrgDescAbnItems described abnormal,
\agrgDescNormItems described normal and \agrgDescUnmItems not mentioned), the
same for every model. Each Describe score is averaged per dataset, then over
the three datasets.

\mysection{Models and prompts.}
\ours and CURE get the training prompts (\texttt{Locate the \{location\}.}
and \texttt{Describe the \{location\}.}) with greedy decoding; CURE, trained
on one frontal image, gets only the frontal for Describe. CURE is prompted
with our location names as they are; \agrgDescCureUnseenItems of the
\agrgDescItems Describe items (\agrgDescCureUnseenNames of the
\agrgDescLocations names, \eg, \textit{lungs}, where it was trained on the
left and right lung) use names outside its training names. On the other
\agrgDescCureKnownItems items, CURE's CXRFEScore barely changes
(\agrgDescKnownCxrfeAbnCURE abnormal and \agrgDescKnownCxrfeNormCURE normal,
against \agrgDescCxrfeAbnCURE and \agrgDescCxrfeNormCURE on all items) and
\ours still leads (\agrgDescKnownCxrfeAbnOurs and
\agrgDescKnownCxrfeNormOurs), so the unseen names do not explain the gap. For
Locate, block B is the comparison on CURE's own regions. MAIRA-2, CheXagent,
CheXOne, M4CXR and MedMO-4B have no anatomy prompt; for Locate they get their
phrase-grounding prompt with the location name as the phrase, as in phrase
grounding (Sec.~\ref{sec:suppl_eval}). A
predicted box set is compared with the reference boxes of the item's image by
the IoU of their unions; no box scores 0. Table~\ref{tab:agrg_locate_groups}
splits block A by location group.

\mysection{Abnormality statements at not-mentioned locations.}
The annotation of Sec.~\ref{sec:suppl_pipelines} labels each reference
description abnormal or normal, reading the full report; a generated
description has no such label. To decide whether a generated description
states an abnormality, a second prompt (printed below) asks the same model,
\agrgFlagJudge, to label one description alone: it sees only the location name
and the description, not the report or the image, and answers yes or no
(reasoning effort low, at most 512 output tokens; it
also labels devices and comparisons, which we do not use here). We check this
judge on the \agrgFlagCheckN reference descriptions of the Describe test set
(\agrgFlagCheckAbn labeled abnormal and \agrgFlagCheckNorm normal by the
annotation): its answer agrees with the annotation's label on
\agrgFlagCheckAgree of them (recall \agrgFlagCheckRecall for abnormal,
precision \agrgFlagCheckPrecision).
Table~\ref{tab:agrg_describe} gives, for each model, the share of generated
descriptions that state an abnormality at two kinds of locations (right half,
``States an abnormality (\%)''). In the \textit{Normal} column the report
describes the location as normal, so a stated abnormality contradicts it: this
column is a false-alarm rate, as far as the report can tell. In the
\textit{Not mentioned} column the report says nothing about the location, so a
stated abnormality is either a finding the report left out or an error. The
report alone cannot tell which, so this column is an upper bound on errors.

\begin{small}\noindent\textbf{Description judge prompt.}\end{small}
The location and the description follow it in the user message.
\begin{lstlisting}[style=promptstyle]
You read one short chest X-ray description of one anatomical location and label it. You do not see the image or the rest of the report. Judge only what the text says.

Return one JSON object and nothing else:
{"reasoning": "<one or two sentences>", "mentions_abnormalities": "yes | no", "mentions_devices": "yes | no", "mentions_comparison": "yes | no"}

reasoning: Name what the text says about the location, then which flags follow. One or two sentences, no newlines.

mentions_abnormalities: decide it in two steps. First, set aside every phrase about a device, tube, line, catheter, wire, lead, implant, prosthesis, or surgical hardware, including its position ("the catheter tip is in the SVC", "the enteric tube is coiled in the neck", "aortic valve replacement", "breast implants", "sternotomy wires are intact"); devices are labeled only by mentions_devices. Then judge what remains. yes when it affirms a pathological finding, including a hedged one such as "possible", "may represent", "cannot exclude", or "likely", and including chronic, degenerative, or post-surgical findings (scoliosis, degenerative change, a healed fracture, cardiomegaly, a rib resection, a lobectomy, a mastectomy, a median sternotomy, even when called prior or old). no when nothing remains, or what remains says the location is normal, clear, intact, or unremarkable, only negates findings ("no fracture", "no effusion"), or says a finding has resolved or is no longer seen. "Limited evaluation" or "obscured" alone is no. "No acute osseous abnormality" is no, even though it leaves chronic findings open.

mentions_devices: yes when a medical device, tube, line, catheter, wire, lead, pacemaker, port, drain, clip, stent, prosthesis, implant, surgical hardware, sternotomy wires, or another foreign object is present in or relative to this location, including one only used as a landmark ("the tube ends above the clavicles") and one that only limits the view ("limited evaluation due to overlying hardware" is yes). no when no such object is present, including "no lines or tubes", "the tube has been removed", and "no pneumothorax following chest tube removal": a device the text says was removed is not present. Count only objects the text names; never infer one from a procedure ("prior median sternotomy" alone is mentions_devices no; "median sternotomy wires" is yes).

mentions_comparison: yes when the text compares with an earlier study or describes a change relative to an earlier time: unchanged, stable, again seen, redemonstrated, persistent, new, interval, increased, decreased, improved, worsened, resolved, no longer seen, removed, "following removal", compared with, previously ("the endotracheal tube has been removed" is mentions_comparison yes and mentions_devices no). no for a post-surgical or post-procedural state described as it is now ("prior median sternotomy", "status post lobectomy", "post-surgical changes"), and no otherwise. Words that compare with normal anatomy, not with an earlier study, are no: "increased density", "prominent", "enlarged", "elevated".

The location and the description follow. Label only the description; the location tells you which structure it is about.
\end{lstlisting}

\begin{table*}[t]
\centering
\caption{\textbf{\agrg Locate by location group}, mean IoU, block A.
Vertebrae: C3--L1 and the spine (19 locations); ribs: ribs 1--12 and the ribs
together (13); other: the cardiac silhouette, clavicles, humeri, liver, lungs,
scapulae, spleen and sternum (8). Each column draws up to 10 studies per
location and dataset from MIMIC-CXR, ReXGradient and IU X-ray, on that view;
values are averaged per dataset, then over the datasets. $\pm$: bootstrap
standard deviation, studies resampled within dataset. \textbf{Bold}: best;
\underline{underlined}: second best; grey rows are ablations of \ours\
(Sec.~\ref{sec:ablations}) and are not ranked.}
\label{tab:agrg_locate_groups}
\setlength{\tabcolsep}{4pt}
\footnotesize
\begin{tabular}{l cccccc}
\toprule
Method & \shortstack{Vertebrae\\{\scriptsize frontal}} & \shortstack{Vertebrae\\{\scriptsize lateral}} & \shortstack{Ribs\\{\scriptsize frontal}} & \shortstack{Ribs\\{\scriptsize lateral}} & \shortstack{Other\\{\scriptsize frontal}} & \shortstack{Other\\{\scriptsize lateral}} \\
\midrule
CheXagent~\cite{chexagent} & \pmv{0.042}{.004} & \pmv{0.007}{.001} & \pmv{0.005}{.000} & \pmv{0.004}{.000} & \pmv{0.117}{.013} & \pmv{0.067}{.008} \\
CheXOne~\cite{chexone} & \pmv{0.050}{.004} & \pmv{\underline{0.040}}{.004} & \pmv{0.021}{.001} & \pmv{0.025}{.002} & \pmv{0.165}{.012} & \pmv{0.114}{.009} \\
M4CXR~\cite{park2025m4cxr} & \pmv{0.117}{.006} & \pmv{0.019}{.002} & \pmv{\underline{0.063}}{.005} & \pmv{\underline{0.051}}{.004} & \pmv{\underline{0.308}}{.017} & \pmv{\underline{0.166}}{.009} \\
MedMO-4B~\cite{deria2026medmo} & \pmv{0.020}{.003} & \pmv{0.015}{.003} & \pmv{0.027}{.004} & \pmv{0.026}{.005} & \pmv{0.198}{.012} & \pmv{0.141}{.014} \\
MAIRA-2~\cite{bannur2024maira} & \pmv{0.032}{.004} & \pmv{0.000}{.000} & \pmv{0.021}{.003} & \pmv{0.004}{.001} & \pmv{0.065}{.012} & \pmv{0.003}{.002} \\
CURE~\cite{messina2026cure} & \pmv{\underline{0.120}}{.008} & \pmv{0.016}{.003} & \pmv{0.048}{.004} & \pmv{0.022}{.002} & \pmv{0.292}{.017} & \pmv{0.150}{.012} \\
\ours & \pmv{\textbf{0.533}}{.009} & \pmv{\textbf{0.461}}{.010} & \pmv{\textbf{0.656}}{.009} & \pmv{\textbf{0.641}}{.009} & \pmv{\textbf{0.675}}{.012} & \pmv{\textbf{0.625}}{.013} \\
\textcolor{gray}{\quad\textit{w/ adaptive split}} & \textcolor{gray}{\pmv{0.534}{.009}} & \textcolor{gray}{\pmv{0.459}{.010}} & \textcolor{gray}{\pmv{0.656}{.009}} & \textcolor{gray}{\pmv{0.637}{.010}} & \textcolor{gray}{\pmv{0.673}{.012}} & \textcolor{gray}{\pmv{0.628}{.014}} \\
\textcolor{gray}{\quad\textit{w/ MG 1.5 init., adaptive split}} & \textcolor{gray}{\pmv{0.480}{.009}} & \textcolor{gray}{\pmv{0.419}{.010}} & \textcolor{gray}{\pmv{0.637}{.010}} & \textcolor{gray}{\pmv{0.612}{.009}} & \textcolor{gray}{\pmv{0.672}{.011}} & \textcolor{gray}{\pmv{0.572}{.014}} \\
\bottomrule
\end{tabular}

\vspace{10pt}
\caption{\textbf{\agrg Describe.} Left: how close the generated description
is to the reference, at locations the report describes as abnormal or as
normal. Right: percentage of generated descriptions that state an abnormality, at
locations the report does not mention and at locations it describes as
normal; both should be low. Whether a description states an abnormality is
decided by \agrgFlagJudge, which sees only the location name and the
description (Sec.~\ref{sec:suppl_agrg_eval}). Items: \agrgDescAbnItems described
abnormal, \agrgDescNormItems described normal and \agrgDescUnmItems
not-mentioned locations. SRR-BERT: the label F1 of each description, averaged
(Sec.~\ref{sec:suppl_eval}). Values are averaged per dataset, then over the
three datasets. $\pm$: bootstrap standard deviation, studies resampled within
dataset. \textbf{Bold}: best; \underline{underlined}: second best; grey rows
are ablations of \ours\ (Sec.~\ref{sec:ablations}) and are not ranked.}
\label{tab:agrg_describe}
\setlength{\tabcolsep}{4pt}
\footnotesize
\begin{tabular}{l cccc cc}
\toprule
 & \multicolumn{4}{c}{Similarity to the reference $\uparrow$} & \multicolumn{2}{c}{States an abnormality (\%)} \\
\cmidrule(lr){2-5}\cmidrule(lr){6-7}
 & \multicolumn{2}{c}{CXRFEScore} & \multicolumn{2}{c}{SRR-BERT} & Not mentioned $\downarrow$ & Normal $\downarrow$ \\
\cmidrule(lr){2-3}\cmidrule(lr){4-5}
Method & Abnormal & Normal & Abnormal & Normal & & \\
\midrule
CURE~\cite{messina2026cure} & \pmv{\underline{0.462}}{.012} & \pmv{\underline{0.743}}{.009} & \pmv{\underline{0.484}}{.018} & \pmv{\underline{0.773}}{.015} & \pmv{\textbf{12.2}}{1.3} & \pmv{\textbf{8.0}}{1.0} \\
\ours & \pmv{\textbf{0.548}}{.011} & \pmv{\textbf{0.802}}{.009} & \pmv{\textbf{0.533}}{.018} & \pmv{\textbf{0.810}}{.014} & \pmv{\underline{19.3}}{1.6} & \pmv{\underline{9.6}}{1.1} \\
\textcolor{gray}{\quad\textit{w/ adaptive split}} & \textcolor{gray}{\pmv{0.556}{.011}} & \textcolor{gray}{\pmv{0.804}{.009}} & \textcolor{gray}{\pmv{0.536}{.018}} & \textcolor{gray}{\pmv{0.846}{.013}} & \textcolor{gray}{\pmv{17.3}{1.5}} & \textcolor{gray}{\pmv{7.2}{0.9}} \\
\textcolor{gray}{\quad\textit{w/ MG 1.5 init., adaptive split}} & \textcolor{gray}{\pmv{0.536}{.011}} & \textcolor{gray}{\pmv{0.801}{.009}} & \textcolor{gray}{\pmv{0.523}{.018}} & \textcolor{gray}{\pmv{0.816}{.014}} & \textcolor{gray}{\pmv{14.3}{1.3}} & \textcolor{gray}{\pmv{5.5}{0.8}} \\
\bottomrule
\end{tabular}

\end{table*}

\section{Report generation with \ours as a tool: details}
\label{sec:suppl_agent}

\mysection{Agent settings.}
The agent runs Qwen3.8-27B with high reasoning effort, temperature 1, at most
8,192 output tokens per turn and 20 turns, and no fixed seed (the API offers
none); every row is a single run, so the paired intervals include its sampling
noise. With + prior reports, a
patient has a median of \rlmPriorsAvailableMedian prior reports available (up to
\rlmPriorsAvailableMax), whereas the baselines with a prior get only the most
recent study.

\mysection{Rules v1 and v2.}
The ensemble is the classifier ensemble of Sec.~\ref{sec:suppl_fcrg_eval} with
its F1 thresholds. Its output gives each finding a \textit{margin}, the
log-odds of its predicted probability minus the log-odds of its threshold; a
finding is accepted when its margin is 0 or more. The agent's prompt ends with
rules for deciding what to report from the tool's text. \textit{Rules v1} decide finding by finding: a finding the ensemble
accepts and \ours calls present is reported; one the ensemble rejects but
\ours calls definitely or likely present is reported when its evidence
sentence is specific; one the ensemble accepts but \ours calls absent follows
\ours's verdict, and is reported only when the margin is large, the verdict is
only likely absent, and the indication, history, or a prior report supports
it; an uncertain answer is left to the margin and the clinical context.
\textit{Rules v2}, written after we inspected the v1 runs on the same 100
studies, let the ensemble decide which findings are present and \ours describe
them: every accepted finding is reported, the more firmly the larger its
margin, and is not dropped because \ours calls it absent; a rejected finding is
reported only when the indication, history, or a prior report supports it,
even if \ours calls it present; and each reported finding is described with
\ours's sentence (side, location, extent, severity, device position), leaving
out details that contradict the ensemble's decision. In both versions a general
finding and a specific form of it are reported as the specific one. Both
versions name devices the same way. They differ in when the agent may write a
routine negative such as ``No pneumothorax.'': rules v2 allow it only for a
finding that is neither accepted nor among the five closest rejections, and
rules v1 also when \ours calls the finding absent.

\mysection{The 100 studies.}
The studies are drawn from the official MIMIC-CXR test split
(\rlmSubsetTest studies) in two steps. First, filters keep studies with a
frontal and a lateral view (\rlmSubsetFrontalLateral), at least one earlier
study of the same patient (\rlmSubsetPrior), both a findings and an impression
section (\rlmSubsetSections), and at least one present finding in the report
labels (\rlmSubsetEligible eligible). Second, a deterministic greedy pass picks
one study at a time, at most one per patient: the study that adds the most
finding classes not yet covered, ties broken by the rarity of those classes,
then by its number of present findings, then by its number of prior studies.
The 100 studies cover \rlmSubsetCovered of the \rlmSubsetClasses finding
classes and have \rlmSubsetFindingsMin--\rlmSubsetFindingsMax present findings
(median \rlmSubsetFindingsMedian) and \rlmSubsetPriorsMin--\rlmSubsetPriorsMax
prior studies. They are thus harder than a random test study and weighted
toward rare findings; every method in Table~\ref{tab:rlm} is scored on the
same studies.

\begin{table*}[t]
\centering
\caption{\textbf{Agent runs with rules v2 and v3} on the 100 studies of
Table~\ref{tab:rlm}, with the same metrics and bootstrap standard deviations
(one draw of studies shared by all rows). Rules: v2, or v3, where the ensemble
lists every finding it scores. Loc.: the tool also returns the checkpoint's
\agrg descriptions of the \agrgAgentNLocations locations chosen on validation.
Priors: the agent may open the patient's prior reports (all), or the baseline
gets the last prior study (last). Grey: the three baselines of
Table~\ref{tab:rlm} with the highest average; they and the rules v2 rows
repeat that table. Bottom: the same agent with the continuation of
Sec.~\ref{sec:suppl_continued} as its checkpoint. No bold: rows differ in
inputs, and the text compares them through paired differences.}
\label{tab:rlm_v3}
\resizebox{\linewidth}{!}{\begin{tabular}{l cccccccccc}
\toprule
Method & Rules & Loc. & Priors & Avg. & CRIMSON & GREEN & CREPE$\downarrow$ & SRR-BERT & CXRFEScore & CXR-BERT \\
\midrule
\multicolumn{11}{l}{\textit{Baselines, highest averages of Table~\ref{tab:rlm}}} \\
\textcolor{gray}{MAIRA-2~\cite{bannur2024maira} (frontal, lateral, sections, last prior image and report)} & \textcolor{gray}{--} & \textcolor{gray}{--} & \textcolor{gray}{last} & \textcolor{gray}{\pmv{59.2}{1.0}} & \textcolor{gray}{\pmv{0.131}{.039}} & \textcolor{gray}{\pmv{41.5}{1.7}} & \textcolor{gray}{\pmv{7.58}{.17}} & \textcolor{gray}{\pmv{56.4}{1.5}} & \textcolor{gray}{\pmv{72.9}{.9}} & \textcolor{gray}{\pmv{78.7}{2.2}} \\
\textcolor{gray}{CheXagent~\cite{chexagent} (frontal)} & \textcolor{gray}{--} & \textcolor{gray}{--} & \textcolor{gray}{--} & \textcolor{gray}{\pmv{55.8}{.9}} & \textcolor{gray}{\pmv{0.236}{.031}} & \textcolor{gray}{\pmv{33.2}{1.6}} & \textcolor{gray}{\pmv{7.99}{.15}} & \textcolor{gray}{\pmv{55.6}{1.6}} & \textcolor{gray}{\pmv{72.9}{.8}} & \textcolor{gray}{\pmv{64.4}{2.7}} \\
\textcolor{gray}{UniRG-CXR~\cite{liu2026scaling} (frontal, sections)} & \textcolor{gray}{--} & \textcolor{gray}{--} & \textcolor{gray}{--} & \textcolor{gray}{\pmv{58.1}{.8}} & \textcolor{gray}{\pmv{0.224}{.026}} & \textcolor{gray}{\pmv{36.6}{1.3}} & \textcolor{gray}{\pmv{7.53}{.15}} & \textcolor{gray}{\pmv{53.3}{1.7}} & \textcolor{gray}{\pmv{72.6}{.8}} & \textcolor{gray}{\pmv{75.3}{2.4}} \\
\midrule
\multicolumn{11}{l}{\textit{Agent: ensemble + \ours}} \\
 & v2 & -- & -- & \pmv{57.8}{.9} & \pmv{0.136}{.042} & \pmv{33.3}{1.4} & \pmv{8.09}{.12} & \pmv{57.9}{1.8} & \pmv{70.3}{.7} & \pmv{82.7}{1.6} \\
 & v2 & -- & all & \pmv{59.9}{.8} & \pmv{0.212}{.040} & \pmv{37.4}{1.3} & \pmv{7.99}{.12} & \pmv{59.2}{1.7} & \pmv{72.2}{.7} & \pmv{83.5}{1.6} \\
 & v3 & -- & all & \pmv{60.4}{.9} & \pmv{0.218}{.037} & \pmv{39.0}{1.5} & \pmv{7.98}{.13} & \pmv{58.7}{1.7} & \pmv{72.2}{.7} & \pmv{85.0}{1.3} \\
 & v3 & yes & -- & \pmv{59.1}{.8} & \pmv{0.201}{.038} & \pmv{35.3}{1.5} & \pmv{8.01}{.12} & \pmv{56.9}{1.7} & \pmv{71.6}{.7} & \pmv{83.9}{1.6} \\
 & v3 & yes & all & \pmv{60.8}{.8} & \pmv{0.205}{.039} & \pmv{39.0}{1.6} & \pmv{8.00}{.13} & \pmv{60.2}{1.7} & \pmv{72.5}{.6} & \pmv{86.0}{1.2} \\
\midrule
\multicolumn{11}{l}{\textit{Agent: ensemble + continuation (Sec.~\ref{sec:suppl_continued})}} \\
 & v3 & yes & -- & \pmv{59.1}{.8} & \pmv{0.189}{.037} & \pmv{34.3}{1.5} & \pmv{8.07}{.13} & \pmv{58.3}{1.7} & \pmv{71.5}{.7} & \pmv{85.0}{1.3} \\
 & v3 & yes & all & \pmv{60.2}{.8} & \pmv{0.189}{.036} & \pmv{37.9}{1.2} & \pmv{7.96}{.13} & \pmv{59.1}{1.7} & \pmv{72.5}{.7} & \pmv{85.6}{1.2} \\
\bottomrule
\end{tabular}
}
\end{table*}

\mysection{What each tool calls present.}
Sec.~\ref{sec:rlm} compares the findings each tool reports as present with the
references of the 100 studies. The references are the report labels of each
study's report (Sec.~\ref{sec:suppl_cxr79}) at definitely or likely present,
over the 78 finding classes (\textit{no finding} excluded). \ours answers
\texttt{Is \{finding\} present?} for all 78, and a finding counts as called
when its verdict is definitely or likely present; the ensemble calls the
findings it accepts at its F1 thresholds. Precision is the share of called
findings in the references, recall the share of reference findings called,
both pooled over studies; the per-study counts are averages over the 100
studies.

\begin{figure*}[t]
\centering
\begin{minipage}[t]{0.31\textwidth}\vspace{0pt}\setlength{\fboxsep}{3pt}\fcolorbox{black!25}{black!2}{\begin{minipage}{\dimexpr\linewidth-2\fboxsep-2\fboxrule\relax}\scriptsize\raggedright\textbf{What the agent gets}\par\smallskip {\color{black!55}\tiny Images: not shown to the agent}\par\begin{minipage}[b]{0.48\linewidth}\centering\includegraphics[width=\linewidth,height=3.1cm,keepaspectratio]{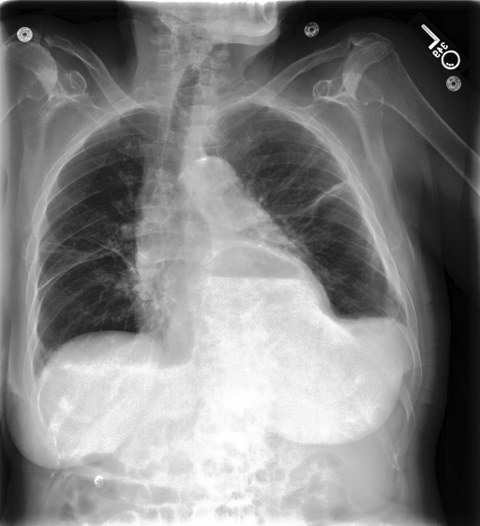}\end{minipage}\hfill\begin{minipage}[b]{0.48\linewidth}\centering\includegraphics[width=\linewidth,height=3.1cm,keepaspectratio]{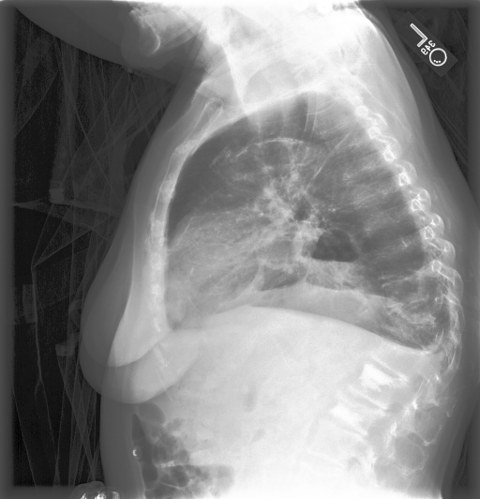}\end{minipage}\par\smallskip \textit{Comparison:} \_\_\_ chest radiograph.\par\smallskip 1 prior report; the agent opened the most recent.\end{minipage}}\end{minipage}\hfill\begin{minipage}[t]{0.67\textwidth}\vspace{0pt}\setlength{\fboxsep}{3pt}\fcolorbox{black!25}{black!2}{\begin{minipage}{\dimexpr\linewidth-2\fboxsep-2\fboxrule\relax}\scriptsize\raggedright\textbf{What the agent does (one line of its code per turn)}\par\smallskip \textbf{Turn 1} reads the inputs: {\ttfamily\tiny print(json.dumps(patient\_info, indent=2))}\par \textbf{Turn 2} opens prior reports (fails: syntax error): {\ttfamily\tiny print(prior\_report\_at(index=0))}\par \textbf{Turn 3} opens prior reports: {\ttfamily\tiny print(prior\_report\_at(index=0))}\par \textbf{Turn 4} calls the tool: {\ttfamily\tiny print(ens\_fcrg())}\par \textbf{Turn 5} prints its draft to check it (fails: syntax error): {\ttfamily\tiny print("FINDINGS:", "PA and lateral views of the chest. There is a l...}\par \textbf{Turn 6} prints its draft to check it: {\ttfamily\tiny print("FINDINGS:", f)}\par \textbf{Turn 7} revises the report and submits it: {\ttfamily\tiny answer["ready"] = True}\par\smallskip\textbf{Prior report (excerpt):} ``Moderate cardiomegaly and large hiatus hernia are bigger today than they were in \_\_\_.''\par\smallskip\textbf{Tool output} (\texttt{ens\_fcrg()}, condensed):\par {\renewcommand{\arraystretch}{0.95}\setlength{\tabcolsep}{2pt}\tiny\begin{tabular}{@{}p{0.27\linewidth}r p{0.62\linewidth}@{}}\textbf{Ensemble finding} & \textbf{margin} & \textbf{\ours} \\ Hiatal hernia & +6.9 & \textit{definitely present}: There is a large retrocardiac herniation through the esophageal hiatus. \\ Hernia & +6.2 & \textit{definitely present}: There is a large hiatal hernia. \\ Lung opacity & +3.1 & \textit{definitely present}: There are bilateral linear opacities and a retrocardiac opacity. \\ Atelectasis & +2.5 & \textit{definitely present}: There is volume loss and increased opacity in the left lower lung. \\ Vertebral compression fracture & +1.5 & \textit{definitely present}: There are multiple compression deformities of the thoracic and lumbar vertebral bodies. \\ Pleural effusion & +1.3 & \textit{definitely present}: There is a small left pleural effusion. \\ Lobar atelectasis & +0.9 & \textit{definitely present}: There is volume loss and opacification in the left lower lung zone. \\ Bone fracture & +0.8 & \textit{definitely present}: There are multiple compression deformities of the thoracic vertebral bodies. \\ Focal pulmonary scarring & +0.6 & \textit{definitely present}: There are bilateral linear opacities representing atelectasis and scarring. \\ Aortic calcification & +0.5 & \textit{definitely present}: There is calcification along the contour of the thoracic aorta. \\ \multicolumn{3}{@{}l}{\textcolor{black!60}{\textit{rejected, closest to the threshold:}}} \\ \textcolor{black!60}{Enlarged cardiomediastinal silhouette} & \textcolor{black!60}{-0.0} & \textcolor{black!60}{\textit{definitely present}: The cardiac silhouette is enlarged.} \textcolor[HTML]{2E7D32}{\ding{51} reported} \\ \textcolor{black!60}{Enlarged cardiac silhouette} & \textcolor{black!60}{-0.1} & \textcolor{black!60}{\textit{definitely present}: The cardiac silhouette is enlarged.} \textcolor[HTML]{2E7D32}{\ding{51} reported} \\ \textcolor{black!60}{Calcification} & \textcolor{black!60}{-0.2} & \textcolor{black!60}{\textit{definitely present}: There is calcification of the aortic arch.} \textcolor[HTML]{2E7D32}{\ding{51} reported} \\ \textcolor{black!60}{Radiographic osteopenia} & \textcolor{black!60}{-0.4} & \textcolor{black!60}{\textit{definitely present}: There is diffuse reduction in osseous radiodensity throughout the visualized skeleton.} \textcolor[HTML]{C62828}{\ding{55} not reported} \\ \textcolor{black!60}{Aortic tortuosity/elongation} & \textcolor{black!60}{-0.8} & \textcolor{black!60}{\textit{definitely present}: The thoracic aorta is tortuous and elongated.} \textcolor[HTML]{C62828}{\ding{55} not reported} \\\end{tabular}}\par\smallskip\textbf{Agent's reasoning before submitting (excerpt):} ``\textit{Cardiac silhouette moderately enlarged, similar to prior --- the ensemble rejected 'enlarged cardiac silhouette' ($-$0.1, $-$0.0), but the prior report documented moderate cardiomegaly 'bigger today than in \_\_\_'. The instructions say do not negate cardiomegaly unless a question arises; ...}''\end{minipage}}\end{minipage}\par\medskip\begin{minipage}[t]{0.325\textwidth}\vspace{0pt}\setlength{\fboxsep}{3pt}\fcolorbox{black!25}{black!2}{\begin{minipage}{\dimexpr\linewidth-2\fboxsep-2\fboxrule\relax}\scriptsize\raggedright\textbf{Reference report}\par\smallskip Cardiomediastinal contours are stable in appearance with \textcolor[HTML]{2E7D32}{persistent very large hiatal hernia}.  \textcolor[HTML]{2E7D32}{Linear areas of atelectasis are present in both mid lung regions}, and \textcolor[HTML]{2E7D32}{atelectasis is also identified in the lower lungs adjacent to the large hiatal hernia}.  No areas of consolidation are evident.  \textcolor[HTML]{2E7D32}{Small pleural effusions are present bilaterally}.  \textcolor[HTML]{E65100}{Bones are diffusely demineralized}, and \textcolor[HTML]{2E7D32}{multilevel compression deformities are present, most marked at the thoracolumbar junction and upper lumbar region}, with similar appearance in the thoracic spine to recent CT of \_\_\_.  \textcolor[HTML]{E65100}{The patient is status post vertebroplasty procedures in the upper lumbar spine}. Large hiatal hernia.  Multifocal atelectasis and small pleural effusions.\end{minipage}}\end{minipage}\hfill\begin{minipage}[t]{0.325\textwidth}\vspace{0pt}\setlength{\fboxsep}{3pt}\fcolorbox{black!25}{black!2}{\begin{minipage}{\dimexpr\linewidth-2\fboxsep-2\fboxrule\relax}\scriptsize\raggedright\textbf{Agent, rules v2}\par\smallskip PA and lateral views of the chest. There is \textcolor[HTML]{2E7D32}{a large hiatal hernia with retrocardiac herniation of stomach}. \textcolor[HTML]{2E7D32}{The left lower lobe demonstrates atelectasis with associated volume loss}\textsuperscript{1}. \textcolor[HTML]{2E7D32}{Bilateral linear opacities are present, consistent with atelectasis} and parenchymal scarring. \textcolor[HTML]{2E7D32}{A small left pleural effusion is noted}\textsuperscript{2}. \textcolor[HTML]{C62828}{The cardiac silhouette is moderately enlarged, similar to the prior examination}. \textcolor[HTML]{C62828}{The aorta is calcified}. \textcolor[HTML]{2E7D32}{Multiple compression deformities of the thoracic and lumbar vertebral bodies are seen, several appearing chronic}. No pneumothorax. 1. Large hiatal hernia. 2. Left lower lobe atelectasis with a small left pleural effusion. 3. Multiple thoracic and lumbar vertebral compression fractures, several appearing chronic.\par\smallskip{\tiny CRIMSON +0.42 \textperiodcentered{} GREEN 10.0 \textperiodcentered{} CREPE 9.40$\downarrow$ \textperiodcentered{} SRR-BERT 55.6 \textperiodcentered{} CXRFEScore 77.5 \textperiodcentered{} CXR-BERT 95.9 \textperiodcentered{} \textbf{Avg.\ 57.9}}\par{\tiny\color{black!60}\textsuperscript{1}location: Reference describes atelectasis in the lower lungs adjacent to the large hiatal hernia (bilateral/unspecified), while prediction specifies left lower lobe atelectasis. \textsuperscript{2}location: Reference reports small pleural effusions bilaterally, but prediction reports only a small left pleural effusion (right effusion not reported).}\end{minipage}}\end{minipage}\hfill\begin{minipage}[t]{0.325\textwidth}\vspace{0pt}\setlength{\fboxsep}{3pt}\fcolorbox{black!25}{black!2}{\begin{minipage}{\dimexpr\linewidth-2\fboxsep-2\fboxrule\relax}\scriptsize\raggedright\textbf{Same study, rules v1}\par\smallskip Frontal and lateral views of the chest compared to the prior chest radiograph. \textcolor[HTML]{C62828}{Lung volumes are low}. There is \textcolor[HTML]{C62828}{left basilar atelectasis} with \textcolor[HTML]{C62828}{a retrocardiac opacity; infection cannot be excluded in the correct clinical setting}. The remaining lungs are without focal consolidation, with \textcolor[HTML]{2E7D32}{bilateral linear opacities consistent with atelectasis and scarring}\textsuperscript{1}. There is \textcolor[HTML]{2E7D32}{a large hiatal hernia, again noted}. \textcolor[HTML]{2E7D32}{A small left pleural effusion may be present}\textsuperscript{2,3}. \textcolor[HTML]{C62828}{The cardiac silhouette is enlarged}. \textcolor[HTML]{C62828}{The thoracic aorta is calcified} and tortuous. \textcolor[HTML]{2E7D32}{Old-appearing compression deformities of multiple thoracic vertebral bodies are again noted}\textsuperscript{4}. No pneumothorax. 1. Left basilar atelectasis with adjacent retrocardiac opacity; infection cannot be excluded in the correct clinical setting. 2. Large hiatal hernia, again noted, with small left pleural effusion, if any. 3. Multiple old vertebral compression fractures.\par\smallskip{\tiny CRIMSON -0.29 \textperiodcentered{} GREEN 50.0 \textperiodcentered{} CREPE 9.05$\downarrow$ \textperiodcentered{} SRR-BERT 33.3 \textperiodcentered{} CXRFEScore 69.6 \textperiodcentered{} CXR-BERT 94.6 \textperiodcentered{} \textbf{Avg.\ 53.8}}\par{\tiny\color{black!60}\textsuperscript{1}descriptor: Reference describes linear atelectasis in both mid lung regions; prediction describes bilateral linear opacities consistent with atelectasis and scarring (adds scarring not mentioned in reference). \textsuperscript{2}location: Reference describes small pleural effusions bilaterally, but prediction limits the effusion to the left. \textsuperscript{3}certainty: Reference states pleural effusions are present, while prediction hedges with 'may be present.' \textsuperscript{4}location: Reference describes multilevel compression deformities most marked at the thoracolumbar junction and upper lumbar region (and also thoracic), while prediction only mentions multiple thoracic vertebral body compression deformities.}\end{minipage}}\end{minipage}

\caption{\textbf{One run of ``Agent: ensemble + \ours\ (rules v2) + prior
reports''} (Table~\ref{tab:rlm}), summarized from its logs. The study was chosen
by a rule. We kept the \agentEligible studies where (i) the agent opened a prior
report, and (ii) rules v1 reported a finding the ensemble had rejected and
CRIMSON judged false, while rules v2 left it out (here,
\agentContrastFinding). Of these, this is the study whose per-study average is
closest to the run's median (\agentStudyAvg against \agentMedianAvg; percentile
\agentPercentile). Reports are colored by CRIMSON's own finding-level analysis:
\textcolor[HTML]{2E7D32}{green} matched, \textcolor[HTML]{C62828}{red} a false
finding, \textcolor[HTML]{E65100}{orange} a reference finding the report
misses; superscripts mark attribute errors, explained below each report.
Metrics are this study's; Avg.\ averages the six on a 0--100 scale, as in
Table~\ref{tab:rlm}. Rules v1 reported \agentContrastFinding
because \ours called it present; rules v2 leave such findings out unless the
indication, history, or a prior report supports them. Margins are shown as the tool prints them, to one
decimal ($-$0.0: just below the threshold). Rejected findings that the agent
still reported are marked in the tool output; the reasoning excerpt is the agent's last remark on
one of them.}
\label{fig:agent_trajectory}
\end{figure*}

\begin{figure*}[t]
\centering
\begin{minipage}[t]{0.31\textwidth}\vspace{0pt}\setlength{\fboxsep}{3pt}\fcolorbox{black!25}{black!2}{\begin{minipage}{\dimexpr\linewidth-2\fboxsep-2\fboxrule\relax}\scriptsize\raggedright\textbf{What the agent gets}\par\smallskip {\color{black!55}\tiny Images: not shown to the agent}\par\begin{minipage}[b]{0.48\linewidth}\centering\includegraphics[width=\linewidth,height=3.1cm,keepaspectratio]{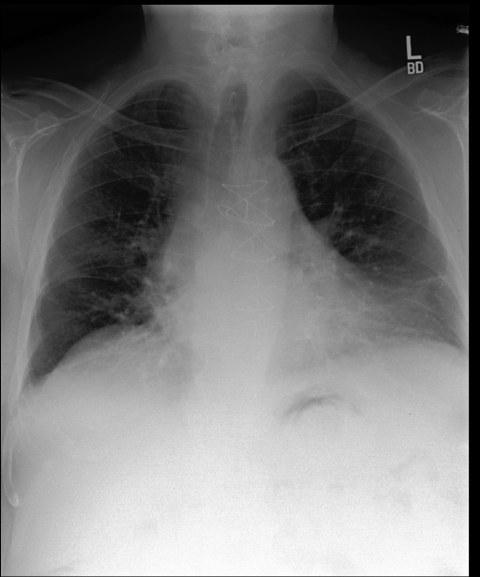}\end{minipage}\hfill\begin{minipage}[b]{0.48\linewidth}\centering\includegraphics[width=\linewidth,height=3.1cm,keepaspectratio]{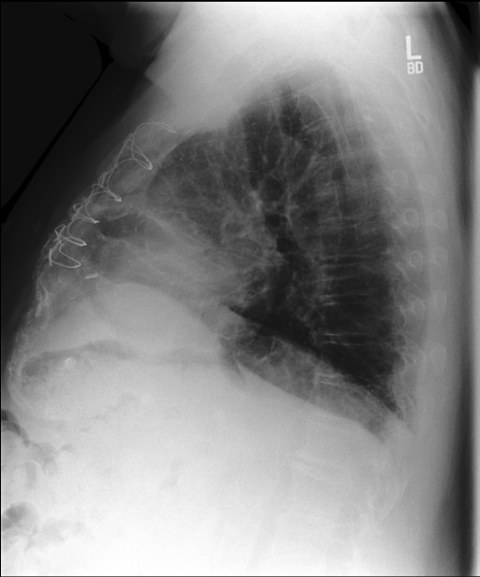}\end{minipage}\par\smallskip \textit{History:} Hyperglycemia and abdominal pain.  History of renal transplant.\par \textit{Comparison:} \_\_\_.\par \textit{Technique:} Chest, PA and lateral.\par\smallskip 1 prior report; the agent opened the most recent.\end{minipage}}\end{minipage}\hfill\begin{minipage}[t]{0.67\textwidth}\vspace{0pt}\setlength{\fboxsep}{3pt}\fcolorbox{black!25}{black!2}{\begin{minipage}{\dimexpr\linewidth-2\fboxsep-2\fboxrule\relax}\scriptsize\raggedright\textbf{What the agent does (one line of its code per turn)}\par\smallskip \textbf{Turn 1} reads the inputs: {\ttfamily\tiny print(json.dumps(patient\_info, indent=2))}\par \textbf{Turn 2} opens prior reports: {\ttfamily\tiny print(prior\_report\_at(index=0))}\par \textbf{Turn 3} calls the tool: {\ttfamily\tiny print(ens\_fcrg())}\par \textbf{Turn 4} prints its draft to check it: {\ttfamily\tiny print("FINDINGS:")}\par \textbf{Turn 5} submits the report: {\ttfamily\tiny "ready": True,}\par\smallskip\textbf{Prior report (excerpt):} ``There is minimal blunting of the right costophrenic angle, although no definite pleural effusion is seen on the lateral view.''\par\smallskip\textbf{Tool output} (\texttt{ens\_fcrg()}, condensed):\par {\renewcommand{\arraystretch}{0.95}\setlength{\tabcolsep}{2pt}\tiny\begin{tabular}{@{}p{0.27\linewidth}r p{0.62\linewidth}@{}}\textbf{Ensemble finding} & \textbf{margin} & \textbf{\ours} \\ Lung opacity & +2.5 & \textit{definitely present}: There is mild pulmonary edema and bibasilar atelectasis. \\ Support device present & +2.3 & \textit{definitely present}: There are sternotomy wires and surgical clips in the mediastinum. \\ Sternotomy wires & +1.8 & \textit{definitely present}: Metallic sternotomy closure wires are visible in the midline of the chest. \\ Atelectasis & +1.7 & \textit{definitely present}: There is minimal bibasilar opacity. \\ Low lung volume & +1.6 & \textit{definitely present}: The lung volumes are low. \\ Enlarged cardiomediastinal silhouette & +0.6 & \textit{definitely present}: The cardiac silhouette is enlarged. \\ Aortic calcification & +0.6 & \textit{definitely present}: There is calcific density localized to the contour of the thoracic aorta. \\ Enlarged cardiac silhouette & +0.6 & \textit{definitely present}: The cardiac silhouette is enlarged. \\ Calcification & +0.5 & \textit{definitely present}: There is calcification of the aortic arch. \\ Focal pulmonary scarring & +0.3 & \textit{definitely present}: In the left lung base there is a linear opacity. \\ Pulmonary vascular congestion & +0.2 & \textit{definitely present}: There is cephalization of the pulmonary vessels. \\ Degenerative osseous change & +0.0 & \textit{definitely present}: There are degenerative changes of the thoracic spine. \\ \multicolumn{3}{@{}l}{\textcolor{black!60}{\textit{rejected, closest to the threshold:}}} \\ \textcolor{black!60}{Pneumonia} & \textcolor{black!60}{-0.9} & \textcolor{black!60}{\textit{definitely absent}: There is no focal consolidation.} \\ \textcolor{black!60}{Enlarged pulmonary artery} & \textcolor{black!60}{-1.2} & \textcolor{black!60}{\textit{definitely present}: The central pulmonary arterial contours are prominent.} \textcolor[HTML]{C62828}{\ding{55} not reported} \\ \textcolor{black!60}{Costophrenic angle blunting} & \textcolor{black!60}{-1.3} & \textcolor{black!60}{\textit{definitely present}: There is blunting of the bilateral costophrenic sulci.} \textcolor[HTML]{C62828}{\ding{55} not reported} \\ \textcolor{black!60}{Pulmonary edema} & \textcolor{black!60}{-1.3} & \textcolor{black!60}{\textit{definitely present}: There is interstitial prominence and vascular congestion.} \textcolor[HTML]{C62828}{\ding{55} not reported} \\ \textcolor{black!60}{Pleural thickening} & \textcolor{black!60}{-1.5} & \textcolor{black!60}{\textit{definitely present}: There is bilateral pleural thickening.} \textcolor[HTML]{C62828}{\ding{55} not reported} \\\end{tabular}}\par\smallskip\textbf{Agent's reasoning before submitting (excerpt):} ``\textit{Enlarged pulmonary artery (-1.2) --- but \ours says definitely present (central PA prominent). Rule: do not report rejected finding unless indication/history/prior supports it. Not supported --- skip.}''\end{minipage}}\end{minipage}\par\medskip\begin{minipage}[t]{0.49\textwidth}\vspace{0pt}\setlength{\fboxsep}{3pt}\fcolorbox{black!25}{black!2}{\begin{minipage}{\dimexpr\linewidth-2\fboxsep-2\fboxrule\relax}\scriptsize\raggedright\textbf{Reference report}\par\smallskip The patient is \textcolor[HTML]{2E7D32}{status post sternotomy and probably coronary artery bypass graft surgery}.  \textcolor[HTML]{2E7D32}{The heart is mildly enlarged}.  The mediastinal and hilar contours appear unchanged, including \textcolor[HTML]{E65100}{a prominent left-sided epicardial fat pad}.  \textcolor[HTML]{2E7D32}{The lung volumes are low}.  \textcolor[HTML]{2E7D32}{Streaky lingular opacity suggesting minor atelectasis or scarring appears unchanged}.  \textcolor[HTML]{E65100}{Minimal blunting of the right costophrenic sulcus is more suggestive of similar slight atelectatic change, less likely persistent trace pleural effusion}.  There has been no significant change. Stable appearance of the chest.

No evidence of acute disease.\end{minipage}}\end{minipage}\hfill\begin{minipage}[t]{0.49\textwidth}\vspace{0pt}\setlength{\fboxsep}{3pt}\fcolorbox{black!25}{black!2}{\begin{minipage}{\dimexpr\linewidth-2\fboxsep-2\fboxrule\relax}\scriptsize\raggedright\textbf{Agent, rules v2}\par\smallskip PA and lateral views of the chest are compared with the prior examination. \textcolor[HTML]{2E7D32}{The lung volumes are low}, with \textcolor[HTML]{C62828}{bibasilar atelectasis} and \textcolor[HTML]{2E7D32}{a linear opacity at the left lung base}\textsuperscript{1,2,3}. \textcolor[HTML]{C62828}{Mild pulmonary vascular congestion is present}. No focal consolidation, pleural effusion, or pneumothorax is identified. \textcolor[HTML]{2E7D32}{The cardiac silhouette is enlarged}. There is \textcolor[HTML]{C62828}{calcification along the contour of the thoracic aorta}. The patient is \textcolor[HTML]{2E7D32}{status post median sternotomy, with sternal wires and mediastinal surgical clips as previously noted}. \textcolor[HTML]{C62828}{Mild degenerative changes of the thoracic spine}. 1. Low lung volumes with bibasilar atelectasis; no focal consolidation, pleural effusion, or pneumothorax. 2. Enlarged cardiac silhouette with mild pulmonary vascular congestion. 3. Status post median sternotomy with sternal wires.\par\smallskip{\tiny CRIMSON +0.07 \textperiodcentered{} GREEN 22.2 \textperiodcentered{} CREPE 8.97$\downarrow$ \textperiodcentered{} SRR-BERT 25.0 \textperiodcentered{} CXRFEScore 62.2 \textperiodcentered{} CXR-BERT 81.5 \textperiodcentered{} \textbf{Avg.\ 47.4}}\par{\tiny\color{black!60}\textsuperscript{1}location: Reference opacity is in the lingula, while predicted places the linear opacity at the left lung base (different region). \textsuperscript{2}certainty: Reference hedges with 'suggesting' minor atelectasis or scarring; predicted states the opacity without similar hedging/etiology. \textsuperscript{3}temporal: Reference notes the lingular opacity appears unchanged; predicted does not state stability.}\end{minipage}}\end{minipage}

\caption{\textbf{A failure case} of the same run, chosen by a rule: the study
whose per-study average is closest to the run's 10th percentile
(\agentFailureAvg against \agentFailurePTen; percentile
\agentFailurePercentile), with no other condition. Layout and colors as in
Fig.~\ref{fig:agent_trajectory}.}
\label{fig:agent_failure}
\end{figure*}

\mysection{Rules v3: the full ensemble output and location descriptions.}
Three further runs on the same 100 studies (Table~\ref{tab:rlm_v3}) change two
things. First, the ensemble's output names every finding it scores: after the
accepted findings and the five rejections closest to their thresholds, it lists
all other findings, grouped by region, as rejected further below their
thresholds, so the agent can tell a confident rejection from a finding the
ensemble does not cover. Rules v3 add to rules v2 that such a finding is absent
and that any description stating it is ignored. Second, the tool also returns
\ours's \agrg descriptions of \agrgAgentNLocations locations (\agrgAgentLocations),
chosen on validation only. Over all \agrgAgentPairs annotated study-location
pairs of the validation splits of the four datasets, a location needs at least
\agrgAgentMinPairs pairs whose reference describes it as abnormal and at least
\agrgAgentMinPairs described as normal (\agrgAgentEligible of
\agrgAgentCandidates location names do), and at most \agrgAgentMaxClaims of its
normal pairs described as abnormal (all \agrgAgentPassClaims pass), judged as in
Sec.~\ref{sec:suppl_agrg_eval}; the \agrgAgentNLocations with the highest
sensitivity (the share of abnormal pairs described as abnormal) times
CXRFEScore on abnormal pairs are kept. Rules v3 use a location description only
to add detail (side, extent, device position) to a finding the ensemble accepts
or a prior report states, with two exceptions: a specifically described device
whose class the ensemble rejects near its threshold may be reported, and a
normal description may supply a normal statement for a region where nothing is
reported; an abnormality that only a description states, or
that the ensemble rejects further below its threshold, is left out. Like rules
v2, rules v3 were written after we had inspected the earlier runs on these
studies.

With prior reports, the full list alone changes the average by
\rlmVThreeDiffList (95\% interval \rlmVThreeDiffListCI, paired over the
studies), and the location descriptions on top of it by \rlmVThreeDiffAgrg
(\rlmVThreeDiffAgrgCI); CRIMSON does not change measurably with the
descriptions (\rlmVThreeDiffAgrgCrimson, \rlmVThreeDiffAgrgCrimsonCI). Without
prior reports we ran only the two changes together: they raise the average
over rules v2 by \rlmVThreeDiffBothNoPrior (\rlmVThreeDiffBothNoPriorCI;
CRIMSON \rlmVThreeDiffBothNoPriorCrimson, CXRFEScore
\rlmVThreeDiffBothNoPriorCxrfe). With prior reports, the two together change
it by \rlmVThreeDiffBothPrior (\rlmVThreeDiffBothPriorCI). Of these four
changes in the average, only the one without prior reports has an interval
that excludes zero.
The agent with both and prior reports is \rlmVThreeDiffVsMaira
(\rlmVThreeDiffVsMairaCI) above MAIRA-2 with the last prior study, an interval
that contains zero. Metric by metric (Table~\ref{tab:rlm_v3}), the agent leads on
SRR-BERT and CXR-BERT; MAIRA-2 keeps a higher GREEN, CheXagent and UniRG-CXR a
higher CRIMSON, and all three baselines a lower (better) CREPE and a slightly
higher CXRFEScore.

\mysection{Two trajectories.}
Figures~\ref{fig:agent_trajectory} and~\ref{fig:agent_failure} follow the
agent with the ensemble, \ours, and prior reports (rules v2,
Table~\ref{tab:rlm}) through
one study each, summarized from its logs: what it receives, one line of its
code per turn, the tool output, its reasoning on a finding the ensemble rejected
but \ours called present, and its report next to the reference, colored by
CRIMSON's finding-level analysis. Both studies are chosen by a rule. In the
typical case (Fig.~\ref{fig:agent_trajectory}), rules v2 keep out a rejected
finding that rules v1 reported, and the prior report lets the agent keep a
rejected cardiomegaly, which CRIMSON counts as false here, since the reference
does not mention heart size. In the failure case
(Fig.~\ref{fig:agent_failure}), three of the agent's four false findings come
from findings the ensemble accepted with small margins (at most $+$0.6), the
fourth from atelectasis, accepted at $+$1.7. The agent also leaves out
costophrenic angle blunting, which the ensemble rejects near its threshold but
\ours calls present and the prior report states, so rules v2 would have
allowed it; the reference reports it.

\section{Extended results}
\label{sec:suppl_results}
Table~\ref{tab:grg_full} gives every grounded-report metric per dataset.
Table~\ref{tab:val_selection} gives the validation-probe scores behind the
choice of \ours among the three paper runs (Sec.~\ref{sec:suppl_impl}).

\begin{table*}[t]
\centering
\caption{\textbf{Grounded report generation, every metric} (compact version in
Table~\ref{tab:grg}). Grey rows are ablations of \ours\
(Sec.~\ref{sec:ablations}) and are not ranked: \textit{w/ adaptive split}
reweights the normal/abnormal split of \grg training draws instead of fixing it
at one half; \textit{w/ MG 1.5 init.} starts from MedGemma~1.5~\cite{medgemma15}
instead of CURE. A black line separates datasets; a gray line separates baselines from
our runs. Hybrid averages the normal and abnormal means of CXRFEScore,
CXR-BERT, and SRR-BERT, averages unboxed and boxed IoU, and averages those two.
Unboxed IoU is $1$ when neither side has a box and $0$ when the model draws a
box on a report with none; boxed IoU uses only reports with a gold box. Normal
means the only finding bin is ``no finding''. PadChest-GR has \grgPadNormal
normal and \grgPadAbnormal abnormal reports; \grgPadAbnormalUnboxed of the
abnormal reports have no gold box and count as unboxed. VinDr-CXR has
\grgVindrNormal normal and \grgVindrAbnormal abnormal reports, and every normal
report is unboxed. SRR-BERT is the support-weighted label F1; on normal reports
it is essentially the No Finding label, so extra findings do not lower it.
Macro Avg.\ is the unweighted mean of the two datasets; its spread combines the
two bootstrap deviations. \textbf{Bold}: best per section and column among
the ranked rows;
\underline{underlined}: second best.}
\label{tab:grg_full}
\resizebox{\textwidth}{!}{\setlength{\tabcolsep}{1.2pt}
\footnotesize
\begin{tabular}{l c c c c c c c c c}
\toprule
\multirow{2}{*}{Model} & \multirow{2}{*}{Hybrid} & \multicolumn{2}{c}{IoU} & \multicolumn{3}{c}{Normal} & \multicolumn{3}{c}{Abnormal} \\
\cmidrule(lr){3-4} \cmidrule(lr){5-7} \cmidrule(lr){8-10}
 &  & Unboxed & Boxed & CXRFEScore & CXR-BERT & SRR-BERT & CXRFEScore & CXR-BERT & SRR-BERT \\
\midrule
\multicolumn{10}{l}{\textit{PadChest-GR~\cite{padchest-gr} ($n=915$; normal $291$, abnormal $624$)}} \\
MAIRA-2~\cite{bannur2024maira} & \pmv{\textbf{0.606}}{.008} & \pmv{\textbf{0.865}}{.020} & \pmv{\underline{0.266}}{.012} & \pmv{\textbf{0.862}}{.014} & \pmv{\textbf{0.482}}{.027} & \pmv{\textbf{0.957}}{.015} & \pmv{\textbf{0.505}}{.012} & \pmv{\textbf{0.534}}{.013} & \pmv{\textbf{0.537}}{.013} \\
CURE~\cite{messina2026cure} & \pmv{0.545}{.010} & \pmv{0.698}{.027} & \pmv{\textbf{0.276}}{.011} & \pmv{0.767}{.018} & \pmv{0.415}{.026} & \pmv{\underline{0.949}}{.015} & \pmv{\underline{0.478}}{.011} & \pmv{\underline{0.491}}{.014} & \pmv{\underline{0.513}}{.012} \\
\arrayrulecolor{black!35}\cmidrule(lr){1-10}\arrayrulecolor{black}
\ours & \pmv{\underline{0.575}}{.008} & \pmv{\underline{0.862}}{.019} & \pmv{0.221}{.010} & \pmv{\underline{0.810}}{.018} & \pmv{\underline{0.471}}{.027} & \pmv{0.942}{.016} & \pmv{0.437}{.012} & \pmv{0.489}{.015} & \pmv{0.503}{.013} \\
\textcolor{gray}{\quad\textit{w/ adaptive split}} & \textcolor{gray}{\pmv{0.572}{.008}} & \textcolor{gray}{\pmv{0.810}{.022}} & \textcolor{gray}{\pmv{0.252}{.011}} & \textcolor{gray}{\pmv{0.808}{.017}} & \textcolor{gray}{\pmv{0.470}{.026}} & \textcolor{gray}{\pmv{0.949}{.015}} & \textcolor{gray}{\pmv{0.454}{.011}} & \textcolor{gray}{\pmv{0.496}{.014}} & \textcolor{gray}{\pmv{0.501}{.013}} \\
\textcolor{gray}{\quad\textit{w/ MG 1.5 init., adaptive split}} & \textcolor{gray}{\pmv{0.583}{.008}} & \textcolor{gray}{\pmv{0.849}{.020}} & \textcolor{gray}{\pmv{0.236}{.011}} & \textcolor{gray}{\pmv{0.837}{.016}} & \textcolor{gray}{\pmv{0.476}{.026}} & \textcolor{gray}{\pmv{0.944}{.015}} & \textcolor{gray}{\pmv{0.465}{.011}} & \textcolor{gray}{\pmv{0.522}{.014}} & \textcolor{gray}{\pmv{0.503}{.013}} \\
\midrule
\multicolumn{10}{l}{\textit{VinDr-CXR~\cite{vindrcxr} ($n=316$; normal $216$, abnormal $100$)}} \\
MAIRA-2~\cite{bannur2024maira} & \pmv{\underline{0.528}}{.010} & \pmv{\underline{0.829}}{.026} & \pmv{0.280}{.020} & \pmv{\underline{0.776}}{.006} & \pmv{0.317}{.014} & \pmv{\textbf{1.000}}{.000} & \pmv{0.291}{.017} & \pmv{0.377}{.033} & \pmv{0.254}{.020} \\
CURE~\cite{messina2026cure} & \pmv{0.450}{.013} & \pmv{0.486}{.034} & \pmv{\underline{0.287}}{.018} & \pmv{0.631}{.023} & \pmv{\underline{0.453}}{.018} & \pmv{\underline{0.967}}{.009} & \pmv{\underline{0.324}}{.018} & \pmv{\underline{0.420}}{.033} & \pmv{\underline{0.283}}{.022} \\
\arrayrulecolor{black!35}\cmidrule(lr){1-10}\arrayrulecolor{black}
\ours & \pmv{\textbf{0.736}}{.012} & \pmv{\textbf{0.981}}{.009} & \pmv{\textbf{0.333}}{.024} & \pmv{\textbf{0.976}}{.012} & \pmv{\textbf{0.989}}{.006} & \pmv{\textbf{1.000}}{.000} & \pmv{\textbf{0.642}}{.039} & \pmv{\textbf{0.647}}{.037} & \pmv{\textbf{0.630}}{.020} \\
\textcolor{gray}{\quad\textit{w/ adaptive split}} & \textcolor{gray}{\pmv{0.739}{.012}} & \textcolor{gray}{\pmv{0.940}{.016}} & \textcolor{gray}{\pmv{0.357}{.022}} & \textcolor{gray}{\pmv{0.923}{.021}} & \textcolor{gray}{\pmv{0.943}{.016}} & \textcolor{gray}{\pmv{0.998}{.002}} & \textcolor{gray}{\pmv{0.741}{.028}} & \textcolor{gray}{\pmv{0.720}{.032}} & \textcolor{gray}{\pmv{0.648}{.018}} \\
\textcolor{gray}{\quad\textit{w/ MG 1.5 init., adaptive split}} & \textcolor{gray}{\pmv{0.736}{.012}} & \textcolor{gray}{\pmv{0.907}{.020}} & \textcolor{gray}{\pmv{0.381}{.023}} & \textcolor{gray}{\pmv{0.883}{.025}} & \textcolor{gray}{\pmv{0.912}{.020}} & \textcolor{gray}{\pmv{1.000}{.000}} & \textcolor{gray}{\pmv{0.768}{.024}} & \textcolor{gray}{\pmv{0.758}{.027}} & \textcolor{gray}{\pmv{0.642}{.017}} \\
\midrule
\multicolumn{10}{l}{\textit{Macro Avg.\ (PadChest-GR and VinDr-CXR)}} \\
MAIRA-2~\cite{bannur2024maira} & \pmv{\underline{0.567}}{.006} & \pmv{\underline{0.847}}{.016} & \pmv{0.273}{.012} & \pmv{\underline{0.819}}{.007} & \pmv{0.399}{.015} & \pmv{\textbf{0.979}}{.008} & \pmv{0.398}{.011} & \pmv{\underline{0.455}}{.018} & \pmv{0.396}{.012} \\
CURE~\cite{messina2026cure} & \pmv{0.497}{.008} & \pmv{0.592}{.022} & \pmv{\textbf{0.281}}{.011} & \pmv{0.699}{.014} & \pmv{\underline{0.434}}{.016} & \pmv{0.958}{.009} & \pmv{\underline{0.401}}{.011} & \pmv{\underline{0.455}}{.018} & \pmv{\underline{0.398}}{.012} \\
\arrayrulecolor{black!35}\cmidrule(lr){1-10}\arrayrulecolor{black}
\ours & \pmv{\textbf{0.655}}{.007} & \pmv{\textbf{0.922}}{.011} & \pmv{\underline{0.277}}{.013} & \pmv{\textbf{0.893}}{.011} & \pmv{\textbf{0.730}}{.014} & \pmv{\underline{0.971}}{.008} & \pmv{\textbf{0.539}}{.020} & \pmv{\textbf{0.568}}{.020} & \pmv{\textbf{0.566}}{.012} \\
\textcolor{gray}{\quad\textit{w/ adaptive split}} & \textcolor{gray}{\pmv{0.655}{.007}} & \textcolor{gray}{\pmv{0.875}{.014}} & \textcolor{gray}{\pmv{0.304}{.012}} & \textcolor{gray}{\pmv{0.866}{.013}} & \textcolor{gray}{\pmv{0.707}{.015}} & \textcolor{gray}{\pmv{0.973}{.008}} & \textcolor{gray}{\pmv{0.598}{.015}} & \textcolor{gray}{\pmv{0.608}{.017}} & \textcolor{gray}{\pmv{0.575}{.011}} \\
\textcolor{gray}{\quad\textit{w/ MG 1.5 init., adaptive split}} & \textcolor{gray}{\pmv{0.660}{.007}} & \textcolor{gray}{\pmv{0.878}{.014}} & \textcolor{gray}{\pmv{0.308}{.013}} & \textcolor{gray}{\pmv{0.860}{.015}} & \textcolor{gray}{\pmv{0.694}{.017}} & \textcolor{gray}{\pmv{0.972}{.008}} & \textcolor{gray}{\pmv{0.617}{.013}} & \textcolor{gray}{\pmv{0.640}{.015}} & \textcolor{gray}{\pmv{0.572}{.011}} \\
\bottomrule
\end{tabular}
}
\end{table*}

\begin{table*}[t]
\centering
\caption{\textbf{Validation-probe scores of the three paper runs.} All three
are scored on the same probe (Sec.~\ref{sec:suppl_curriculum}). \textit{Top:} each
node at the run's best checkpoint; a group is the unweighted mean of its
children (\fcrg over findings, \pg over datasets, each the mean of its own
leaves), and the selection score is the mean of the four groups; bold marks
the best run per row. \textit{Bottom:} the selection score at every validation
of the second training stage, whose steps are counted from its start; step 0
is the best first-stage checkpoint, from which the second stage starts
(Sec.~\ref{sec:suppl_impl}); bold marks the best checkpoint, the first
validation with the highest score.}
\label{tab:val_selection}
\small
\begin{tabular}{@{}lrccc@{}}
\toprule
Probe node & Items & \ours & \textit{w/ adaptive split} & \textit{w/ MG 1.5 init., adaptive split} \\
\midrule
\agrg & 950 & \textbf{0.677} & 0.675 & 0.670 \\
\quad Locate (IoU) & 597 & 0.637 & \textbf{0.638} & 0.621 \\
\quad Describe (CXRFEScore) & 224 & 0.714 & 0.703 & \textbf{0.727} \\
\quad Locate and describe & 129 & 0.681 & \textbf{0.686} & 0.660 \\
\fcrg (78 findings) & 936 & 0.669 & 0.666 & \textbf{0.674} \\
\pg (14 datasets) & 1,245 & \textbf{0.466} & \textbf{0.466} & 0.412 \\
\grg & 232 & \textbf{0.665} & 0.628 & 0.630 \\
\quad Abnormal reports & 192 & 0.437 & \textbf{0.453} & 0.391 \\
\quad Normal reports & 40 & \textbf{0.892} & 0.803 & 0.869 \\
\midrule
Mean of the four groups (selection) & 3,363 & \textbf{0.619} & 0.609 & 0.596 \\
Best step & & 5,000 & 5,500 & 5,500 \\
\bottomrule
\end{tabular}

\vspace{6pt}

\setlength{\tabcolsep}{3pt}
\begin{tabular}{@{}lccccccccccccc@{}}
\toprule
Step & 0 & 500 & 1,000 & 1,500 & 2,000 & 2,500 & 3,000 & 3,500 & 4,000 & 4,500 & 5,000 & 5,500 & 6,000 \\
\midrule
\ours & 0.564 & 0.599 & 0.586 & 0.600 & 0.596 & 0.591 & 0.603 & 0.596 & 0.609 & 0.612 & \textbf{0.619} & 0.618 & 0.619 \\
\textit{w/ adapt.\ split} & 0.563 & 0.601 & 0.598 & 0.595 & 0.601 & 0.592 & 0.597 & 0.605 & 0.604 & 0.605 & 0.606 & \textbf{0.609} & 0.609 \\
\textit{w/ MG 1.5, adapt.} & 0.545 & 0.566 & 0.566 & 0.559 & 0.559 & 0.557 & 0.563 & 0.582 & 0.563 & 0.592 & 0.584 & \textbf{0.596} & 0.586 \\
\bottomrule
\end{tabular}

\end{table*}

\section{Qualitative examples}
\label{sec:suppl_qual}

\newcommand{\qualpanel}[2]{%
  \begin{minipage}[t]{0.49\textwidth}
  {\small\textbf{#1}}\par\smallskip
  \begin{minipage}[t]{0.42\linewidth}\vspace{0pt}\centering\input{figures/qualitative/#2_images}\end{minipage}\hfill
  \begin{minipage}[t]{0.55\linewidth}\vspace{0pt}\input{figures/qualitative/#2_text}\end{minipage}
  \end{minipage}}
\begin{figure*}[t]
\centering
  \begin{minipage}[t]{0.49\textwidth}
  {\small\textbf{\agrg Locate and describe (\qualAgrgDataset)}}\par\smallskip
  \begin{minipage}[t]{0.42\linewidth}\vspace{0pt}\centering\input{figures/qualitative/agrg_images}\end{minipage}\hfill
  \begin{minipage}[t]{0.55\linewidth}\vspace{0pt}\input{figures/qualitative/agrg_text}\end{minipage}
  \end{minipage}\hfill
  \begin{minipage}[t]{0.49\textwidth}
  {\small\textbf{\fcrg (\qualFcrgDataset)}}\par\smallskip
  \begin{minipage}[t]{0.42\linewidth}\vspace{0pt}\centering\input{figures/qualitative/fcrg_images}\end{minipage}\hfill
  \begin{minipage}[t]{0.55\linewidth}\vspace{0pt}\input{figures/qualitative/fcrg_text}\end{minipage}
  \end{minipage}\par\medskip
  \begin{minipage}[t]{0.49\textwidth}
  {\small\textbf{\pg (\qualPgDataset)}}\par\smallskip
  \begin{minipage}[t]{0.42\linewidth}\vspace{0pt}\centering\input{figures/qualitative/pg_images}\end{minipage}\hfill
  \begin{minipage}[t]{0.55\linewidth}\vspace{0pt}\input{figures/qualitative/pg_text}\end{minipage}
  \end{minipage}\hfill
  \begin{minipage}[t]{0.49\textwidth}
  {\small\textbf{\grg (\qualGrgDataset)}}\par\smallskip
  \begin{minipage}[t]{0.42\linewidth}\vspace{0pt}\centering\input{figures/qualitative/grg_images}\end{minipage}\hfill
  \begin{minipage}[t]{0.55\linewidth}\vspace{0pt}\input{figures/qualitative/grg_text}\end{minipage}
  \end{minipage}
\caption{\textbf{One test example per task}, answered by \ours, with its
metrics in gray. Each is the example closest to the \qualPercentile
percentile of its task on the test set (for the mean of the metrics shown,
where there are two), among examples short enough to print: a quarter of the
test examples score higher. So that the panels do not repeat one topic, \fcrg
is restricted to \qualFcrgFindings (present in the reference), \agrg to the
\qualAgrgLocation, and \grg to reports with a reference box; the percentile is
taken within that restriction.
The \fcrg verdict counts as 1 when correct, 0.5 when one level off, and 0
otherwise. Boxes: reference dashed, \ours solid (orange for \agrg and \pg; one
color per sentence for \grg, reference left and \ours right: colors number the
sentences of each report, so the same color does not mark the same finding in
both).}
\label{fig:qualitative}
\end{figure*}

Fig.~\ref{fig:qualitative} shows one test example per task. For each task it
shows the example at the \qualPercentile percentile of its test scores, within
the restriction given in the caption: a good answer, with a quarter of the
test set scoring higher. Since the \agrg test subsets score Locate and
Describe separately, its Locate-and-describe example comes from \qualAgrgPool Locate-and-describe answers that we generated
on MIMIC-CXR test studies for this figure and the teaser.

The teaser
(Fig.~\ref{fig:teaser}) is chosen by a similar rule: among the 100 studies of
the agent study (Sec.~\ref{sec:suppl_agent}) that have such answers on two
views, it shows the study whose \agrg and \fcrg answers sit closest to that
percentile and whose agent report (ensemble and \ours, rules v2, no prior reports) scores
closest to the run's median. Its tool lines are the first three findings the
ensemble accepts that \ours calls present (with distinct answers), and the
report excerpt is the agent's first sentence on each of them.

At this level the Locate and phrase boxes match well, the grounded-report boxes
less so, and the text keeps the main finding (the
scoliosis, the pleural effusion). The grounded report finds the diffuse
interstitial pattern on both sides but misses the prominent hila. Not every
location is described as well. Among these \qualAgrgPool Locate-and-describe
answers, the reference names scoliosis or kyphosis for \qualSpineCurveRef
spine examples, and \ours's description names it in \qualSpineCurveNamed of
them; in the Describe test set, it does so in \qualSpineCurveTestNamed of
\qualSpineCurveTestRef. These are small samples, but they contrast with
\fcrg, which, asked about these findings directly, detects \qualSpineFcrgScoliosis of the \qualSpineFcrgScoliosisPairs test
pairs with scoliosis present and \qualSpineFcrgKyphosis of the
\qualSpineFcrgKyphosisPairs with kyphosis.

\section{Continued training}
\label{sec:suppl_continued}

After the paper's runs, we trained \ours further in four runs, to see whether
more steps, a trained vision encoder, or an adaptive share of positive examples
improve it.

\mysection{Runs.}
Each run starts from \ours and keeps its training settings
(Sec.~\ref{sec:suppl_impl}) except those in Table~\ref{tab:continued_settings}.
The \textit{control} trains the adapters for 4,000 more steps. The
\textit{vision-encoder} run also fine-tunes the vision encoder and projector in
full: the encoder's adapter is merged into its weights, which then train
directly, together with the projector, which \ours never adapted; the language
model keeps its 4-bit weights and adapter. Like the adapters, these weights
are stored in 32 bits and computed in bfloat16 (Sec.~\ref{sec:suppl_impl}).
Stored in bfloat16, most of them would not move at the encoder's learning
rates (at most $10^{-5}$, Table~\ref{tab:continued_settings}): an update that
small is below their precision.
The \textit{polarity-curriculum} run adds an adaptive share of positive
examples to the vision-encoder run. An example's polarity is whether it is
positive or negative: for \fcrg, whether the finding is present; for \agrg,
whether the location is abnormal, in Describe and in Locate and describe. In a
balanced leaf (Sec.~\ref{sec:suppl_curriculum}, Strata) the positive stratum is drawn
with probability $1/2$; this run draws it with probability $\pi_g$ for each
group $g$ (\fcrg and \agrg), and imbalanced leaves keep the $\log(1+n)$ rule.
The curriculum carries the idea of the adaptive \grg split
(Sec.~\ref{sec:suppl_curriculum}) to \fcrg and \agrg: it reweights positive
against negative examples by the same rule, but inside each balanced leaf
rather than at a level of the tree. After every validation, $\pi_g$ is
recomputed from the probe as Eq.~\ref{eq:update} with two children, clamped as
the adaptive \grg split is:
\begin{equation}
\pi_g = \min\!\Bigl(0.8,\ \max\Bigl(0.2,\ \frac{e_g^{+}}{e_g^{+} + e_g^{-}}\Bigr)\Bigr),
\end{equation}
with $e_g^{\pm} = \max(\epsilon,\, 1 - S_g^{\pm})$, where $S_g^{+}$ is the
mean, over the group's leaves with positive probe
examples, of each leaf's mean score on those examples, $S_g^{-}$ the same for
the negative examples, and $\epsilon$ is Eq.~\ref{eq:update}'s floor (Locate
examples have no polarity and are left out).
Each $\pi_g$ starts at $1/2$. From its first update on, the \agrg share stayed between
\ctPolAgrgMin and \ctPolAgrgMax and the \fcrg share between \ctPolFcrgMin and
\ctPolFcrgMax, so the curriculum drew more abnormal \agrg descriptions but
hardly changed \fcrg.
The \textit{continuation} trains the polarity run for 6,000 more steps from its
best checkpoint (step 4,000, also its last) under a new, lower schedule
(Table~\ref{tab:continued_settings}), so its learning rate never returns to the
$10^{-4}$ peak of the other runs. Its optimizer state, curriculum weights,
shares and sampler state carry over; unlike the other runs, it reweights right
after its step-0 validation, then every \curEvery steps. Its shares stayed near
\ctPolAgrgCont (\agrg) and \ctPolFcrgCont (\fcrg). The first three runs share a seed, so they draw the same examples
until the first reweighting. All four keep \ours's fixed \grg split; the
adaptive split (ablated in Sec.~\ref{sec:ablations}) is not combined with
them. All four ran on one \hwGpuFast (Sec.~\ref{sec:suppl_impl}): a training
step takes about \hwCtStepLora s for the control and
\hwCtStepVisionMin--\hwCtStepVisionMax s for the three runs that fine-tune the
vision encoder in full, a probe validation \hwCtValMin--\hwCtValMax min, and a
whole run, validations included, \hwCtHoursMin--\hwCtHoursMax h.

\begin{table*}[t]
\centering
\caption{\textbf{Settings of the continued-training runs.} Settings not
listed are \ours's (Sec.~\ref{sec:suppl_impl}), including mixed precision
(32-bit trained weights, bfloat16 compute). Best step: the highest validation
score after the start. Positive share: the probability $\pi_g$ of the positive
stratum in a balanced leaf. The projector is not a linear layer, so \ours\
never quantized or adapted it.}
\label{tab:continued_settings}
\small
\setlength{\tabcolsep}{4pt}
\begin{tabular}{lcccc}
\toprule
 & Control & Vision encoder & Polarity curriculum & Continuation \\
\midrule
Starts from & \ours & \ours & \ours & polarity run, step 4,000 \\
Steps (best step) & 4,000 (3,500) & 4,000 (3,000) & 4,000 (4,000) & 6,000 (4,000) \\
Vision encoder & 4-bit, adapter & fine-tuned in full & fine-tuned in full & fine-tuned in full \\
Projector & frozen & fine-tuned in full & fine-tuned in full & fine-tuned in full \\
Adapters on & language model, vision enc. & language model & language model & language model \\
Peak learning rate: adapters & $10^{-4}$ & $10^{-4}$ & $10^{-4}$ & $10^{-5}$ \\
\quad vision encoder & -- & $10^{-5}$ & $10^{-5}$ & $5\times10^{-6}$ \\
Warmup steps & 500 & 500 & 500 & 100 \\
Cosine decay to & 1\% of peak & 1\% of peak & 1\% of peak & 10\% of peak \\
\grg normal share & fixed 1/2 & fixed 1/2 & fixed 1/2 & fixed 1/2 \\
\fcrg, \agrg positive share & fixed 1/2 & fixed 1/2 & adaptive, $[0.2, 0.8]$ & adaptive, carried over \\
Curriculum weights at start & uniform to step 500 & uniform to step 500 & uniform to step 500 & carried over \\
Optimizer state & new & new & new & carried over \\
\bottomrule
\end{tabular}

\end{table*}

\begin{table*}[t]
\centering
\caption{\textbf{Continued training of \ours}, test results: one number per
task, computed as in the main tables. \pg: macro IoU, with MS-CXR outside its
official train split (Table~\ref{tab:pg}). \grg: macro \grg hybrid, the mean
of a text mean and an IoU mean (Table~\ref{tab:grg}). \fcrg: balanced accuracy
on the comparison subset (Table~\ref{tab:fcrg}) and the \fcrg hybrid, the mean
of the verdict score and the description's CXRFEScore
(Sec.~\ref{sec:suppl_eval}), on all pairs of the full test set
(Table~\ref{tab:fcrg_full}); the two hybrids are different scores. \agrg: Locate
IoU on frontal and lateral views (block A, Table~\ref{tab:agrg_locate}),
Describe CXRFEScore at locations described as abnormal, and the percentage of
descriptions that state an abnormality at not-mentioned locations and at
locations described as normal (Table~\ref{tab:agrg_describe}). The first row
repeats the main tables. $\pm$: bootstrap standard deviation.
$^\dagger$: the paired 95\% interval of the difference from \ours excludes
zero (not computed for the full-test \fcrg hybrid); intervals are not adjusted
for the number of comparisons.}
\label{tab:continued_training}
\resizebox{\linewidth}{!}{\begin{tabular}{lccccccccc}
\toprule
 & & & \multicolumn{2}{c}{\fcrg} & \multicolumn{5}{c}{\agrg} \\
\cmidrule(lr){4-5}\cmidrule(lr){6-10}
Checkpoint & PG IoU & GRG hybrid & BA & Hybrid & Frontal & Lateral & CXRFE abn. & Abn.\ unm.$\downarrow$ & Abn.\ norm.$\downarrow$ \\
\midrule
\ours & \pmv{0.456}{.005} & \pmv{0.655}{.007} & \pmv{0.797}{.005} & \pmv{0.722}{.003} & \pmv{0.601}{.006} & \pmv{0.552}{.007} & \pmv{0.548}{.011} & \pmv{19.3}{1.6} & \pmv{9.6}{1.1} \\
Control & \pmv{0.465}{.005}$^\dagger$ & \pmv{0.657}{.007} & \pmv{0.806}{.005}$^\dagger$ & \pmv{0.724}{.003} & \pmv{0.606}{.006} & \pmv{0.572}{.007}$^\dagger$ & \pmv{0.551}{.011} & \pmv{20.4}{1.6} & \pmv{7.9}{0.9}$^\dagger$ \\
Vision encoder & \pmv{0.468}{.005}$^\dagger$ & \pmv{0.650}{.007} & \pmv{0.794}{.005} & \pmv{0.722}{.003} & \pmv{0.596}{.006} & \pmv{0.543}{.007}$^\dagger$ & \pmv{0.551}{.012} & \pmv{18.4}{1.5} & \pmv{7.0}{0.9}$^\dagger$ \\
Polarity curriculum & \pmv{0.472}{.005}$^\dagger$ & \pmv{0.665}{.007} & \pmv{0.807}{.005}$^\dagger$ & \pmv{0.731}{.003} & \pmv{0.607}{.007}$^\dagger$ & \pmv{0.572}{.007}$^\dagger$ & \pmv{0.582}{.011}$^\dagger$ & \pmv{24.3}{1.7}$^\dagger$ & \pmv{11.3}{1.1}$^\dagger$ \\
Continuation & \pmv{0.477}{.005}$^\dagger$ & \pmv{0.657}{.007} & \pmv{0.809}{.005}$^\dagger$ & \pmv{0.732}{.003} & \pmv{0.610}{.006}$^\dagger$ & \pmv{0.585}{.007}$^\dagger$ & \pmv{0.567}{.011}$^\dagger$ & \pmv{22.7}{1.7}$^\dagger$ & \pmv{11.7}{1.2}$^\dagger$ \\
\bottomrule
\end{tabular}
}
\end{table*}

\mysection{Validation.}
The four runs are scored on one validation probe, drawn as in
Sec.~\ref{sec:suppl_curriculum}. Each keeps its best checkpoint, the one with the
highest validation score after the start (step 0): step \ctValStepLora of
\ctValStepsLora for the control, \ctValStepVision for the vision encoder,
\ctValStepPolarity for the polarity curriculum, and \ctValStepCont of
\ctValStepsCont for the continuation. The 4,000-step runs
fell \ctValDropMin to \ctValDropMax below their start in the first 1,000
steps, after the learning rate and the curriculum weights restarted, and
recovered as the learning rate decayed. At their best steps the control is
\ctValGainLora above its start, and the vision-encoder and polarity runs are slightly
below theirs (\ctValGainVision, \ctValGainPolarity): on the probe, none of the
4,000-step runs clearly improves on \ours. The continuation passes its own
start by \ctValGainCont, the largest gain of the four, and reaches the highest
validation score, but successive validations
differ by about \ctValSwing, so this margin is small. The probe has far fewer
items than the test sets, which resolve differences it does not
(Table~\ref{tab:continued_training}). Before any step, the vision-encoder and polarity runs score \ctValStartGap
above the control, because their encoder runs unquantized in the probe; at
test time every checkpoint, \ours included, runs with its adapters merged into
a 16-bit model, so this affects the validation scores only.

\mysection{Test results.}
Table~\ref{tab:continued_training} gives one number per task, computed as in
the main tables, and marks the differences from \ours whose paired 95\%
interval excludes zero (the same test items for both models, resampled
together). More steps alone (the control) improve \pg (\ctDiffPgLora), \fcrg
balanced accuracy (\ctDiffFcrgBaLora) and Locate on lateral views
(\ctDiffLocLateralLora). Training the vision encoder improves \pg
(\ctDiffPgVision) and lowers lateral Locate (\ctDiffLocLateralVision); of the
other columns, only its rate of abnormality statements at normal locations
changes (\ctDiffClaimsNormVision points). The polarity curriculum on top gives the largest
gain in describing abnormal locations (CXRFEScore \ctDiffCxrfeAbnPolarity,
\ctDiffCxrfeAbnPolarityCI) and also the largest rise in abnormality
statements at not-mentioned locations (\ctDiffClaimsUnmPolarity percentage points,
\ctDiffClaimsUnmPolarityCI), as expected from sampling more abnormal
descriptions. The continuation has the highest values on \pg (\ctDiffPgCont), \fcrg
(\ctDiffFcrgBaCont) and Locate on both views (\ctDiffLocFrontalCont frontal,
\ctDiffLocLateralCont lateral), and keeps part of the polarity run's gain in
abnormal descriptions (\ctDiffCxrfeAbnCont) and of its rise in such
statements (\ctDiffClaimsUnmCont points). No checkpoint changes \grg. A location the
report leaves out is not always normal, so the rate at not-mentioned locations
is an upper bound on errors (Sec.~\ref{sec:suppl_agrg_eval}). At locations the
report describes as normal, where a stated abnormality contradicts it, the
rate moves the same way: it rises with the polarity curriculum
(\ctDiffClaimsNormPolarity and \ctDiffClaimsNormCont points for the polarity
run and the continuation) and falls for the control and the vision-encoder run
(\ctDiffClaimsNormLora and \ctDiffClaimsNormVision).

\mysection{As the agent's tool.}
The continuation has the highest validation score, so it is the checkpoint we
tried as the tool of the report-generation agent. Its locations were chosen as
\ours's were (Sec.~\ref{sec:suppl_agent}): the same rule, on the same
validation pairs, applied to its own descriptions, keeps the same
\agrgAgentNLocations locations with different ranks. Its tool output is built
as \ours's in Table~\ref{tab:rlm_v3}, and the agent runs with rules v3 on the
same 100 studies, with and without prior reports. The scores do not change
measurably (Table~\ref{tab:rlm_v3}, bottom): the average differs from \ours's
by \contAgentDiffNoPrior \contAgentDiffNoPriorCI without prior reports and by
\contAgentDiffPrior \contAgentDiffPriorCI with them, and CRIMSON by
\contAgentDiffPriorCrimson \contAgentDiffPriorCrimsonCI with prior reports.
On 100 studies these intervals still allow differences of about one point
either way without prior reports, and from a loss of \contAgentPriorLoss to a gain
of \contAgentPriorGain points with them. Under rules v3 the ensemble decides which findings are
reported and the checkpoint supplies only their detail, which may limit how far
its gains reach the reports. Against MAIRA-2 with its prior, the agent with
prior reports scores \contAgentDiffVsMaira \contAgentDiffVsMairaCI
(\rlmVThreeDiffVsMaira with \ours).

Continued training improves several task metrics of \ours, at the cost of more
abnormality statements, at not-mentioned and at normal locations, when the
polarity curriculum is used, and does not measurably change the agent's scores. These runs came
after the main paper's experiments, so every result outside this section uses
\ours, chosen on validation among the paper's runs (Sec.~\ref{sec:suppl_impl}).
We release the continuation's checkpoint together with \ours's.

\fi

\end{document}